\documentclass{article}
\PassOptionsToPackage{numbers, compress}{natbib}
 \usepackage[main, final]{neurips_2026}
\usepackage[utf8]{inputenc} 
\usepackage[T1]{fontenc}    
\usepackage{hyperref}       
\usepackage{url}            
\usepackage{booktabs}       
\usepackage{amsfonts}       
\usepackage{nicefrac}       
\usepackage{microtype}      
\usepackage{xcolor}     
\usepackage[textsize=tiny]{todonotes}

\usepackage{amsmath,amsfonts,bm}

\def\eqref#1{equation~\ref{#1}}

\def\1{\bm{1}}

\def\vtheta{{\bm{\theta}}}

\def\vc{{\bm{c}}}

\def\vv{{\bm{v}}}
\def\vw{{\bm{w}}}
\def\vx{{\bm{x}}}

\def\vz{{\bm{z}}}

\def\mA{{\bm{A}}}

\def\mC{{\bm{C}}}
\def\mD{{\bm{D}}}
\def\mE{{\bm{E}}}
\def\mF{{\bm{F}}}

\def\mI{{\bm{I}}}

\def\mL{{\bm{L}}}

\def\mN{{\bm{N}}}

\def\mP{{\bm{P}}}
\def\mQ{{\bm{Q}}}

\def\mT{{\bm{T}}}
\def\mU{{\bm{U}}}

\def\mW{{\bm{W}}}

\def\mZ{{\bm{Z}}}

\DeclareMathAlphabet{\mathsfit}{\encodingdefault}{\sfdefault}{m}{sl}
\SetMathAlphabet{\mathsfit}{bold}{\encodingdefault}{\sfdefault}{bx}{n}

\newcommand{\R}{\mathbb{R}}

\DeclareMathOperator*{\argmin}{arg\,min}

\definecolor{codegreen}{rgb}{0,0.6,0}
\definecolor{codegray}{rgb}{0.5,0.5,0.5}
\definecolor{codepurple}{rgb}{0.58,0,0.82}
\definecolor{backcolour}{rgb}{0.95,0.95,0.92}
\definecolor{codepurple}{rgb}{0.58,0,0.82}
\definecolor{papercolor}{HTML}{0668E1}
\definecolor{darkred}{rgb}{0.68,0.05,0.0}
\definecolor{tab_blue}{RGB}{230,245,255} 
\definecolor{tab_purple}{RGB}{245,230,255} 
\definecolor{mygreen}{RGB}{66,150,83}

\definecolor{codeblue}{rgb}{0.25,0.5,0.5}
\definecolor{codekw}{rgb}{0.85, 0.18, 0.50}

\definecolor{darkblue}{rgb}{0.0,0.0,0.65}
\definecolor{darkred}{rgb}{0.68,0.05,0.0}
\definecolor{darkgreen}{rgb}{0.0,0.29,0.29}
\definecolor{darkpurple}{rgb}{0.47,0.09,0.29}

\newcommand\norm[1]{\|#1\|}

\newcommand{\paramspace}{\Theta}
\newcommand{\param}{\bm{\theta}}
\newcommand{\paramsym}{\varphi}

\usepackage{titletoc}

\usepackage{amsthm} 
\usepackage{cleveref}
\usepackage{bbm}
\usepackage{titlesec}
\usepackage{mathtools}
\usepackage{tikz}
\usetikzlibrary{matrix}
\usepackage{verbatim}
\usepackage{mathtools}
\usepackage{caption,booktabs}
\usepackage{tabularx,booktabs}
\usepackage{bbm}
\usepackage{wrapfig,lipsum,booktabs}
\usepackage{capt-of}
\usepackage[original]{pict2e}
\usepackage{diagbox}
\usepackage{cancel}
\usepackage{natbib}
\usepackage{paracol}
\usepackage[table]{xcolor}
\usepackage{multirow}
\usepackage{enumitem}

\hypersetup{
    colorlinks,
    linkcolor={mygreen},
    citecolor={darkblue},
    urlcolor={codepurple}
}

\theoremstyle{plain}
\newtheorem{theorem}{Theorem}
\newtheorem{proposition}[theorem]{Proposition}

\newtheorem{corollary}[theorem]{Corollary}

\theoremstyle{definition}
\newtheorem{definition}[theorem]{Definition}
\newtheorem{example}[theorem]{Example}

\title{Spectral Re-Basin for Aligning Neural Weights}

\author{
 Ya-Wei Eileen Lin$^{1}$ \hspace{1mm} Thomas Dagès$^{1}$ \hspace{1mm} Daniel Herbst$^{1}$ \\
 \textbf{Daniel Cremers}$^{1}$ \hspace{1mm}
  \textbf{Stefanie Jegelka}$^{1, 2}$ \hspace{1mm}
  \\ \\
\normalsize{
$^1$Technical University of Munich; School of CIT, MCML, MDSI} \\
\normalsize{
$^2$MIT; Department of EECS, CSAIL} 
}

\begin{document}

\setlength{\abovedisplayskip}{3pt}
\setlength{\belowdisplayskip}{3pt}
\frenchspacing

\maketitle

\begin{abstract}

Linear mode connectivity is often analysed through exact parameter symmetries, especially hidden-unit permutations that leave the network function unchanged.  Yet, many relationships between trained networks are not captured by bijective coordinate relabelings: widths may differ, neurons may split or clone, and explicit parameter symmetries may be broken. In this paper, we introduce \emph{spectral re-basin}, taking an operator perspective on hidden-unit geometry to align neural weights through the functional geometry of hidden units.  Specifically, we represent each hidden layer as a graph of \textit{neurons} built from layerwise descriptors (weights or activations), associate it with a graph shift operator,  and study two coupled objects: layerwise graph functional symmetries, which preserve the relational geometry, and intertwining correspondences across layers from two models, which align their graph structures.  We show that permutations arise as a special case of this viewpoint and derive results for non-bijective constructions. Our analysis connects correspondence quality to preserved spectral modes, functional exchangeability of neurons, and bounds on endpoint distortion and linear path barriers.
These findings suggest that neural weight alignment with low interpolation barriers need not rely on exact parameter symmetries but can be obtained from broader spectral operator compatibility in hidden-unit geometry.
\begingroup
\renewcommand{\thefootnote}{}
\footnotetext{Code: $\:$ \url{https://github.com/ywelld/spectralrebasin}.}
\endgroup
\end{abstract}

\section{Introduction}
\label{sec:intro}

Linear mode connectivity (LMC) has become a central lens for studying the geometry of neural network loss landscapes \cite{garipov2018loss, draxler2018essentially, frankle2020linear, entezari2022the, ainsworth2023git, altintas2023disentangling, lubana2023mechanistic}.
Its significance lies in linking a geometric question about the structure of trained solutions to practical questions about whether independently trained models learn compatible representations \cite{li2015convergent, raghu2017svcca, morcos2018insights, kornblith2019similarity, wang2018towards, zhou2023going} and whether their weights can be \textit{aligned} and then averaged or merged without substantial loss degradation \cite{ainsworth2023git, wortsman2022model, matena2022merging, ilharco2023editing, yadav2023ties, tatro2020optimizing, jordan2023repair}. Empirically, independently trained models can often be connected by low-loss curves, and in some settings even by low-loss line segments, despite being far apart in parameter space \cite{garipov2018loss, draxler2018essentially, frankle2020linear, benton2021loss, yunis2022on}. A prominent explanation for apparent barriers is the presence of parameter symmetries \cite{hecht1990algebraic, chen1993geometry, zhao2026symmetry, brea2019weight, entezari2022the}. In many neural networks, hidden units can be permuted without changing the function represented by the network. This observation motivates \textit{weight space alignment} methods that search for a hidden-unit relabelling before linearly interpolating between models, turning apparent barriers in parameter space into artefacts of coordinate choice \citep{andrychowicz2016learning, eilertsen2020classifying, unterthiner2020predicting, schurholt2022hyper, kahana2024deep, navon2023equivariant, shamsian2024improved, zhou2023neural}.

However, the hidden-unit permutation symmetries most commonly used for alignment are bijective and act at the coordinate level \citep{simsek2021geometry, zhao2022symmetry, zhao2024improving, lim2024empirical, burgin2026beyond}. 
When leveraged for aligning two networks, this imposes the strong assumption that the networks can be approximately aligned with a one-to-one correspondence.
Yet, many meaningful correspondences between neural networks do not satisfy this \cite{singh2020model,horoi2024harmony,csiszarik2021similarity,bansal2021revisiting}:
networks may have different widths, so one neuron in a smaller model may correspond to a group of neurons in a larger model \cite{nguyen2023cross, imfeld2024transformer}. Neurons may split, clone, or become redundantly represented across multiple units \cite{fukumizu2000local, wu2019splitting, chen2016net2net, wei2016network, casper2021frivolous, doimo2022redundant, farrugia2023functional}. 
In addition, learned features can undergo other deformations, e.g., rotations or shrinking \cite{grigsby2023hidden, bona2023parameter, laurent2024a, raghu2017svcca, morcos2018insights, kornblith2019similarity, csiszarik2021similarity}.
These observations suggest that permutations are only one instance of a broader correspondence structure \cite{zhao2026symmetry, klabunde2025similarity, zhou2024universal}.

\begin{figure*}[t]
    \centering
     \includegraphics[width=0.99\textwidth]{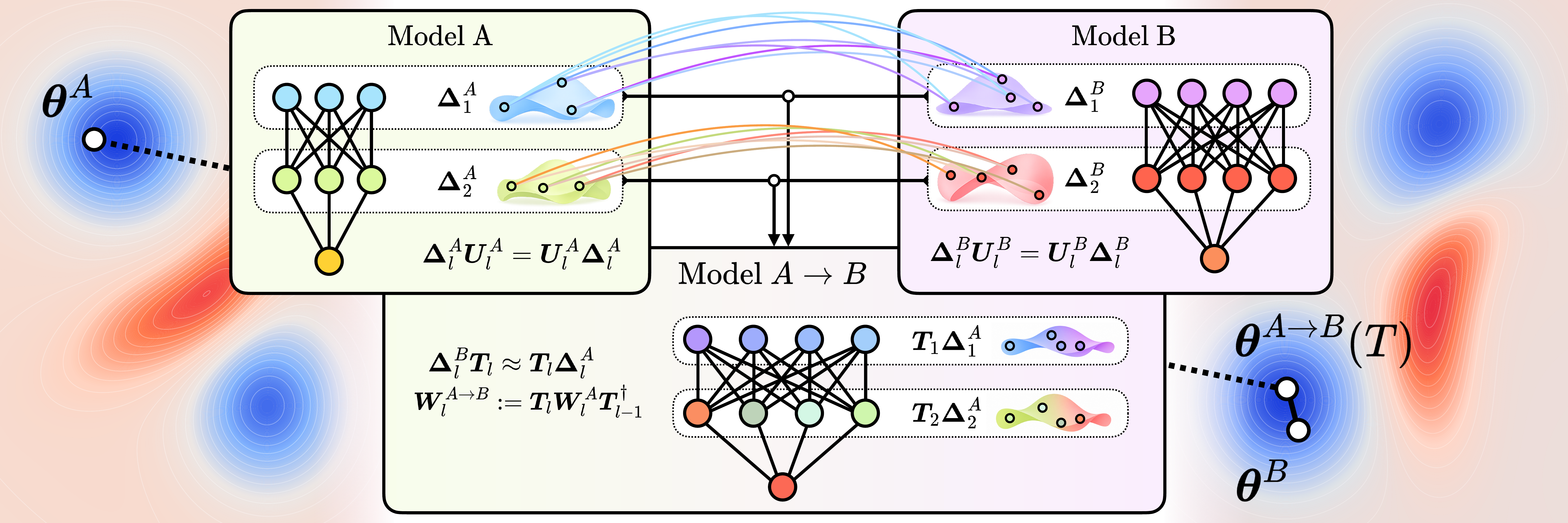}
    \caption{
    Illustration of \emph{spectral re-basin}: teleporting from a mode $\param^A$ in the loss landscape of model $A$ to a corresponding mode $\param^B$ in the loss landscape of model $B$. Our method constructs layerwise spectral descriptors stemming from graph functional symmetries and uses them to build transformation maps $\mT_l$ between corresponding layers of models $A$ and $B$ s.t.
    $\boldsymbol{\Delta}_l^B \mT_l \approx \mT_l \boldsymbol{\Delta}_l^A$.
    This yields a graph functional correspondence between networks, even when their widths are different.
    }
\label{fig:illstration}

\end{figure*}

In this paper, we study weight alignment
at a graph functional level. Our observation is that, at each layer, neurons carry a relational geometry that can be represented as a graph built from weights or activations. We therefore associate each layer with a graph shift operator and study transformations that align the corresponding graph structures. 
For a single layer, this leads to \emph{graph functional symmetries}, defined as orthogonal transformations that commute with the layerwise graph operator. These symmetries contain graph automorphisms and hence hidden-unit permutations as a special case. 
For layers from two models, this leads to layerwise \emph{intertwining correspondences} between neuron graph function spaces, which align graph operators across models and need not be bijective. 

Based on this view, we introduce \emph{spectral re-basin}, a graph-based framework for aligning neural networks in the spectral domain (see illustration in Fig.~\ref{fig:illstration}). Our method matches models layer by layer using spectral representations of their weight or activation graphs.
The resulting formulation generalises permutation matching to flexible spectral correspondences and naturally applies to models with different widths.
We further show that the layerwise residual minimised by our spectral re-basin controls the distance between the rebased and target models and yields an upper bound on the loss barrier.
Empirically, we demonstrate the utility of our method for matching models with mismatched widths and matching asymmetric networks of different widths where parameter symmetries are broken.
Across these regimes, our approach outperforms competing network matching baselines.

We make the following contributions:
\begin{enumerate}[leftmargin=2.6em, labelsep=0.5em, label=\textit{(\roman*)}]
    \item  We introduce graph functional symmetries as an operator analogue of hidden-unit permutation symmetry, extending the viewpoint from coordinates to layerwise function spaces. 
    \item  We propose \emph{spectral re-basin}, which uses graph functional alignments to match neural weights in the spectral domain
    with flexible and non-bijective correspondences. 
    \item We relate the resulting graph functional alignment objective to
    loss barriers by showing that the layerwise alignment residual controls the deviation between the rebased and target models.
    \item  We empirically study our method across identical architectures, architectures with different widths, and mismatched-width asymmetric networks when parameter symmetries are broken.
\end{enumerate}

\section{Related work}

We briefly review linear mode connectivity for analysing loss barriers along linear paths in parameter space, and neural weight alignment for finding correspondence between neural networks. 
A more detailed discussion of extensive related work is provided in \S\ref{app:Extended related work}.

\paragraph{Linear mode connectivity.}
A central empirical observation in modern deep learning is that independently trained networks are often not isolated minima, but belong to broader connected regions of low loss \cite{draxler2018essentially, garipov2018loss, freeman2017topology, kuditipudi2019explaining, fort2019large}. 
Given two trained solutions, linear mode connectivity (LMC) asks whether the straight-line interpolation between their parameters remains in a low-loss region \cite{frankle2020linear, yunis2022on, qin2022exploring, burgin2026beyond}. 
When this holds, the two solutions are said to be linearly mode-connected. This question is important for practical goals such as model merging, weight space ensembling, and the broader study of neural network loss landscapes \cite{garipov2018loss, izmailov2018averaging, wortsman2022model, matena2022merging, ilharco2023editing, yadav2023ties, ainsworth2023git}. 
In addition, recent work argues that connectivity should be studied at the layer level \cite{adilova2024layerwise, zhou2023going, singh2024landscaping}. However, testing LMC directly in raw parameter space can be misleading, because neural networks admit many distinct parameterisations that implement essentially the same computation, e.g., hidden-unit permutations, and more general reparameterisations can also induce a strong mismatch between models that are functionally similar \cite{entezari2022the,ainsworth2023git,tatro2020optimizing, brea2019weight, phuong2020functional, grigsby2023hidden, ferbach2024proving}. As such, two networks may be close in function space while still appearing far apart in weight space. 
This motivates alignment-based approaches such as ours: before asking whether two models are linearly connected, one should first place them in a common layerwise coordinate system where interpolation reflects meaningful structural correspondence.

\paragraph{Neural weight alignment.}
Weight alignment methods address the gap between functional similarity and raw parameter similarity by explicitly seeking a correspondence between the internal features of two trained networks before any interpolation or merging, so that the comparison is carried out in coordinates that respect the symmetries of the architecture. 
In the classical same-width setting, this correspondence is usually implemented as a layerwise hidden-unit permutation \cite{li2015convergent, tatro2020optimizing, entezari2022the, ainsworth2023git,pena2023re}, and these approaches have shown that a substantial part of the apparent interpolation barrier often comes from incompatible coordinates \cite{ito2025analysis, lim2024empirical, burgin2026beyond}. 
More recent work has broadened this view beyond strict one-to-one permutations: some approaches learn alignment maps directly in weight space \cite{navon2023equivariant, shamsian2024improved,  navon2024equivariant, zhou2023permutation, lim2024graph, kalogeropoulos2024scale, piven2026permutation}, while others combine matching with representation repair or more general reparameterization schemes to support interpolation and merging across richer symmetry classes and more complex architectures \cite{jordan2023repair, imfeld2024transformer, verma2024merging, akash2022wasserstein, li2020representation, theus2025generalized, maurya2026training, tran2026on, crisostomi2024cm}. Related methods such as OT fusion \cite{singh2020model, ferbach2024proving, imfeld2024transformer} and CCA merge \cite{horoi2024harmony} also move beyond the permutation picture, the former by formulating alignment as a soft transport problem between hidden units and the latter by seeking correlated latent subspaces based on covariance matrices between neurons. These works suggest that meaningful alignment may be soft, dense, or non-bijective. Our method builds on this broader perspective, but introduces a different structural prior by treating each layer as a graph of hidden units and seeking a correspondence that both aligns weights or activations and remains compatible with the layerwise graph operator. 

\section{Motivating example: when permutations are too rigid}

\begin{wrapfigure}[16]{r}{0.36\textwidth}
\vspace{-3 mm}
    \centering
    \includegraphics[width=\linewidth]{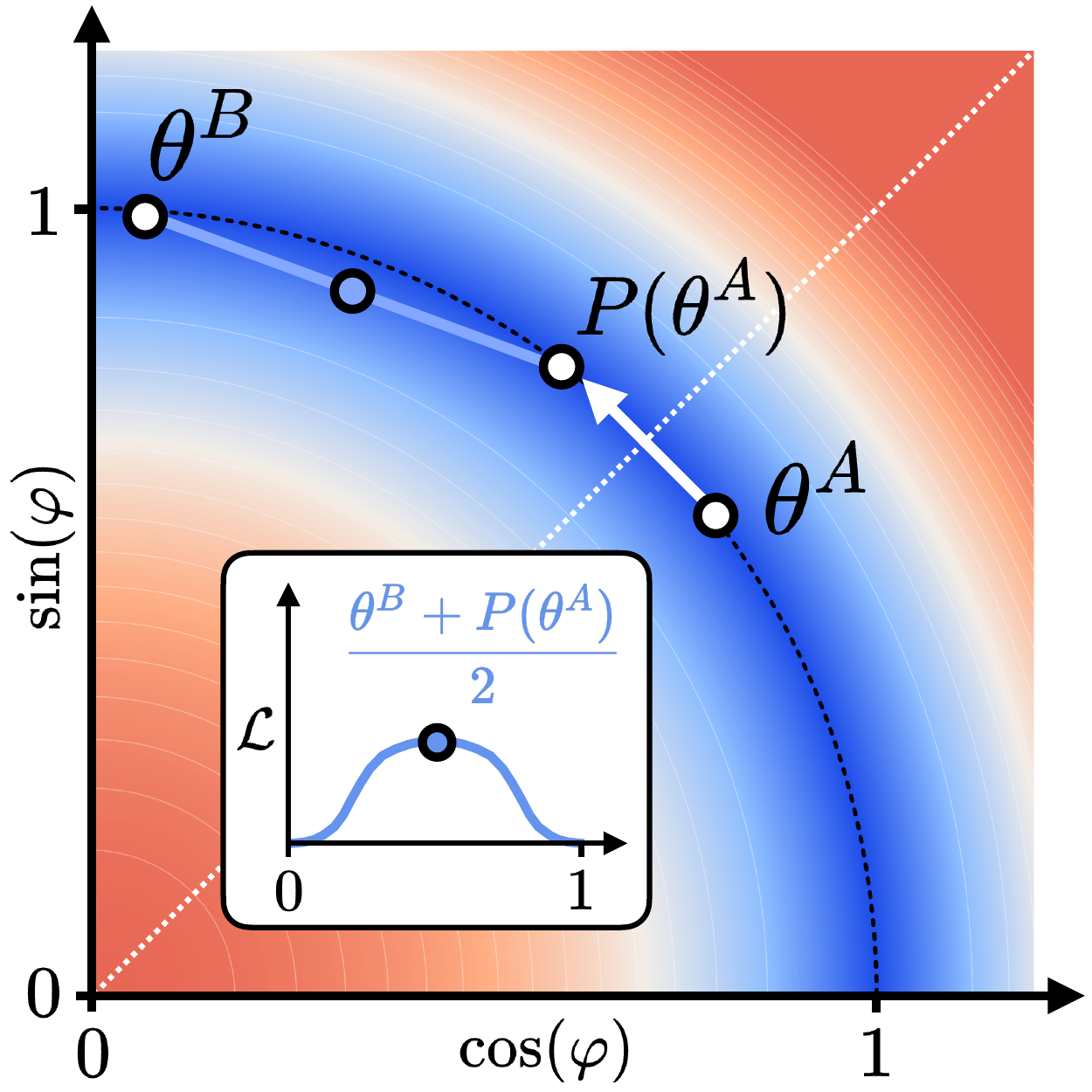}
    \caption{Neural networks realising the same function need not be related by a hidden-unit permutation.}
    \label{fig:motivation-example}
\end{wrapfigure}
A natural way to compare two neural networks is to first relabel their hidden units. This approach is effective when the two networks differ by a reordering of functionally equivalent units. Yet, this one-to-one view is not always sufficient. In overparameterised models, the same functional role may be distributed across several neurons, compressed into fewer neurons, or represented in different coordinates within a redundant subspace.
Hence, interpolation barriers can persist even when the two endpoint networks compute the same function.

\begin{example}
    Let $h(\vx)=\sigma(\vw^\top \vx)$, where $\sigma$ is ReLU and $\|\vw\|_2 = 1$.
    Assume $h$ is not identically zero on the data. Write $[r_1;r_2]$ for the matrix with rows $r_1$ and $r_2$. For $\varphi \in [0, \pi/2]$, consider a one-hidden-layer neural network of width two with weights $f_{\bm{\theta}}(\vx) = \mW_2 \sigma (\mW_1 \vx)$, where $\bm{\theta}:= (\mW_2, \mW_1)$, $\mW_1 := [\cos(\varphi) \vw^\top; \sin(\varphi) \vw^\top]$, and $\mW_2 := [\cos(\varphi); \sin(\varphi)]$. By positive homogeneity
    (i.e., $\sigma(\lambda x) = \lambda \sigma(x)$ for $\lambda \geq 0$),
    any network with such weights $f_{\bm{\theta}}$ computes $h$.\footnote{Note that among all parameterisations of $h$ of the form $\mW_1 = [\alpha_1\vw^\top; \beta_1 \vw^\top]$, $\mW_2 = [\alpha_2; \beta_2]$ with $\alpha_1, \alpha_2, \beta_1, \beta_2 \geq 0$ and $\alpha_1\alpha_2+\beta_1\beta_2 = 1$, setting $\cos(\varphi) := \alpha_1 = \alpha_2$, $\sin(\varphi) := \beta_1 = \beta_2$ yields precisely the ones of minimum squared weight norm $\|\mW_1\|_F^2 + \|\mW_2\|_F^2$.}

    In the cases $\varphi \in \{0, \pi/2\}$, the feature $\vw$ is represented by a model with one active and one inactive neuron, respectively. In the other extreme $\varphi = \pi/4$, the feature is implemented by two duplicate neurons. Permutations acting on the hidden units cannot match all of these equivalent factorisations, as illustrated in Fig.~\ref{fig:motivation-example}. The only nontrivial permutation of hidden units here is a transposition $\mP$, which acts by reflection across the diagonal (i.e., $\varphi \mapsto \pi/2- \varphi$). E.g., starting from $\varphi = 0$, this permutation can move the weights to $\pi/2$, i.e., move the active neuron from one coordinate to another, but it cannot split or merge the neurons to obtain any parameterisation in between with $\varphi \in (0, \pi/2)$.

    In other words, given two parameter vectors $\vtheta^A$ and $\vtheta^B$ with associated angles $\varphi^A$, $\varphi^B$, matching can only choose the closer among $\vtheta^A$ and $\mP(\vtheta^A)$ to $\vtheta^B$, but in general cannot identify the two weight vectors perfectly. Further, interpolation in weight space between the matched models will generically leave the solution manifold and can thus incur a loss barrier (e.g., under squared loss against $h$).
\end{example}

\section{Spectral re-basin: weight alignment via a graph functional perspective}
\label{sec:proposed_method}

The previous example suggests that comparing networks through one-to-one neuron relabellings can be too restrictive,
as the same functional structure can be represented in different neuron-level coordinates. This suggests comparing networks in a coordinate system that reflects the roles played by \emph{neurons} rather than only their indices.
To this end, we develop this idea through a layerwise graph perspective.
For clarity, we describe the method for MLPs without biases, i.e., $\vz_0(\vx):=\vx$, $\vz_l(\vx):=\sigma(\mW_l\vz_{l-1}(\vx))$ with $\mW_l\in\mathbb{R}^{d_l\times d_{l-1}}$ for $l=1,\ldots,L-1$, and output $\vz_l(\vx) = \mW_L\vz_{L-1}(\vx)$. However, the same construction applies more generally to channels in ResNets or attention heads.
For each layer $l$, we construct an undirected weighted graph $G_l=([d_l],E_l,\bm{A}_l,\bm{F}_l)$ from a feature matrix $\bm{F}_l\in\mathbb{R}^{d_l\times N_l}$, chosen to be either the weight vectors $\boldsymbol{W}_l$ or activation vectors $\boldsymbol{Z}_l$ of the layer. Each node $i$ corresponds to a row of $\bm{F}_l$ and carries feature vector $(\bm{F}_l)_{i,:}\in\mathbb{R}^{N_l}$. The edge set $E_l$ is built from local proximity $\lVert (\bm{F}_l)_{j,:}-(\bm{F}_l)_{i,:}\rVert_2$, e.g., a (symmetrised) $k$-nearest-neighbour graph,  and the adjacency matrix $\bm{A}_l$ is the Gaussian kernel $(a_l)_{ij}=\exp(-\lVert (\bm{F}_l)_{j,:}-(\bm{F}_l)_{i,:}\rVert_2^2/\sigma_l^2)$, where $\sigma_l>0$ is a scale parameter, often chosen as the median pairwise distance scaled by a constant factor \cite{gretton2012kernel, zelnik2004self, garreau2017large}. 
Further details on graph construction and graph signal processing are provided in \S\ref{app: Preliminaries}. 

We call $G_l$ the  \emph{neuron graph}, distinct from the computation graph of the network \cite{baydin2018automatic, lim2024graph}.
Essentially, its vertices are the neurons in that layer, its node descriptors are either weight vectors or activation vectors, and its edges encode similarity between these descriptors. Thus, the graph $G_l$ captures the neuron geometry at that layer: nearby vertices correspond to neurons with similar roles, while the graph operator describes how signals vary across this neuron-level geometry.

\subsection{Graph functional symmetries}
\label{sec:Graph functional symmetries}

We first consider a single neural network.
As hidden-unit permutation symmetries alone do not account for neuron \emph{functionality}, i.e., their roles, we build the neuron graph $G_l$, whose edges capture descriptor similarity.
Thus, when a graph is computed at layer $l$, its symmetries describe transformations that preserve the \emph{neuron-level functional structure}\footnote{The term ``\textit{functional}'' arises in two meanings in this work: \textit{(i)} the graph-theoretic and operator-theoretic perspective of graph signal processing,  which accounts for functions and operators defined on neuron graphs and their associated signal spaces; and \textit{(ii)}  the neural-network perspective, which accounts for the input-output functions realised by different parameterisations of a network.
To distinguish these notions, we consistently use ``graph-functional'' when referring to functions on neuron graphs, graph-spectral operators, or mappings between graph-signal spaces.
We elaborate on this distinction in \S\ref{app: Graph-functional versus neural-functional}. }.
In standard one-to-one neuron matching, the graph $G_l$ is not considered, so network symmetries are searched among the whole permutation space.
However, to preserve graph structure, permutations $\boldsymbol{P}_l$ should be restricted to graph automorphisms, i.e., satisfy $\boldsymbol{P}_l \boldsymbol{A}_l = \boldsymbol{A}_l \boldsymbol{P}_l$ for the graph adjacency $\boldsymbol{A}_l$.
We therefore consider a broader class of graph-preserving symmetries beyond automorphisms, namely \emph{graph functional shifts}.
Let $\boldsymbol{\Delta}_l$ be a graph shift operator (GSO) at layer $l$, defined as an operator that encodes the graph's structure, e.g., the graph Laplacian or the normalised Laplacian
\cite{chung1997spectral, von2007tutorial, shuman2013emerging, ortega2018graph}.
We then define the corresponding symmetry group as follows.

\begin{definition}
    \label{def:gfsym}
    Given a graph shift operator $\boldsymbol{\Delta}_l$, the group of graph functional shifts consists of all orthogonal transformations $\boldsymbol{U}_l$ satisfying
    $\boldsymbol{\Delta}_l \boldsymbol{U}_l = \boldsymbol{U}_l\boldsymbol{\Delta}_l$.
\end{definition}

For the standard choices of $\boldsymbol{\Delta}_l$ as above, every graph automorphism $\boldsymbol{P}_l$ satisfies
$\boldsymbol{\Delta}_l\boldsymbol{P}_l=\boldsymbol{P}_l\boldsymbol{\Delta}_l$, and is thus a graph functional shift.
The advantages of graph functional shifts are twofold. 
First, once the neuron graph is constructed, the admissible transformations are described by the commutant of its GSO. In this sense, alignment moves from raw neuron indices to the spectral domain induced by the layer descriptors.
Second, while permutations exchange neurons directly, graph functional shifts more generally account for linear recombinations between neurons that preserve the same global functional behaviour of the layer.
In fact, graph functional shifts are more related to the functional map perspective \cite{ovsjanikov2012functional} developed in shape matching and are not permutations in general.

The commutativity condition of a transformation $\boldsymbol{T}_l$ with $\boldsymbol{\Delta}_l$ implies that $\boldsymbol{T}_l$ does not mix components from different eigenspaces of $\boldsymbol{\Delta}_l$ (see \S\ref{sec: commutation gso}).
Restricting such commutant transformations to orthogonal transforms $\boldsymbol{U}_l$ further implies that graph functional shifts perform rotations within the GSO's eigenspaces.
Note that orthogonal transforms are invertible, thus they do not lose information: $\boldsymbol{\Delta}_l = \boldsymbol{U}_l \boldsymbol{\Delta}_l \boldsymbol{U}_l^\top$ compared to $\boldsymbol{\Delta}_l \approx \boldsymbol{T}_l \boldsymbol{\Delta}_l \boldsymbol{T}_l^\dagger$, where $\boldsymbol{T}_l^\dagger$ is the pseudoinverse of $\boldsymbol{T}_l$, and they are isometries preserving distances, i.e.,  they cannot deform information by shrinking or dilating it. 
Graph functional shifts thus provide a natural class of graph-preserving symmetries that generalise permutations: in a neural network, they preserve the operator-level organisation of neurons while allowing orthogonal linear recombinations of weights within the layer's GSO eigenspaces.

\subsection{Intertwining correspondence}
\label{sec:Intertwining correspondence}

Inspired by the generalisation of permutations to graph functional shifts in graph symmetries (one network), we next extend this to graph alignment (two networks).
For clarity, we first focus on aligning weights $\boldsymbol{W}_l^A$
and $\boldsymbol{W}_l^B$ at layer $l$ of networks $A$ and $B$. 
By adopting a graph perspective to network alignment and working in the graph functional domain, this suggests to study orthogonal alignments $\boldsymbol{U}_l$ satisfying the intertwining equation $\boldsymbol{\Delta}_l^B\boldsymbol{U}_l = \boldsymbol{U}_l\boldsymbol{\Delta}_l^A$, with GSOs $\boldsymbol{\Delta}_l^X$ computed on the neuron graph $G_l^X$ for $X\in\{A,B\}$ with features $\boldsymbol{W}_l^X$. 
Yet, while satisfactory for symmetries (single graph $A=B$), when aligning two different networks ($A\neq B$) the orthogonal assumption becomes too restrictive. An orthogonal $\boldsymbol{U}_l$ cannot align networks of different widths as $\boldsymbol{\Delta}_l^A$ and $\boldsymbol{\Delta}_l^B$ have different shapes, nor account for scaling deformations.
Thus, we relax the orthogonal assumption in the alignment setting, leading to the following space of graph functional alignments.

\begin{definition}
    \label{def: graph functional alignment}
    Given graph shift operators $\boldsymbol{\Delta}_l^A\in\mathbb{R}^{d_l^A\times d_l^A}$ and $\boldsymbol{\Delta}_l^B\in\mathbb{R}^{d_l^B\times d_l^B}$, the space of graph functional alignments is the space of transformations $\boldsymbol{T}_l:
    \mathbb{R}^{d_l^A}
    \to
    \mathbb{R}^{d_l^B}$ such that $\boldsymbol{\Delta}_l^B \boldsymbol{T}_l = \boldsymbol{T}_l \boldsymbol{\Delta}_l^A$.
\end{definition}

When $\boldsymbol{\Delta}_l^A=\boldsymbol{\Delta}_l^B=\boldsymbol{\Delta}_l$, Def.~\ref{def: graph functional alignment} yields the commutant $\{\mT_l:\boldsymbol{\Delta}_l\mT_l=\mT_l\boldsymbol{\Delta}_l\}$.
Restricting this set to square orthogonal transformations recovers the graph functional shifts of Def.~\ref{def:gfsym}.
 When $A\neq B$, Def.~\ref{def: graph functional alignment} defines a
correspondence between the function spaces of two different neuron graphs. 
A useful property of GSOs is that their eigendecomposition
$\boldsymbol{\Delta}_l=\boldsymbol{\Phi}_l\boldsymbol{\Lambda}_l\boldsymbol{\Phi}_l^\top$, with eigenvalues ordered increasingly and interpreted as graph frequencies $\lambda_{l,i}$, induces a spectral representation of graph signals.  In this representation,
the columns of $\boldsymbol{\Phi}_l$ form the graph Fourier basis \cite{ortega2018graph, sandryhaila2013discrete, perraudin2017stationary}.
This basis reflects the underlying graph structure.
We then have the following result in the spectral domain.

\begin{proposition}
\label{prop:spectral-intertwiner}
    Let $\boldsymbol{\Delta}_l^X
    =
    \boldsymbol{\Phi}_l^X
    \boldsymbol{\Lambda}_l^X
    {\boldsymbol{\Phi}_l^X}^{\top}$ with $X\in\{A,B\}$.
    Graph functional alignments are the transformations $\boldsymbol{T}_l$ that satisfy in the spectral domain
    \begin{equation}
        \label{eq: Laplacian alignment spectral}
        \bm{\Lambda}_l^B \boldsymbol{C}_l = \boldsymbol{C}_l \bm{\Lambda}_l^A,
    \end{equation}
    where $\boldsymbol{C}_l = {\boldsymbol{\Phi}_l^B}^\top \boldsymbol{T}_l \boldsymbol{\Phi}_l^A$ is the spectral representation of $\boldsymbol{T}_l$ in the GSO eigenbasis.
    In addition, $\norm{
    \boldsymbol{\Delta}_l^B\boldsymbol{T}_l
    -
    \boldsymbol{T}_l\boldsymbol{\Delta}_l^A
    }_F^2
    =
    \sum_{i,j}
    (
    \lambda_{l,i}^B-\lambda_{l,j}^A
    )^2
    (\boldsymbol{C}_l)_{ij}^2$. 
\end{proposition}

The proof is in \S\ref{app:proof spectral-intertwiner}. 
Prop.~\ref{prop:spectral-intertwiner} shows that graph functional alignment in the neuron space is equivalent to 
a spectral constraint.
The penalty is large when $\boldsymbol{C}_{l} $ mixes eigenmodes whose eigenvalues differ, and zero when it only couples compatible spectral components,  encouraging the correspondence to respect the intrinsic geometry encoded by the graph spectrum.
When the bases $\boldsymbol{\Phi}_l^X$ are truncated to low frequencies, Eq.~(\ref{eq: Laplacian alignment spectral}) is enforced only on the retained subspace, so the full intertwining relation is thus only approximated.
The spectral representation $\boldsymbol{C}_l$ is also called \textit{functional map} \cite{ovsjanikov2012functional}.

\subsection{Weight-based spectral re-basin}
\label{sec:Weight-based spectral re-basin}

We now use graph functional alignments to map the weights of network $A$ into the coordinate system of network $B$. The layerwise maps $\boldsymbol{T}_l$ should satisfy two requirements. First, they should align the layerwise weight maps. Second, they should preserve the graph geometry of the layers.
The former will yield a feature alignment loss for the matching and the latter will give a regularisation objective based on graph functional alignment.
A graph functional alignment $\boldsymbol{T}_l$ aligns the weights following
\begin{equation}
    \boldsymbol{W}_l^B\boldsymbol{T}_{l-1} = \boldsymbol{T}_l\boldsymbol{W}_l^A,
\end{equation}
with boundary conditions $\boldsymbol{T}_{0} = \boldsymbol{I}$ (same input data) and $\boldsymbol{T}_L = \boldsymbol{I}$ (same output prediction). 
We solve the alignment sequentially across layers. When optimising the map at layer $l$, the previous map $\boldsymbol{T}_{l-1}$ is treated as fixed and carried through the incoming weights. This ensures that the representation produced by the rebased previous layers is expressed in the coordinate system used to align layer $l$.
To find the weight alignment, we propose to minimise the feature alignment objective
\begin{equation}
    \mathcal{L}_{\text{feat-align}}(\boldsymbol{T}_l) = \lVert \boldsymbol{W}_l^B\boldsymbol{T}_{l-1} - \boldsymbol{T}_l\boldsymbol{W}_l^A\rVert_F^2,
\end{equation}
which becomes in the (truncated) spectral domain
\begin{equation}
\label{eq:spectral feature alignment}
    \mathcal{L}_{\text{spec-feat-align}}(\boldsymbol{C}_l) = \lVert \widehat{\boldsymbol{W}}_l^B\boldsymbol{C}_{l-1} - \boldsymbol{C}_l\widehat{\boldsymbol{W}}_l^A\rVert_F^2,
\end{equation}
where $\widehat{\boldsymbol{W}}_l^X = {\boldsymbol{\Phi}_{l}^X}^\top \boldsymbol{W}_l^X \boldsymbol{\Phi}_{l-1}^X$ is the spectral representation of $\boldsymbol{W}_l^X$.
To regularise $\boldsymbol{T}_l$ to approximately satisfy the graph functional alignment, we also minimise the functional alignment objective
\begin{equation}
    \label{eq: functional alignment loss}
    \mathcal{L}_{\text{func-align}}(\boldsymbol{T}_l) = \lVert \boldsymbol{\Delta}_l^B \boldsymbol{T}_l - \boldsymbol{T}_l \boldsymbol{\Delta}_l^A\rVert_F^2.
\end{equation}
In the spectral domain, $\boldsymbol{T}_l = \boldsymbol{\Phi}_l^B \boldsymbol{C}_l {\boldsymbol{\Phi}_l^A}^\top$, this becomes
\begin{equation}
    \label{eq: spectral functional alignment loss}
    \mathcal{L}_{\text{spec-func-align}}(\boldsymbol{C}_l) = \lVert \bm{\Lambda}_l^B \boldsymbol{C}_l - \boldsymbol{C}_l \bm{\Lambda}_l^A\rVert_F^2.
\end{equation}

The spectral formulations are equivalent to their coordinate-space counterparts when the full spectral basis is used, and they differ only when the spectral domain is truncated. 
Formulating $\mathcal{L}_{\text{spec-feat-align}}$ and $\mathcal{L}_{\text{spec-func-align}}$ in the spectral domain offers several advantages. 
First,  it treats alignment from a global perspective rather than relying on local correspondences, which can be highly sensitive to perturbations such as noise. Moreover, by operating on the low-frequency components of the spectrum, it also implicitly performs low-pass filtering, thereby suppressing noise that would otherwise affect local alignment. Finally, the formulation is width-agnostic, making it applicable to layers of different widths. In practice, we use only the spectral formulations. Thus, our final objective for layer $l$, given $\mC_{l-1}$, consists of the spectral feature-alignment and spectral functional-alignment terms:
\begin{equation}
    \label{eq: loss alignment total}
    \mathcal{L}_{\text{spec-align}}(\boldsymbol{C}_l) = \mathcal{L}_{\text{spec-feat-align}}(\boldsymbol{C}_l) + \mu \mathcal{L}_{\text{spec-func-align}}(\boldsymbol{C}_l).
\end{equation}

For fixed $\boldsymbol{C}_{l-1}$, this is an unconstrained convex quadratic problem in $\boldsymbol{C}_l$ solvable in closed form (see \S\ref{sec: Explicit solution to spectral re-basin}) or with a standard least-squares solver. Thus, while permutation-based matching typically involves solving linear assignment subproblems, here, each hidden layer update reduces to a simple continuous least squares problem in the spectral coefficients.

We can then compute the graph functional transformation as $\boldsymbol{T}_l^* = \boldsymbol{\Phi}_l^B \boldsymbol{C}_l^* {\boldsymbol{\Phi}_l^A}^\top$ and align the weights $\boldsymbol{W}_l^A$ to those of $\boldsymbol{W}_l^B$ by computing the aligned weights $\boldsymbol{W}_l^{A\to B} \in \mathbb{R}^{d_l^B\times d_{l-1}^B}$ as
\begin{equation}
    \label{eq: transfer W_A to W_B}
    \boldsymbol{W}_l^{A\to B} = \boldsymbol{T}_l^* \boldsymbol{W}_l^A ({\boldsymbol{T}_{l-1}^*})^\dagger  = \boldsymbol{\Phi}_l^B  \boldsymbol{C}_l^* {\boldsymbol{\Phi}_l^A}^\top \boldsymbol{W}_l^A (\boldsymbol{\Phi}_{l-1}^B  \boldsymbol{C}_{l-1}^* {\boldsymbol{\Phi}_{l-1}^A}^\top)^\dagger,
\end{equation}
where $(\cdot)^\dagger$ is the Moore-Penrose pseudoinverse. 
In \S\ref{sec: Mixed weight space spectral re-basin}, we show how we could conceptually alternatively map both weights to a mixed space for a mixed architecture between $A$ and $B$.

The following result connects the residual minimised by spectral re-basin to the actual layerwise distance between the rebased model and network $B$.
\begin{proposition}
\label{prop:layerwise-rebasing-error}
    Let $\boldsymbol{E}_l(\boldsymbol{T})
    =
    \boldsymbol{W}_l^B\boldsymbol{T}_{l-1}
    -
    \boldsymbol{T}_l\boldsymbol{W}_l^A$ and $ \boldsymbol{W}_l^{A\to B}
    =
    \boldsymbol{T}_l
    \boldsymbol{W}_l^A
    \boldsymbol{T}_{l-1}^{\dagger}$.
    Then, 
    \begin{equation}
        \norm{\boldsymbol{W}_l^B
    -
    \boldsymbol{W}_l^{A\to B}}_F \leq 
    \norm{ \boldsymbol{W}_l^B
    (
    \boldsymbol{I}
    -
    \boldsymbol{T}_{l-1}\boldsymbol{T}_{l-1}^{\dagger}
    )}_F + \norm{\boldsymbol{E}_l(\boldsymbol{T})}_F \norm{\boldsymbol{T}_{l-1}^{\dagger}}_2. 
    \end{equation}
\end{proposition}

The proof is in \S\ref{app:layerwise-rebasing-error}. 
Prop.~\ref{prop:layerwise-rebasing-error}  shows that the residual minimised by the spectral feature-alignment term also bounds the layerwise distance between the rebased endpoint and network $B$, up to a projection term and a conditioning factor.
Note that if $\boldsymbol{T}_{l-1}$ is full row rank, then  $\norm{\boldsymbol{W}_l^B
    -
    \boldsymbol{W}_l^{A\to B}}_F \leq \norm{\boldsymbol{E}_l(\boldsymbol{T})}_F \norm{\boldsymbol{T}_{l-1}^{\dagger}}_2$. 
    If $\boldsymbol{T}_{l-1}$ is orthogonal, it reduces to $\norm{\boldsymbol{W}_l^B
    -
    \boldsymbol{W}_l^{A\to B}}_F \leq \norm{\boldsymbol{E}_l(\boldsymbol{T})}_F$.

\subsection{Activation-based spectral re-basin}
\label{sec:Activation-based spectral re-basin}

The same framework can be applied to activations. 
Let $  \boldsymbol{Z}_l^X \in \mathbb{R}^{d_l^X\times N}$  denote the activation at layer $l$ for $N$ training data points, with neurons along rows and examples along columns. We build the graph $G_l^X$ from the rows of $\boldsymbol{Z}_l^X$, compute the graph shift operator $\boldsymbol{\Delta}_l^X$, and use its spectral basis $\boldsymbol{\Phi}_l^X$.

The key difference from weight alignment is that activation matching is local to the layer.
For weights, the map at layer $l$ must also be
compatible with the map at layer $l-1$, since weights connect consecutive layers. For activations, by contrast, we directly align the representations
$
    \boldsymbol{Z}_l^B = \boldsymbol{T}_l\boldsymbol{Z}_l^A$.
Hence no explicit transport by $\boldsymbol{T}_{l-1}$ is needed in the activation feature-matching term.
As we are based on the same intertwined equation from Def.~\ref{def: graph functional alignment}, 
spectral activation alignment is given by Eq.~(\ref{eq: Laplacian alignment spectral}).

To perform activation-based spectral re-basin, we thus need not change the functional alignment term 
and must only change the feature alignment ones to 
$\mathcal{L}_{\text{feat-align}}(\boldsymbol{T}_l) = \lVert \boldsymbol{Z}_l^B - \boldsymbol{T}_l\boldsymbol{Z}_l^A\rVert_F^2$ and spectrally
\begin{equation}
    \qquad
    \mathcal{L}_{\text{spec-feat-align}}(\boldsymbol{C}_l) = \lVert \widehat{\boldsymbol{Z}}_l^B - \boldsymbol{C}_l \widehat{\boldsymbol{Z}}_l^A\rVert_F^2,
\end{equation}
where $\widehat{\boldsymbol{Z}}_l^X$ is the spectral representation of $\boldsymbol{Z}_l$ for GSO $\boldsymbol{\Delta}_l$. 
The objective is then given by both feature and graph functional alignment as in Eq.~(\ref{eq: loss alignment total}), which can be solved explicitly (see \S\ref{sec: Explicit solution to spectral re-basin}). 
Unlike the weight-based formulation, this problem decouples across layers.

Given the spectral solution $\boldsymbol{C}_l^*$, the transformation is given by $\boldsymbol{T}_l^* = \boldsymbol{\Phi}_l^B \boldsymbol{C}_l^*{\boldsymbol{\Phi}_l^A}^\top$ and the aligned activation $\boldsymbol{Z}_l^{A\to B}$, that are mapped activations of $A$ to the basin of those of $B$, is given by
\begin{equation}
    \boldsymbol{Z}_l^{A\to B} = \boldsymbol{T}_l^*\boldsymbol{Z}_l^A = \boldsymbol{\Phi}_l^B \boldsymbol{C}_l^*{\boldsymbol{\Phi}_l^A}^\top \boldsymbol{Z}_l^A.
\end{equation}
Accordingly, we define the transformed weight as 
\begin{equation}
    \boldsymbol{W}_l^{A\to B} = \boldsymbol{T}_l^*\boldsymbol{W}_l^A{\boldsymbol{T}_{l-1}^*}^\dagger.
\end{equation}

The activation-based variant isolates the representational aspect of alignment.
Rather than matching neurons through their incoming parameters, it matches the functions they realise on data. This can be advantageous when two networks
implement similar intermediate representations even if their raw weights are less directly comparable.
At the same time, the resulting maps $\boldsymbol{T}_l$ can be used to induce transported weights, keeping the activation-based method compatible with the weight-space view of re-basin and with the
interpolation barrier bound
developed in the next subsection.

\subsection{Connection to linear path loss barriers }

We now link spectral re-basin to linear path loss barriers.
After finding the maps 
$\boldsymbol{T} = \{\boldsymbol{T}_l^*\}_{l=1}^L$,
we express network $A$ in the coordinate system of network $B$, yielding the rebased parameters $\param^{A\to B}(\boldsymbol{T}) = \{\boldsymbol{W}_l^{A\to B}\}_{l=1}^{L}$.
We then consider the linear interpolation 
\begin{equation}
\boldsymbol{W}_l(t)= (1-t)\boldsymbol{W}_l^{A\to B}+ t\boldsymbol{W}_l^B
\end{equation} for $t\in[0,1]$, and let $\param(t)$ denote the parameter vector along this path.
To analyse when this interpolation induces a small loss barrier, we bound the parameter distance between the rebased model and network $B$ in terms of the layerwise alignment residuals.
We then introduce a layerwise deviation as in Zhou et al. (2023) \citep{zhou2023going}, and relate it to an upper bound on the overall loss barrier.

Let $R_l(\boldsymbol{T}) = \|\boldsymbol{W}_l^B\boldsymbol{T}_{l-1} - \boldsymbol{T}_l\boldsymbol{W}_l^A
\|_F$ be the layerwise alignment residual and let $\Pi_l(\boldsymbol{T}) = \|
\boldsymbol{W}_l^B(
\boldsymbol{I} - \boldsymbol{T}_{l-1}\boldsymbol{T}_{l-1}^{\dagger})\|_F $ be the projection error. 
The layerwise deviation is given by  $\alpha_l(\boldsymbol{T}) = \Pi_l(\boldsymbol{T}) + R_l(\boldsymbol{T})\|
\boldsymbol{T}_{l-1}^{\dagger}\|_2$. 
By Prop.~\ref{prop:layerwise-rebasing-error}, we have $\| \boldsymbol{W}_l^{A\to B} - \boldsymbol{W}_l^B \|_F \le \alpha_l(\boldsymbol{T})$.
Let $\mathcal{L}(\param)$ denote the value of the loss function for the model $\param$ and 
\begin{equation}
\mathcal{B} (\param(t))= \max_{t\in[0,1]} \mathcal{L}(\param(t)) - \max\{\mathcal{L}(\param^{A\to B}(\boldsymbol{T})),
\mathcal{L}(\param^B)\}
\end{equation} be the loss barrier. 
We have the following result. 
\begin{proposition}
    \label{prop:lmc-upper-bound}
    If $\mathcal{L}$ is twice differentiable with $\|\nabla^2\mathcal{L}(\param(t))\|_2 \le \beta$ for $t\in [0,1]$, then the loss barrier $\mathcal{B} (\param(t))$ is bounded by $
        \mathcal{B} (\param(t)) \leq
        \frac{\beta}{8}
        \sum_{l=1}^{L} \alpha_l^2(\boldsymbol{T})$.
\end{proposition}
The proof is in \S\ref{app:proof for lmc-upper-bound}. 
Prop.~\ref{prop:lmc-upper-bound} shows that the linear interpolation barrier is controlled by the layerwise quantities minimised by spectral re-basin. 
Specifically,  the feature term in the spectral objective is both the matching loss in Eq.~(\ref{eq:spectral feature alignment}) and the spectral counterpart in the barrier upper bound.
We remark that since our method can learn rectangular, non-bijective correspondences, matching is directional (see \S~\ref{app:matching_direction}
for further discussion).

We note that Prop.~\ref{prop:layerwise-rebasing-error}  and Prop.~\ref{prop:lmc-upper-bound} are established using the full graph spectrum to provide a complete theoretical characterisation of our framework.
In our experimental studies in the next section, we employ a truncated spectrum for computational efficiency. To bridge this gap between theory and practice, we extend both results to the truncated spectral setting, which accounts for the effects of spectral truncation. The corresponding theoretical analysis are provided in \S\ref{app: The effects of spectral truncation}.

\section{Experimental results}
\label{sec:exp}

We evaluate our methods on matching networks
with both identical widths (\S\ref{sec:Matching on identical architectures}) and different widths (\S\ref{sec:Matching across mismatched widths}), using accuracy or loss along the linear interpolation between matched models as the evaluation criterion (as is standard for weight alignment methods). 
In addition, we examine matching of
asymmetric networks across varying widths (\S\ref{sec: Matching asymmetric networks of different widths}).

Detailed implementation settings, including experimental setup and hyperparameters, are reported in \S\ref{app:exp_detail}.
Additional experiments, including an ablation study, width reduction, end-point preserving, effect of alignment direction, and rank ablation of the graph-spectral contribution,
are presented in \S\ref{app:additional_exp}.

\subsection{Matching on identical architectures}
\label{sec:Matching on identical architectures}

\begin{wrapfigure}[16]{r}{0.62\textwidth}  
\vspace{-5 mm}
     \includegraphics[width=0.62\textwidth]{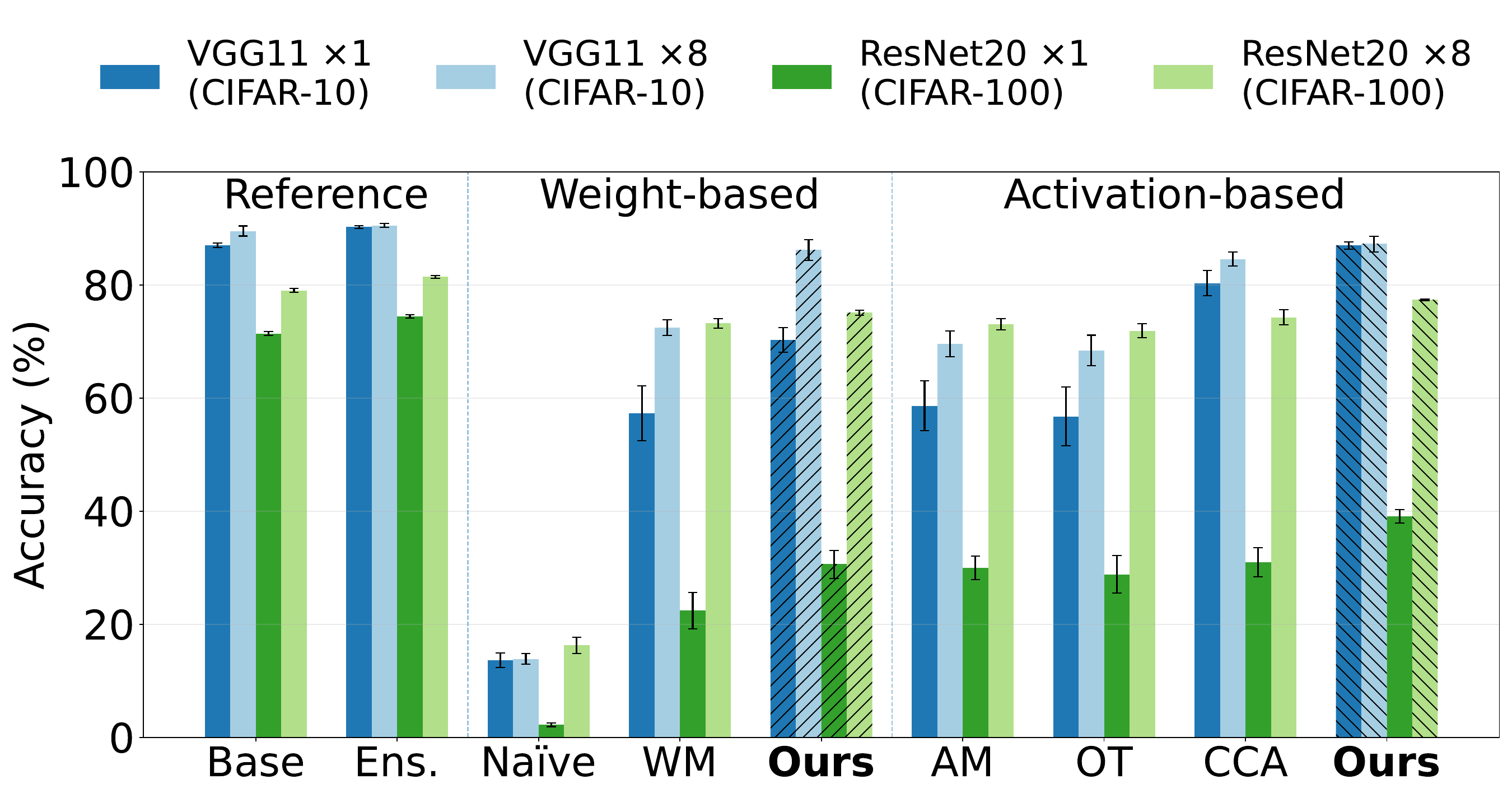}
    \caption{Identical architecture matching. We merge pairs of VGG11 models on CIFAR-10 and ResNet20 models on CIFAR-100, each trained at widths $\times 1$ and $\times 8$. 
    }
    \label{fig:identical_arch_merging_vgg_cifar}
\end{wrapfigure} 
We first evaluate our spectral re-basin method 
where models share the same architecture and the same width, but differ in their random initialisation. Specifically, we consider VGG11 models \cite{simonyan2014very} trained on CIFAR-10 \cite{krizhevsky2009learning} and ResNet20 models \cite{he2016deep} trained on CIFAR-100. Following \cite{stoica2024zipit, horoi2024harmony}, we train models at two widths: the original width ($\times 1$) and an expanded width ($\times 8$); all CIFAR models are trained using a CLIP-style loss \cite{radford2021learning}. 
For each architecture and task, we consider eight pairs of independently trained models. We evaluate the test accuracy at the midpoint of the interpolated parameters, $\frac{1}{2}\param^{A\to B} + \frac{1}{2}\param^B$,
and report the mean and standard deviation across pairs.
We compare our methods against both weight-based and activation-based competing methods. The weight-based baselines include \emph{(i)} direct weight merging without alignment, \emph{(ii)} weight matching, which accounts for neuron permutations \cite{ainsworth2023git}, and \emph{(iii)} our spectral re-basin method based on weights. The activation-based baselines include \emph{(i)} activation matching, which finds permutations based on activations \cite{ainsworth2023git}, \emph{(ii)} OT fusion, which uses optimal transport (OT) \cite{peyre2019computational} to align neurons \cite{singh2020model}, \emph{(iii)} CCA merge \cite{horoi2024harmony}, which aligns models by correlated subspaces from covariance matrices, and \emph{(iv)} our spectral re-basin method based on activations.
In addition, we report the average accuracy of the base models and the accuracy of their ensemble as references.

Fig.~\ref{fig:identical_arch_merging_vgg_cifar} reports classification performance of the interpolated model 
across different random seeds. 
We observe that our spectral re-basin based on activations achieves the strongest merged performance across all settings,  closely approaching the accuracy of the base models in the settings of VGG11 $\times$ 1, VGG11 $\times$ 8, and ResNet20 $\times$ 8. Na\"{i}ve merging performs poorly, while existing weight-based and activation-based matching methods recover only part of the performance of the original models. 
Our spectral re-basin variant based on weights is also competitive, outperforming standard weight matching. This indicates that the spectral re-basin provides a robust alignment mechanism when considering the neurons' graph functional symmetries and intertwining correspondence.

\subsection{Matching across mismatched widths}
\label{sec:Matching across mismatched widths}

We next consider a more challenging setting where the two models have mismatched widths, allowing us to evaluate the utility of our method for aligning models of different widths after mapping them into a common weight space.
We study pairs of models from the same architecture family but with different widths. Specifically, we consider matching a standard-width model to a wider model, as well as matching two progressively wider models, i.e., VGG11 $\times 1 \rightarrow \times 4$, VGG11 $\times 4 \rightarrow \times 8$, ResNet20 $\times 1 \rightarrow \times 4$, and ResNet20 $\times 4 \rightarrow \times 8$. 
We compare against the same baselines as in \S\ref{sec:Matching on identical architectures}. For baselines that are not designed for cross-width matching, 
including na\"{i}ve merging, weight matching, activation matching, and CCA merge, 
we use zero-padding to construct function-preserving networks\footnote{By a \textit{function-preserving expansion}, we mean an embedding of the narrower endpoint into the wider architecture whose input-output function is unchanged before matching or interpolation. This describes preservation of the padded endpoint itself.
Other exact widening constructions are possible, e.g., \cite{chen2015net2net, wei2016network}. We chose zero padding where it is exact as it is deterministic, training-free, and introduces no arbitrary clone allocation or outgoing-weight split.
} with matched dimensionality and denote these variants with a superscript $^*$. 
In addition, as CCA merge operates by aligning subspaces and covariance matrices with different ranks do not belong to the same manifold, we also evaluate a regularised variant that adds $\varepsilon \mI$ and mark this variant with $^\dagger$.

 \begin{wrapfigure}[20]{r}{0.63\textwidth}  
\vspace{-5 mm}
     \includegraphics[width=0.63\textwidth]{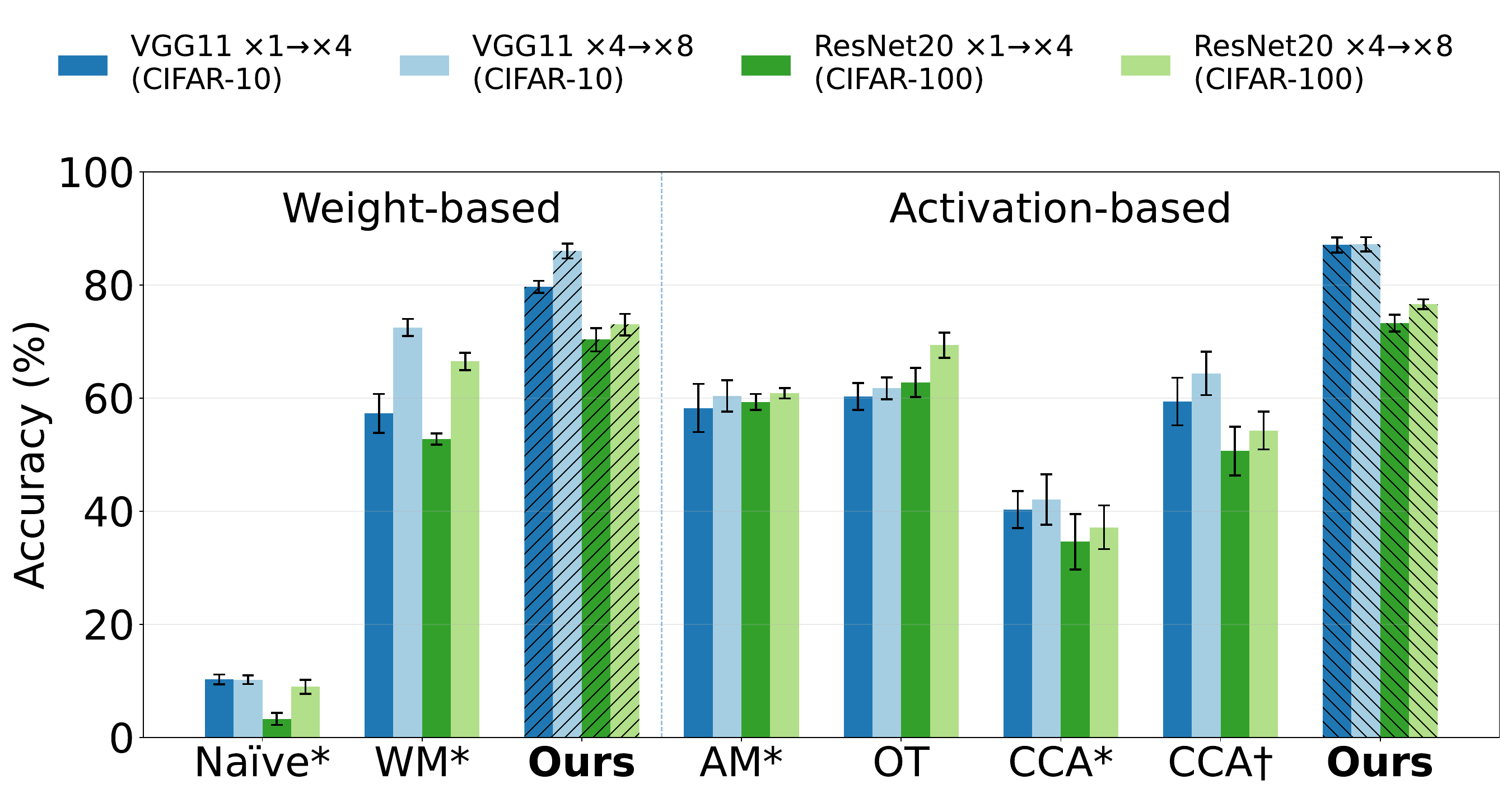}
    \caption{Matching across mismatched widths.
We evaluate cross-width alignment for VGG11 on CIFAR-10 and ResNet20 on CIFAR-100 under width transitions $\times 1 \rightarrow \times 4$ and $\times 4 \rightarrow \times 8$. 
Methods marked with $^*$ use zero-padding to construct function-preserving networks with matched dimensionality, while methods marked with $^\dagger$ use a regularised covariance matrix to support CCA-based alignment across mismatched widths.
    }
    \label{fig:width_scale_arch_merging_vgg_cifar}
\end{wrapfigure} 
 Fig.~\ref{fig:width_scale_arch_merging_vgg_cifar} reports midpoint interpolation accuracy after cross-width matching.
 The spectral re-basin approaches remain highly effective.
 Our activation-based variant outperforms baselines in all cross-width settings, demonstrating that the proposed alignment strategy transfers well beyond the same-width case. In contrast, competing methods 
 recover substantially less performance, indicating that matching dimensionality is not sufficient for robust cross-width merging.  
Note that, although OT fusion can be applied to models with different widths, the resulting transformed networks are not function-preserving (see \S\ref{app:Function-preserving investigation} for further details). 
These results suggest that our method is effective for aligning and merging
same-family models with different widths.

\subsection{Matching asymmetric networks of different widths}
\label{sec: Matching asymmetric networks of different widths}

\begin{wrapfigure}[15]{r}{0.43\textwidth}  
\vspace{-5 mm}
     \includegraphics[width=0.43\textwidth]{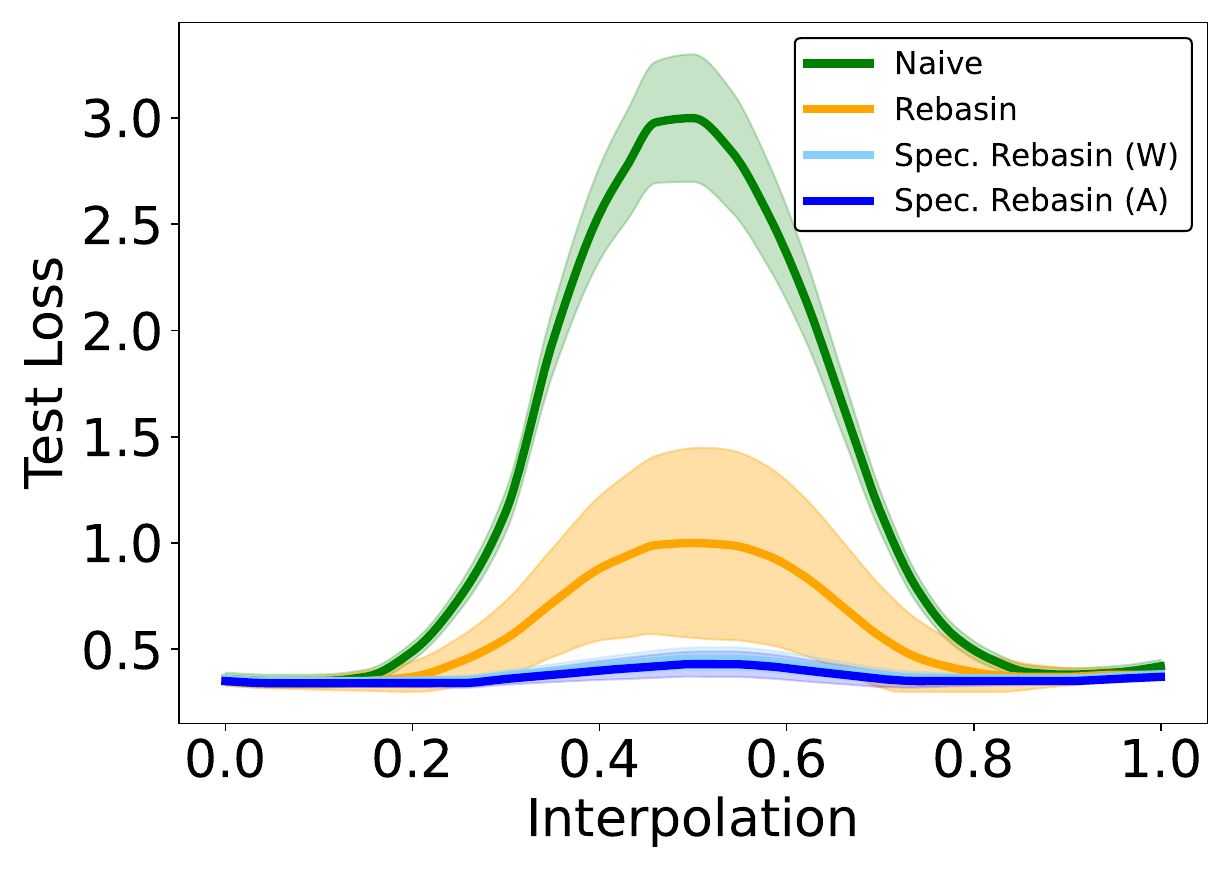}
    \caption{ Interpolation barriers for
    asymmetric ResNet20 cross-width matching on CIFAR-10, from width $\times 4$ to width $\times 8$. 
    }
    \label{fig:lmc_asym_resnet}
\end{wrapfigure} 
Finally, we consider matching asymmetric networks of different widths, where the usual parameter symmetries are explicitly broken \cite{lim2024empirical, burgin2026beyond, ziyin2025remove}. Prior work has shown that asymmetric networks exhibit lower interpolation barriers than standard symmetric networks and can often be merged directly without additional post-processing or explicit alignment. This suggests that breaking parameter symmetries can simplify model merging, improve optimisation, and provide a mechanism for controlling model expressivity. Yet, existing studies have primarily focused on asymmetric networks with the same parameterisation and the same width, sharing the same symmetry-breaking mechanism.
We consider a harder setting: the two endpoints have different widths and are trained with independently sampled symmetry-breaking masks and constants. 
Hence, the networks differ in both \emph{(i)} width and random initialisation and \emph{(ii)} the specific mechanism by which parameter symmetries are broken. 
In this subsection, we examine whether low linear path loss barriers can still be achieved in this setting.

We consider the $\mW$-Asym.\ construction from Lim et al. (2024) \cite{lim2024empirical}. Following Lim et al. (2024) \cite{lim2024empirical}, we evaluate MLPs of widths 128 and 256 on the MNIST dataset \cite{lecun1998mnist}, ResNet20 with width multipliers $\times 4$ and $\times 8$ on CIFAR-10, and GIN \cite{xu2018how} of widths 128 and 256 on the ogbn-arXiv dataset \cite{hu2020open}. For each architecture and task, we measure the midpoint test loss barrier, $\mathcal{L}(\frac{1}{2}\param^{A\to B} +\frac{1}{2}\param^B ) - \frac{1}{2}(\mathcal{L}(\param^{A\to B}) + \mathcal{L}(\param^B))$. As in \S\ref{sec:Matching across mismatched widths}, we use zero-padding to construct function-preserving networks with matched parameter dimensionality before interpolation. We compare our method against the same alignment baselines used in \S\ref{sec:Matching on identical architectures} and \S\ref{sec:Matching across mismatched widths}. We exclude weight matching, since the permutation symmetries exploited by weight matching are explicitly broken in asymmetric networks.

\begin{wrapfigure}[19]{r}{0.65\textwidth}  
\vspace{-7 mm}
     \includegraphics[width=0.62\textwidth]{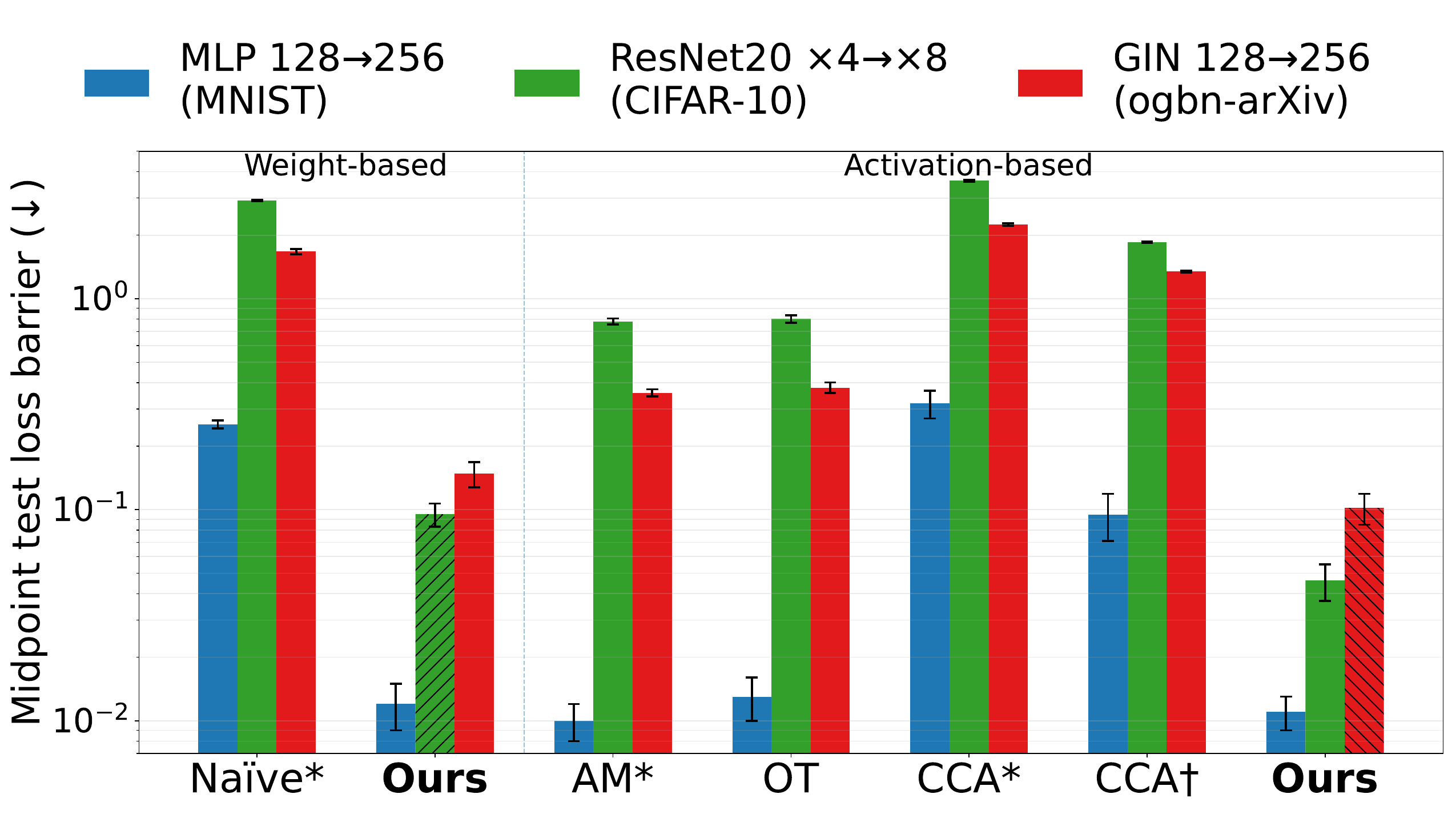}
    \caption{Matching asymmetric networks of different widths. 
The midpoint test loss barrier $(\downarrow)$ is reported. 
Methods marked with $^*$ use zero-padding to construct function-preserving networks with matched parameter dimensionality before interpolation, while methods marked with $^\dagger$ use a regularised covariance matrix for CCA-based alignment across different widths.
    }
    \label{fig:asym}
\end{wrapfigure} 
Fig.~\ref{fig:lmc_asym_resnet} shows the test loss along the linear interpolation path for asymmetric ResNet20 $\times 4 \rightarrow \times 8$ on CIFAR-10.
Fig.~\ref{fig:asym} shows that width mismatch remains a nontrivial challenge even for asymmetric networks. Our methods substantially reduce the barrier. The activation-based variant achieves the lowest barriers on the more challenging CIFAR-10 and ogbn-arXiv benchmarks while remaining competitive on MNIST. Our weight-based variant is also consistently strong. By comparison, activation matching and OT fusion recover only part of the connectivity (on MNIST), while CCA-based variants remain less effective even with regularisation. These results suggest that spectral re-basin can achieve low linear path loss barriers between asymmetric networks when their widths differ.

\section{Conclusions}
\label{sec:conclusions}

We introduced \emph{spectral re-basin}, an operator-theoretic framework for aligning neural weights.
We represent each layer as a graph of hidden units, and study the geometry induced by the corresponding graph shift operator. This construction leads to graph functional symmetries within a single model and intertwining correspondences between different models. Our analysis shows that the spectral alignment residual controls the discrepancy between the rebased and target weights, and further yields an upper bound on the linear interpolation barrier. Empirically, spectral re-basin improves model matching across identical architectures, mismatched-width architectures, and asymmetric networks where explicit parameter symmetries are broken.
These results suggest that weight alignment yielding low linear interpolation barriers need not rely on coordinate-level parameter symmetries alone, but can exploit broader compatibility between the spectral properties of hidden-unit representations.

One limitation of the current framework is that it does not directly address depth mismatch, or cases where one layer in one model should correspond to a composition of several layers in another model. In addition, while the framework provides flexible operator-level correspondences, general dense or rectangular transformations are \textit{not} exact parameter symmetries of nonlinear networks in the same sense as permutations. 
The activation-based variant is \textit{data dependent}: correspondences estimated on a finite alignment distribution may deteriorate on unseen or distribution-shifted inputs.
Hence, the rebased model may only approximately preserve the original function.
A promising future direction is to
extend 
spectral re-basin beyond fixed layerwise correspondences by learning alignments jointly over layers, blocks, or computational subgraphs.
One could also integrate spectral neuron-level correspondences with  architecture-level matching, allowing one-to-many or many-to-one correspondences.
Another promising future direction is to extend the spectral re-basin framework to task-vector merging, where task-specific parameter updates are combined to integrate capabilities from multiple fine-tuned models.

\section*{Acknowledgments}
We thank Leibniz Supercomputing Centre (LRZ) for providing computational resources and 
the reviewing team for their valuable feedback to improve our work.
YEL acknowledges support from the Schmidt Futures Israeli Women’s Postdoctoral Award and the Viterbi Fellowship from the Faculty of Electrical and Computer Engineering at the Technion. 
TD acknowledges support from the Munich Center for Machine Learning (MCML) via the Thomas Bayes Postdoctoral Fellowship. 
DH acknowledges support from the Munich Data Science Institute (MDSI) via the MDSI Doctoral Fellowship. 
This research was supported by an Alexander von Humboldt Professorship.

\bibliographystyle{unsrt}
\bibliography{bib}


\newpage
\appendix

\begin{center}
    \LARGE  \textbf{Supplementary Material}    
\end{center}

\addcontentsline{toc}{section}{Appendices}

\startcontents[appendices]
\printcontents[appendices]{l}{1}{\setcounter{tocdepth}{2}}

\newpage

\section{Preliminaries}
\label{app: Preliminaries}

\subsection{Permutation symmetries}

 Let a neural network be parameterised by $\param \in \paramspace$, where $\paramspace$ denotes the parameter space. We write
$f_{\param} : \mathcal{X} \to \mathcal{Y}$
for the function realized by the network with parameters $\param$, mapping inputs in $\mathcal{X}$ to outputs in $\mathcal{Y}$. A parameter symmetry is a transformation
$\paramsym : \paramspace \to \paramspace$ s.t. $ f_{\paramsym(\param)} = f_{\param}$ for all  $\param \in \paramspace$ \cite{hecht1990algebraic, kuurkova1994functionally, godfrey2022on, grigsby2023hidden, zhao2026symmetry}.
Consider a two-layer multi-layer perceptron (MLP) with parameters
$\param = (\mW_2,\mW_1) \in \paramspace := \mathbb{R}^{d_{\mathrm{out}} \times m} \times \mathbb{R}^{m \times d_{\mathrm{in}}}$,
and output
\begin{equation}
    f_{\param}(\vx) := \mW_2\,\sigma(\mW_1\vx),
    \label{eq:neural_network_def}
\end{equation}
where $\sigma$ is a nonlinear activation applied elementwise, and activations are defined by $\vz_1 = \vx$ and $\vz_{2} = \sigma(\mW_1 \vz_1)$. 
For any permutation $\pi \in S_m$ of the $m$ hidden units, let $\mP_\pi \in \{0,1\}^{m\times m}$ denote the associated permutation matrix. Then the transformation
\begin{equation}
(\mW_2,\mW_1)\mapsto (\mW_2\mP_\pi^\top,\mP_\pi\mW_1)
\end{equation}
is a parameter symmetry.
Thus, permuting the hidden units and applying the inverse permutation in the adjacent layer leaves the realised function unchanged. 
For deeper networks, analogous permutations can be applied independently within each hidden layer. 
This permutation symmetry reflects that hidden units have no intrinsic ordering. 
Analogous symmetries also arise in more modern architectures, such as channel permutations in convolutional neural networks (CNNs), head permutations in multi-head attention, and, more broadly, automorphisms of the underlying computation graph \cite{kofinas2024graph, lim2024graph, lim2024empirical}.

\subsection{Graph signal processing}
\label{app:graph signal processing}

Given a feature matrix $\bm{F}\in\mathbb{R}^{N\times d}$, we construct an undirected graph $G=([N],E,\bm{A},\bm{F})$, where each node $i$ corresponds to a row of $\bm{F}$ and carries feature vector $\bm{F}_{i,:}\in\mathbb{R}^d$. The edge set $E$ is built from local proximity $\lVert \bm{F}_{j,:}-\bm{F}_{i,:}\rVert_2$, e.g., a $k$-nearest-neighbour graph,  and the adjacency matrix $\bm{A}$ is the Gaussian kernel $a_{ij}=\exp(-\lVert \bm{F}_{j,:}-\bm{F}_{i,:}\rVert_2^2/\sigma^2)$, where $\sigma>0$ is a scale parameter, often chosen as the median pairwise distance scaled by a constant factor \cite{gretton2012kernel, zelnik2004self, garreau2017large}. 
Let $\bm{D}$ denote the diagonal degree matrix and let $\boldsymbol{\Delta}$ be a self-adjoint graph shift operator (GSO), such as the graph Laplacian $\bm{L}=\bm{D}-\bm{A}$ or the normalised Laplacian $\bm{N}=\bm{D}^{-1/2}\bm{L}\bm{D}^{-1/2}$ \cite{chung1997spectral, von2007tutorial, shuman2013emerging, ortega2018graph}. 
Writing the eigendecomposition as $\boldsymbol{\Delta}=\boldsymbol{\Phi}\boldsymbol{\Lambda}\boldsymbol{\Phi}^\top$, with eigenvalues ordered by increasing magnitude, the columns of $\boldsymbol{\Phi}$ define the graph Fourier basis and the eigenvalues are the graph frequencies \cite{ortega2018graph, sandryhaila2013discrete, perraudin2017stationary}. 
For a graph signal $\bm{x}\in\mathbb{R}^N$, the graph Fourier transform is $\widehat{\bm{x}}=\boldsymbol{\Phi}^\top\bm{x}$, and a spectral filter $h$ acts as $h(\boldsymbol{\Delta})\bm{x}=\boldsymbol{\Phi}h(\boldsymbol{\Lambda})\boldsymbol{\Phi}^\top\bm{x}$, so that graph convolution is realized as pointwise multiplication in the spectral domain, in direct analogy with the classical convolution theorem \cite{bracewell1986fourier, defferrard2017convolutional, kipf2016semi,bruna2013spectral,levie2018cayleynets,bianchi2021graph}. Moreover, $\boldsymbol{\Delta}$ can be viewed as a discrete analogue of the Laplace-Beltrami operator $\Delta_{\mathrm{LBO}}f=|g|^{-1/2}\partial_i(|g|^{1/2}g^{ij}\partial_j f)$ on a Riemannian manifold \cite{belkin2003Laplacian, belkin2008towards, singer2006graph, hein2005graphs, coifman2006diffusion}.
Note that the corresponding graph operator converges to the underlying manifold Laplace-Beltrami operator \cite{belkin2008towards, singer2006graph, hein2005graphs, ting2010analysis, garcia2020error, von2008consistency}.

Below, we give a dense graph functional shift that is not a permutation. 

\begin{example}
Consider the complete graph on three vertices. Its symmetric normalised
Laplacian is
\begin{equation}
    \bm{\Delta}
    = \frac{3}{2}\mI-\frac{1}{2}\mathbf{1}\mathbf{1}^{\top}.
\end{equation}
The eigenvalue $0$ has eigenspace $\operatorname{span}\{\mathbf{1}\}$, while
the eigenvalue $3/2$ has the two-dimensional eigenspace $\mathbf{1}^{\perp}$. Hence any orthogonal rotation inside $\mathbf{1}^{\perp}$ commutes with $\Delta$. For example,
\begin{equation}
    \mU
    = \frac{1}{3}
    \begin{bmatrix}
        2 & -1 & 2 \\
        2 & 2 & -1 \\
        -1 & 2 & 2
    \end{bmatrix}
\end{equation}
satisfies $\mU^{\top}\mU=\mI$ and $\mU\bm{\Delta}=\bm{\Delta} \mU$. It is dense and is not a permutation matrix. 
\end{example}

\subsection{Graph-functional versus neural-functional}
\label{app: Graph-functional versus neural-functional}

At layer $l$, the neuron graph $G_l$ has one vertex per neuron or channel and
graph-signal space
\begin{equation}
    \mathcal{F}(G_l)
    = \{u:V_l\rightarrow\R\}
    \cong \R^{d_l}.
\end{equation}
A neuron-indexed vector is a function on the graph vertices, where each descriptor coordinate and each activation vector across neurons
is a graph signal. The graph shift operator $\boldsymbol{\Delta}_l$ acts on this function
space, while a correspondence
$T_l:\mathcal{F}(G_l^A)\rightarrow\mathcal{F}(G_l^B)$ maps between two such
spaces. This is the functional map sense in which we use the term
\emph{graph-functional}.

There is also an operator-functional interpretation. For any scalar spectral
function $h$, the operator
\begin{equation}
    h(\boldsymbol{\Delta}_l)=\bm{\Phi}_l h(\boldsymbol{\Delta}_l)\bm{\Phi}_l^{\top}
\end{equation}
is a graph spectral functional, such as a diffusion, smoothing, or filtering
operator. If an orthogonal map $\mU_l$ commutes with $\boldsymbol{\Delta}_l$, then it also
commutes with every such functional
\begin{equation}
    h(\boldsymbol{\Delta}_l)\mU_l=\mU_lh(\boldsymbol{\Delta}_l).
\end{equation}
Thus, the graph operator and all of its scalar spectral filters cannot
distinguish graph signals related by $U_l$, motivating the term
\emph{graph-functional symmetry}.

This terminology does \emph{not} imply preservation of the complete neural
network input-output function $f_{\bm{\theta}}$. A graph-functional symmetry or alignment preserves, exactly or approximately, the operator structure of the constructed neuron graph. Exact neural-function preservation additionally
requires architectural compatibility across adjacent layers and compatibility
with the nonlinearity, for example
$\sigma(\mQ\vz)=\mQ\sigma(\vz)$ on the set of reachable preactivations (see \S\ref{app:Layerwise_graph_spectral_symmetry}). Thus, we use
\emph{symmetry} for square orthogonal commutants and use
\emph{alignment}, \emph{correspondence}, or \emph{intertwiner} for general
nonorthogonal or rectangular maps.

\section{Extended related work}
\label{app:Extended related work}

\subsection{Layers as graphs built from weights or activations}

A number of works represent neural networks or their hidden layers as graphs, but usually for purposes different from alignment and mode connectivity. 
On the weight side, \cite{rieck2018neural} constructs weighted stratified graphs from network parameters and studies their persistent-topological summaries, showing that weight-derived graph structure can serve as a meaningful descriptor of network complexity.
Subsequent work has refined and critiqued this perspective, for example, by analysing limitations of neural persistence and proposing deeper graph-based topological summaries of networks \cite{girrbach2023addressing}.
On the activation side, several papers build graphs whose structure is induced by neuron responses on data. \cite{gebhart2019characterizing} study activation graphs through persistent homology, while \cite{horta2019towards,horta2021extracting} introduce co-activation graphs in which neurons are connected according to statistical dependence or correlation in their activations. Related graph constructions have also been used for monitoring and uncertainty estimation, as in activation-graph persistence methods \cite{lacombe2021topological}, and for topological analysis and visualisation of learned activation spaces \cite{purvine2023experimental,zhou2023visualizing}. A complementary line of work imposes graph structure directly on hidden units as an inductive bias or regularizer, for example, through graph-spectral regularisation of latent representations \cite{tong2019graph}. These works collectively support the idea that hidden layers admit meaningful graph structure, whether extracted from weights, activations, or their induced topology. Our approach builds on this broad viewpoint, but differs in objective: rather than using layer graphs only as summaries for interpretability, topology, or monitoring, we use them as the primary objects for defining layerwise correspondence operators between independently trained networks. Specifically, our graph is built either from the incoming weight vectors or from activations of hidden units, and the resulting graph operators are used to define the spectral transport that underlies re-basin and linear path loss barriers.

\subsection{Graph operators, graph Laplacians, and graph signal processing}

Our method is closely related to the broader literature on graph operators and graph signal processing, which provides the mathematical foundation for treating hidden-layer features as signals supported on a graph. The graph Laplacian and related graph shift operators are the standard objects used to encode the geometry of a graph through their spectra and eigenspaces \cite{chung1997spectral}. In graph signal processing,  signals defined on graph vertices can be analysed, filtered, and compared through the spectral decomposition of the underlying graph operator \cite{shuman2013emerging,ortega2018graph, velich2026learning}. This point of view is central to our framework. Once a layer is represented as a graph of hidden units, built either from incoming weight vectors or from activations, the corresponding graph shift operator provides a canonical notion of layer geometry, and its eigenbasis provides the spectral coordinates in which we estimate alignments. From this perspective, our correspondence maps are not arbitrary linear transforms in feature space, but operators acting on graph signals that are regularised to remain compatible with the graph structure itself.

The spectral viewpoint we adopt also connects to the functional calculus of graph operators developed in spectral graph theory and graph wavelet analysis. Spectral decompositions of graph Laplacians allow one to define graph Fourier modes, graph filters, and multiscale operators that depend on the intrinsic geometry of the graph rather than on any ambient Euclidean coordinates \cite{hammond2011wavelets,shuman2013emerging,ortega2018graph}. Our use of the graph operator is conceptually similar: the Laplacian spectrum is not merely a descriptive summary of the layer graph, but the coordinate system in which graph-compatible correspondences become simple to express. Specifically, the commutator term in spectral re-basin penalises transports that mix incompatible spectral components, so that alignment is encouraged to preserve the action of the graph operator rather than only the raw descriptors. The main difference of our method from standard matching objectives in weight space is that the graph operator is the structural object that defines what it means for two layers to be aligned.

More broadly, our work fits into the geometric deep learning perspective, where graphs, manifolds, and operators are used to express non-Euclidean structure, symmetry, and invariance in learning systems \cite{bronstein2017geometric, bronstein2021geometric}. However, while most of that literature studies how to design neural architectures that process graph-structured data, our goal is different. We use graph operators to study the internal organisation of neural networks themselves. In this sense, the graph is not the input domain but the hidden layer, and the relevant question is not how to perform learning on a graph, but how to compare, align, and transport two independently trained layers in a way that respects their intrinsic operator geometry. This operator-theoretic viewpoint is what makes graph signal processing natural for our setting: it supplies both the language for defining graph functional symmetries and the spectral tools needed to construct the layerwise transports used in spectral re-basin.

\subsection{Graph functional symmetries and operator-level transformations}

Our framework is also related to a broader line of work that studies symmetry and correspondence at the level of graph operators rather than only at the level of node permutations. A particularly close connection is the notion of \emph{graph functional shifts} \cite{lin2024equivariant, lin2026adaptive}, where the relevant symmetries are orthogonal operators commuting with a graph shift operator and therefore need not be induced by explicit node permutations. This perspective is important for our work because it provides the right language for moving beyond the classical re-basin story: once a layer is represented as a graph, the natural symmetry group is no longer the full permutation group, but the set of operator transformations that preserve the graph-functional structure of the layer. In a related direction, \cite{pearcecrump2024graph} emphasises that meaningful permutation symmetries on a graph are restricted by its automorphism group, reinforcing the point that arbitrary coordinate permutations are too broad once graph structure is taken seriously. Our notion of graph functional symmetry builds on this shift in viewpoint, but is tailored to neural alignment: rather than using graph symmetries to design equivariant architectures, we use them to define which layerwise transformations should count as structure-preserving correspondences between trained networks.

At the level of correspondence, our work is also closely connected to the functional map literature, where maps between objects are represented as linear operators between spaces of functions. The foundational work of \cite{ovsjanikov2012functional} showed that correspondences between shapes can be encoded as small linear maps in spectral coordinates, and that structural constraints such as operator commutativity provide an effective way to regularise these maps. This idea was developed further by works such as \cite{nogneng2017informative}, which enforce descriptor preservation through commutativity constraints, and \cite{ren2019structured}, which introduces structured regularisation terms for functional map estimation. Our spectral re-basin framework inherits this operator-level philosophy, but applies it to a different setting. The carrier set is not a geometric surface or a sample manifold, but hidden units in a neural layer, represented as a graph built from weights or activations. The unknown correspondence is therefore not a map used for shape matching or retrieval, but a layerwise transport that reparameterizes one network in the coordinates of another. In this sense, our method imports the functional map tool into the re-basin problem: the spectral correspondence matrix plays the role of a functional map, the Laplacian commutator term enforces graph compatibility, and the resulting operator is then pushed back into parameter space to construct transported models and study linear path loss barriers.

What distinguishes our setting from these prior works is therefore not the use of spectral operators itself, but the downstream role of the operator. In graph symmetry and equivariance work, the operator defines admissible transformations of graph signals or graph neural networks. In functional map methods, the operator is the main output and is judged by the quality of the recovered correspondence. In our case, the operator is an intermediate object inside a broader alignment pipeline: it is estimated so that two independently trained networks become comparable in a common layerwise coordinate system, and it is evaluated by the quality of the transported endpoint and the interpolation barrier that remains after rebasing. This explains why graph functional symmetries and operator-level commutativity are so useful for our method: they provide a principled extension of permutation symmetry to non-bijective, graph-structured neural correspondences, while remaining directly tied to the re-basin and linear path loss barriers objectives of this paper.

\subsection{Graph alignment, spectral matching, and operator-level correspondences}

Our notion of layerwise alignment is related to a long line of work on graph matching and spectral correspondence, but differs in both its object of alignment and its downstream goal. Classical graph matching methods sought node correspondences directly, often through combinatorial formulations or spectral relaxations of matching objectives. Early spectral approaches such as \cite{umeyama2002eigendecomposition}  showed that graph spectra can be useful for hard graph matching, while later work surveyed graph matching as a broad pattern recognition problem and developed spectral matching procedures based on adjacency or Laplacian eigenvectors and partitions \cite{conte2004thirty,qiu2006graph}. Similar to these approaches, we use graph operators and their spectra to move beyond raw coordinate comparisons. However, our goal is not to recover a node permutation between two external graphs. Instead, the graphs are internal neural layers, and the purpose of the spectral correspondence is to define a transport that makes two trained networks comparable for re-basin and linear path loss barriers.

A closer conceptual related work is the operator-level correspondence view developed in the functional map literature. Functional maps represent correspondences as linear maps between spaces of functions rather than as
pointwise assignments, and regularise these maps through compatibility with intrinsic operators such as Laplace-Beltrami operators \cite{ovsjanikov2012functional}. In this language, our condition $\bm{\Delta}_l^B \mT_l \approx \mT_l \bm{\Delta}_l^A$ is naturally interpreted as an intertwining relation between two graph signal spaces. Subsequent work in functional maps expanded this perspective to descriptor-preserving commutativity, structured regularisation, soft correspondences, partial correspondences, and coupled bidirectional maps \cite{nogneng2017informative,ren2019structured,solomon2013dirichlet,rodola2017partial,eynard2016coupled}. These works are directly relevant to our setting because they show that useful correspondences need not be exact bijections and need not be represented as hard pointwise matches. They can instead be structured linear operators constrained by the intrinsic operators of the domains. Our method adopts this operator-theoretic viewpoint, but applies it to a different setting: the carrier sets are graphs of hidden units built from weights or activations, and the learned operator is ultimately used to transport model parameters rather than only to recover a geometric or combinatorial correspondence.

Another line of related work is graph matching and operator correspondence provided by GRASP \cite{hermanns2021grasp,hermanns2023grasp}, which transfers the functional-map philosophy from continuous shapes to discrete graphs. In GRASP, graph alignment is formulated as the problem of finding a mapping between functions on graph nodes, using Laplacian eigenvalues and eigenvectors to capture multiscale structural information and then recovering node alignments from these corresponding functions \cite{hermanns2021grasp,hermanns2023grasp}. This is close to our framework, because it shows that graph alignment can be posed directly at the level of graph operators rather than only through node-wise assignments. The key difference is again the downstream role. In GRASP and related graph-alignment methods, the recovered map is evaluated as a graph correspondence in its own right. In our case, the correspondence operator is only an intermediate object inside a broader re-basin pipeline: it is estimated so that one trained network can be transported into the coordinates of another, or into a shared comparison architecture, and is then evaluated by the quality of the transported endpoint and the interpolation barrier that remains after rebasing.

More recent extensions of the functional-map viewpoint into learning and representation alignment further support this perspective. Deep functional maps cast dense correspondence as structured prediction in the space of functional operators, while latent functional maps extend the same formalism to the alignment of learned latent spaces and representations \cite{litany2017deep,fumero2024latent,cheng2024zero}. These works reinforce the idea that operator-level correspondences can be estimated in settings far beyond classical shape matching. Our method is closest to them in spirit, but differs in three respects that are central to the present paper: \textit{(i)} the domains being aligned are neural layers represented as graphs of hidden units rather than shapes, generic graphs, or latent sample clouds, \textit{(ii)} the learned map is designed to support parameter transport rather than only representation transfer, and \textit{(iii)} the quality of the map is judged by re-basin and linear path loss barriers rather than by retrieval or matching accuracy. This provides the mathematical backdrop
for our notion of intertwining correspondence: spectral re-basin brings spectral graph matching and functional-map regularisation into the \emph{weight-space alignment} problem, and uses the resulting operator not as an end in itself but as the mechanism for constructing meaningful low-barrier interpolations between trained networks.

\subsection{Recent findings on permutations, multiple models, and width for linear path loss barriers}

Recent theoretical work by Ito et al. \cite{ito2025analysis, ito2025linear, ito2026do} further clarifies the role of permutations in linear mode connectivity and is closely related to the perspective adopted in our paper. Their analysis of permutation-based weight matching shows that its effectiveness is not well explained by a simple reduction of Euclidean distance between two models, rather, the important effect is that the permutation reorganises structurally relevant directions in weight space, so that the interpolated model better preserves the functional directions that matter for prediction \cite{ito2025analysis}. This interpretation is compatible with our viewpoint: what matters for connectivity is not arbitrary closeness in parameter space, but whether the transformation aligns the directions and layerwise structures that control model behaviour. Ito et al.\ also extend the permutation-based picture from two models to the multi-model setting, showing that pairwise permutation search does not automatically yield a coherent common basin for several independently trained models and that multi-model connectivity requires a coordinated alignment procedure \cite{ito2025linear}. This resonates with our extension of spectral re-basin to multiple networks (see \S\ref{app:Matching multiple networks}), where the objective is likewise to move beyond isolated pairwise matches and construct a shared comparison space. At the same time, their recent width-based analysis shows that sufficiently wide networks can exhibit strong linear mode connectivity even without explicitly searching for permutations \cite{ito2026do}. This result is complementary to our framework: it suggests that permutations are not the only mechanism behind low-barrier interpolation, while our method asks what more general notion of layerwise correspondence should replace permutations once one leaves the strict same-width setting. These works sharpen the current picture of linear path loss barriers: permutation matching can be structurally meaningful, multi-model connectivity demands coordinated alignment, and width can itself promote connectivity, but these observations still leave open the broader non-bijective setting that motivates our operator-level, graph-based notion of correspondence.

\section{Additional background}

\subsection{Parameter symmetries}

We briefly review the classical notion of parameter symmetry in neural networks \cite{zhao2026symmetry} and explain how it relates to re-basin. The main argument is that many apparently different parameter vectors can represent exactly the same function. As a consequence, raw Euclidean distance in weight space is not a faithful measure of functional proximity \cite{ito2025analysis}, and interpolation barriers can arise from coordinate choices rather than from true separation in function space. This is the motivation of permutation-based re-basin, and also the reason why our method seeks a more general notion of layerwise correspondence once exact coordinate symmetries become too restrictive.

For simplicity, we consider feed-forward networks without biases. Let 
\begin{equation}
    \mW_l \in \mathbb{R}^{d_l \times d_{l-1}} \text{ for } l=1,\ldots,L,
\end{equation}
and define the network by
\begin{equation}
    \vz_0(\vx)=\vx,\quad
    \vz_l(\vx)=\sigma_l(\mW_l \vz_{l-1}(\vx)) \text{ for } l=1,\ldots,L-1,
\end{equation}
with output
\begin{equation}
    f_{\param}(\vx)=\mW_L \vz_{L-1}(\vx), \quad \param = (\mW_1, \ldots, \mW_L).
\end{equation}
Throughout, each hidden activation $\sigma_l$ acts coordinatewise.

\begin{proposition}
\label{prop:layerwise-change-of-coordinates}
    Let $\mT_0=\mI_{d_0}$ and $\mT_L=\mI_{d_L}$. 
    In addition, let $\mT_l \in \mathbb{R}^{d_l\times d_l}$ be invertible for $l=1,\ldots,L-1$. 
    Suppose that the activations commute with these hidden coordinate changes, i.e., 
    \begin{equation}
    \label{eq:exact-layerwise-change}
        \sigma_l(\mT_l \vz)=\mT_l \sigma_l(\vz) \text{ for all } \vz\in\mathbb{R}^{d_l}, \quad, l=1,\ldots,L-1.
    \end{equation}
    Let the transformed weights be denoted by $\widetilde{\mW}_l
    =
    \mT_l \mW_l \mT_{l-1}^{-1}$ for $l=1,\ldots,L$.
    Then, $f_{\widetilde{\param}}(\vx)= f_{\param}(\vx)$ for all $\vx$. 
\end{proposition}
\begin{proof}
    We prove by induction that 
    \begin{equation*}
        \widetilde{\vz}_l(\vx)=\mT_l \vz_l(\vx) \text{ for }l=0,\ldots,L-1,
    \end{equation*}
    where $\widetilde{\vz}_l$ is  the hidden activations of the transformed network.
    The claim is trivial for $l=0$, since $\mT_0=\mI_{d_0}$. 
    Assume it holds at layer $l-1$, then
    \begin{equation*}
        \begin{aligned}
    \widetilde{\vz}_l(\vx)
    &=
    \sigma_l(\widetilde{\mW}_l \widetilde{\vz}_{l-1}(\vx))
    \\
    &=
    \sigma_l(\mT_l \mW_l \mT_{l-1}^{-1} \mT_{l-1} \vz_{l-1}(\vx))
    \\
    &=
    \sigma_l(\mT_l \mW_l \vz_{l-1}(\vx))
    \\
    &=
    \mT_l \sigma_l(\mW_l \vz_{l-1}(\vx))
    \\
    &=
    \mT_l \vz_l(\vx).
\end{aligned}
    \end{equation*}
    At the output layer,
\begin{equation*}
    \begin{aligned}
    f_{\widetilde{\param}}(\vx)
    &=
    \widetilde{\mW}_L \widetilde{\vz}_{L-1}(\vx)
    \\
    &=
    \mT_L \mW_L \mT_{L-1}^{-1} \mT_{L-1} \vz_{L-1}(\vx)
    \\
    &=
    \mW_L \vz_{L-1}(\vx)
    =
    f_{\param}(\vx),
\end{aligned}
\end{equation*}
\end{proof}

Prop.~\ref{prop:layerwise-change-of-coordinates} shows that exact symmetry arises from hidden coordinate changes that commute with the nonlinear activation.

\begin{corollary}[Hidden-unit permutation symmetry]
    Let $\mP_l\in\mathbb{R}^{d_l\times d_l}$ be permutation matrices for $l=1,\ldots,L-1$, and let $\mP_0=\mI_{d_0}$ and $\mP_L=\mI_{d_L}$.
    Since coordinatewise activations commute with permutations, i.e., 
    \begin{equation}
          \sigma_l(\mP_l \vz)=\mP_l \sigma_l(\vz),
    \end{equation}
    the transformed weights $\widetilde{\mW}_l
    =
    \mP_l \mW_l \mP_{l-1}^{\top}$ for $l=1,\ldots,L$ leads to an exact parameter symmetry, i.e., $f_{\widetilde{\param}}(\vx)= f_{\param}(\vx)$ for all $\vx$. 
\end{corollary}

This is the symmetry class used in weight-based permutation \cite{entezari2022the, ainsworth2023git}. 
Two independently trained models may therefore represent similar functions but use different hidden-unit orderings, which makes them look artificially far apart in parameter space until one network is permuted into the coordinates of the other.

\begin{corollary}[Positive diagonal scaling symmetry]
Assume that every hidden activation $\sigma_l$ is positively homogeneous, that is, 
\begin{equation}
    \sigma_l(\alpha \vz)=\alpha \sigma_l(\vz) \text{ for all }\alpha>0, 
\end{equation}
e.g., ReLU. Let $\mD_l\in \mathbb{R}^{d_l\times d_l}$ be diagonal matrices with strictly positive diagonal entries for $l=1,\ldots,L-1$ and set $\mD_0=\mI_{d_0}$ and $\mD_L=\mI_{d_L}$. 
Then, 
\begin{equation}
    \sigma_l(\mD_l \vz)=\mD_l \sigma_l(\vz),
\end{equation}
and the transformed weights $\widetilde{\mW}_l
    =
    \mD_l \mW_l \mD_{l-1}^{\top}$ for $l=1,\ldots,L$ leads to $f_{\widetilde{\param}}(\vx)= f_{\param}(\vx)$ for all $\vx$. 
\end{corollary}

This corollary highlights that even in standard multilayer networks, there may be continuous exact symmetries, not only discrete ones. From the standpoint of alignment, this means that the space of function-preserving reparameterizations can be richer than hidden-unit relabeling alone. Our method is motivated by an even broader point: once one moves to different widths, split-clone relations, or deliberately asymmetric architectures, exact coordinate-level symmetries may disappear or become too small to explain the observed connectivity, and one needs a more flexible layerwise notion of correspondence.

Although the classical parameter symmetry viewpoint explains why raw weight-space comparisons can be misleading, it is too restrictive for the settings studied in this paper. First, exact layerwise changes of coordinates as in Eq.~(\ref{eq:exact-layerwise-change}) require square invertible maps $\mT_l$. This already rules out width mismatch, where $d_l^A \neq d_l^B$ and no such exact coordinate symmetry can exist between the two layers. Second, exact parameter symmetries are coordinate-level statements. They say that two parameterisations implement the same function, but they do not tell us how to align two different functions that have similar hidden structure without being equivalent. Third, recent work suggests that strong linear mode connectivity may persist even when explicit permutation symmetry is weakened or removed, for example in sufficiently wide or asymmetric models \cite{ito2026do, lim2024empirical, ziyin2025remove}. This indicates that connectivity should not be identified with permutation symmetry alone. These limitations motivate the viewpoint adopted in our paper. We keep the layerwise transport form inspired by exact symmetries, but replace exact coordinate commutation by graph-functional compatibility. In this way, spectral re-basin can be viewed as a generalisation of classical parameter symmetry: when exact hidden-unit relabelings are available, they are included as special cases, while in non-bijective or symmetry-broken settings the method seeks a broader operator-level correspondence that still preserves the layerwise geometry relevant for interpolation.

\subsection{Functional calculus}

We briefly review the functional calculus and the spectral viewpoint adopted throughout the paper.

\paragraph{Spectral decomposition of self-adjoint operators.}
Let $\bm{\Delta}$ be a self-adjoint operator on a finite-dimensional Hilbert
space, for example a real symmetric matrix
$\bm{\Delta}\in\mathbb{R}^{N\times N}$ or a Hermitian matrix
$\bm{\Delta}\in\mathbb{C}^{N\times N}$. By the spectral theorem, there exists
an orthonormal basis of eigenvectors and a diagonal matrix of real eigenvalues
such that
\[
    \bm{\Delta}
    =
    \bm{\Phi} \bm{\Lambda} \bm{\Phi}^*,
    \qquad
    \bm{\Lambda}=\operatorname{diag}(\lambda_1,\ldots,\lambda_N),
\]
where the columns $\bm{\phi}_1,\ldots,\bm{\phi}_N$ of $\bm{\Phi}$ satisfy
\[
    \bm{\Delta}\bm{\phi}_i=\lambda_i \bm{\phi}_i.
\]
Equivalently, $\bm{\Delta}$ admits the spectral expansion
\[
    \bm{\Delta}
    =
    \sum_{i=1}^N \lambda_i \mP_i,
    \qquad
    \mP_i := \bm{\phi}_i \bm{\phi}_i^*,
\]
where $\mP_i$ is the orthogonal projector onto the $i$-th eigendirection.

In the graph setting, $\bm{\Delta}$ is typically chosen to be a graph shift
operator, such as a graph Laplacian, a normalised Laplacian, or a symmetrised adjacency-type operator. Its eigenvectors provide the graph Fourier basis, and its eigenvalues play the role of graph frequencies
\cite{shuman2013emerging,ortega2018graph,chung1997spectral}.

\paragraph{Functional calculus.}
Once $\bm{\Delta}$ has been diagonalised, any scalar function defined on its spectrum can be applied to the operator by acting on the eigenvalues. 
Namely, if $f:\mathbb{R}\to\mathbb{C}$ is defined on the spectrum
$\sigma(\bm{\Delta})=\{\lambda_1,\ldots,\lambda_N\}$, then
\begin{equation}
    f(\bm{\Delta})
    :=
   \bm{\Phi} f(\bm{\Lambda})\bm{\Phi}^*,
    \qquad
    f(\bm{\Lambda})
    :=
    \operatorname{diag}(f(\lambda_1),\ldots,f(\lambda_N)).
    \label{eq:functional-calculus}
\end{equation}
Equivalently,
\begin{equation}
    f(\bm{\Delta})
    =
    \sum_{i=1}^N f(\lambda_i) \mP_i.
    \label{eq:functional-calculus-projectors}
\end{equation}
Thus one may think of $f(\bm{\Delta})$ as being obtained in three steps:
diagonalize $\bm{\Delta}$, apply $f$ to the eigenvalues, and transform back
to the original basis.
This construction is basis-independent and depends only on the operator and the
function $f$. Note that functions of $\bm{\Delta}$ always commute with
$\bm{\Delta}$:
\[
    f(\bm{\Delta})\bm{\Delta}
    =
    \bm{\Delta}f(\bm{\Delta}),
\]
since both are diagonal in the same eigenbasis.

\paragraph{Graph Fourier transform and scalar spectral filters.}
Let $\bm{\Delta}$ be a graph shift operator with eigendecomposition
\[
    \bm{\Delta} = \bm{\Phi} \bm{\Lambda} \bm{\Phi}^\top
\]
in the real symmetric case. For a graph signal $x\in\mathbb{R}^N$, its graph Fourier coefficients are
\[
    \widehat{\vx} = \bm{\Phi}^\top \vx.
\]
A scalar spectral filter is obtained by choosing a function
$f:\mathbb{R}\to\mathbb{R}$ and defining
\[
    f(\bm{\Delta})x
    =
    \bm{\Phi} f(\Lambda) \bm{\Phi}^\top \vx
    =
    \sum_{i=1}^N f(\lambda_i)\, \bm{\phi}_i \bm{\phi}_i^\top x.
\]
Thus each graph Fourier mode $\bm{\phi}_i$ is preserved as a spatial direction, while its amplitude is reweighted by the scalar response $f(\lambda_i)$. In this sense, spectral filtering on a graph is the direct analogue of frequency-domain
filtering in classical Fourier analysis \cite{bracewell1986fourier,hammond2011wavelets}.

Note that if
\[
    f(\lambda)=\sum_{k=0}^K a_k \lambda^k,
\]
then
\[
    f(\bm{\Delta})
    =
    \sum_{k=0}^K a_k \bm{\Delta}^k.
\]
This provides an operator expression in the original vertex basis and shows that many graph filters can be implemented without computing the full eigendecomposition.

\section{Technical comparison to OT fusion, CCA merge, and latent functional maps}
In this section, we distinguish our approach in detail from OT fusion \cite{singh2020model}, CCA merge \cite{horoi2024harmony}, and latent functional maps \cite{fumero2024latent}:
although all aim to generalise beyond permutations, they rely on different structural priors and solve different alignment problems.

\subsection{Comparison to OT fusion}

In this subsection, we compare optimal-transport (OT) fusion \cite{singh2020model, ferbach2024proving, imfeld2024transformer} and spectral re-basin in the setting studied in this paper. The two approaches address the same high-level question: how can one align two layers when the correspondence between hidden units is not necessarily bijective? However, they formalise this question in different mathematical languages, and this difference propagates through the entire pipeline.

At a coarse level, OT fusion views a layer as a finite collection of atoms, typically neurons or channels,  with a local pairwise transport cost. The unknown object is a coupling that redistributes mass from the source atoms to the target atoms while satisfying marginal constraints. Spectral re-basin, by contrast, views a layer as a graph of hidden units endowed with an intrinsic operator geometry. The unknown object is a linear correspondence operator that should both align the chosen descriptors and approximately preserve the action of the graph shift operator.
The distinction can be summarised informally as follows:
OT fusion matches mass under a local cost, whereas spectral re-basin matches linear operators under a graph-functional compatibility condition. This does not mean that OT is ignorant of geometry. OT can encode
geometry through the choice of the cost matrix, yet once the pairwise cost and marginals are fixed, the OT optimisation problem has no additional global structural condition analogous to the intertwining penalty used in spectral re-basin.

\paragraph{Conceptual distinction.}

The first conceptual difference lies in what is considered invariant under the alignment. In OT, what matters is whether mass can be transported cheaply from source atoms to target atoms. The notion of similarity is therefore local and pairwise: two neurons are considered compatible if their transport cost is small, and a whole alignment is considered good if the total transport cost is small while respecting the row and column marginal constraints.
In spectral re-basin, the notion of similarity is more global. A layer is treated as a graph whose hidden units carry signals and whose structure is represented by a graph shift operator
$\bm{\Delta}_l$. The goal is to align both features, such as activations or weight vectors, and the way the layer behaves as a graph signal space. This is why the correspondence map $\mT_l$ is encouraged to satisfy an intertwining relation of the form $
    \bm{\Delta}_l^B \mT_l \approx \mT_l \bm{\Delta}_l^A$.
Equivalently, in the spectral basis, $ \bm{\Lambda}_l^B \mC_l \approx \mC_l \bm{\Lambda}_l^A$, where $\mT_l = \bm{\Phi}_l^B \mC_l {\bm{\Phi}_l^A}^{\top}$.
Thus OT and spectral re-basin preserve different kinds of structure. OT preserves marginals and low local cost. Spectral re-basin preserves descriptor agreement with approximate graph functional symmetry.

A second conceptual difference is the admissible form of the correspondence. OT couplings are nonnegative by construction and are constrained to preserve mass. Spectral re-basin places no such constraints on the correspondence map. The learned operator may change sign, may be rectangular, and need not preserve total mass. Note that this flexibility is important in the width-mismatch settings. 

A third difference is what each method is trying to achieve downstream. In OT fusion, the coupling is usually used directly to average or fuse parameters. In spectral re-basin, the learned correspondence is used to transport one model into the coordinate system of another model, or into a shared comparison architecture, before studying endpoint quality and linear interpolation barriers.

\subsection{Comparison to CCA merge}

We next compare CCA merge \cite{horoi2024harmony} with spectral re-basin. Note that both CCA merge and our spectral re-basin share the same motivation at a high level: both start from the observation that one-to-one permutation matching is often too restrictive \cite{entezari2022the, ainsworth2023git, stoica2024zipit}. In many layers, especially when features are distributed or partially redundant, a useful alignment may require
dense linear combinations of neurons rather than a strict relabeling of coordinates. However, once one moves beyond permutations, the two methods generalise the classical re-basin story in different directions \cite{raghu2017svcca, kornblith2019similarity}.

CCA merge generalises permutations by searching for correlated subspaces \cite{hotelling1992relations, hardoon2004canonical, uurtio2017tutorial}, following from the observation that two models need not match neuron by neuron, and instead, they may realise similar representations after projecting into suitable linear combinations of their features (based on covariance matrices). 
Our spectral re-basin generalises permutations in a different way. Rather than centring the problem on
cross-covariance, it asks for a correspondence operator that aligns the chosen descriptors while also approximately preserving the graph-functional
structure of the layer. Thus the contrast is not simply ``dense'' versus ``sparse'' matching. It is a contrast between two different structural notions of alignment: covariance geometry in CCA, and operator geometry in spectral re-basin.

\paragraph{Conceptual distinction.}

The first conceptual difference is how each method models a hidden layer. In CCA merge, a layer is treated as a feature space whose meaningful directions may be dense linear combinations of neurons. The object of interest is the covariance structure of these features across examples, and alignment is defined by finding directions in the two models that are maximally correlated.
Thus, CCA merge focuses on shared subspaces: if two models have the same representation up to different dense linear mixtures, CCA is designed to recover those mixtures.

In our spectral re-basin, a layer is treated as both a feature space and a graph signal space. The hidden units form a graph structure built from activations or weights, and this graph is represented by a graph shift
operator $\bm{\Delta}_l$. The correspondence is then asked to do two things at the same time: fit the descriptors of the two layers and respect the action of the graph shift operators. In other words, spectral re-basin is looking for directions that remain meaningful with respect to the layerwise relational geometry.

This leads to a second conceptual distinction. CCA is most naturally suited to settings where the relevant common structure is distributed across many neurons
and can be captured by a correlated latent subspace. Spectral re-basin is most naturally suited to settings where the global organisation of the layer matters,
for example,  when one wants the alignment to remain coherent under width mismatch, split-clone structure, or other non-bijective relations that are better described at the level of graph operators of the functionals than at the level of pairwise correlations alone.

\subsection{Comparison to latent functional maps}

Finally, we compare Latent Functional Maps (LFM)  \cite{fumero2024latent} and our spectral re-basin framework in detail. 
The comparison is important because the two methods share part of the same spectral toolbox \cite{ovsjanikov2012functional, belkin2008towards}: both use graph Laplacians, spectral bases, and the functional-map formalism. For that reason, a superficial reading could suggest that spectral re-basin is simply LFM applied to a different dataset or with a different loss. That is not the right interpretation. The two approaches share a mathematical language, but they act on different carrier sets, optimise different objectives, and are
designed for different downstream questions.

At a high level, LFM studies the relation between representational spaces. Given two latent spaces $X_1$ and $X_2$, it treats samples from those spaces as points lying on two manifolds $\mathcal{M}_1$ and $\mathcal{M}_2$, approximates these manifolds by kNN graphs built on the \emph{samples}, and then estimates a functional map between the corresponding spaces of functions. The resulting map is used to compare spaces, recover correspondences, and transfer representations in tasks such as retrieval and stitching \cite{lenc2015understanding, bansal2021revisiting, moschella2023relative}. Spectral re-basin asks a different question. Our nodes are not samples in latent space, instead, they are \emph{hidden units within a layer}, $ \mW_l^X \in \mathbb{R}^{d_l^X \times d_{l-1}^X}$, where the $d_l^X$ rows of $\mW_l^X$ are the incoming weight vectors of the neurons in that layer. The graph is not intended to approximate a sample manifold, but to encode the relational geometry of neurons. The functional map is therefore not an end in itself. It is an intermediate object used to construct a layerwise transport, rebase one network into the coordinates of another (or a shared comparison architecture), and then analyse the resulting endpoint and linear interpolation path.

In short, LFM asks how two representational spaces are related. On the other hand, spectral re-basin is a \emph{weight-space learning} method \cite{andrychowicz2016learning, eilertsen2020classifying, unterthiner2020predicting, schurholt2022hyper, kahana2024deep, navon2024equivariant, shamsian2024improved, zhou2023neural, li2020representation}: it learns layerwise correspondence operators only as an intermediate step toward transporting model parameters into a common comparison architecture, where linear interpolation barriers can be analysed.
Hence, the scientific object being aligned is different.

\paragraph{Conceptual distinction.}
The distinction from LFM to our spectral re-basin explains why the theoretical statements in this paper are specific to low linear path loss barriers.

First, our results are about transporting model parameters. The map estimated by spectral re-basin is for the  transported endpoint $
    \mW_l^{A\to B} = \mT_l \mW_l^A \mT_{l-1}^{\dagger}$
and by the loss barrier along the induced linear path. LFM does not by itself provide such a parameter transport or such a barrier analysis, because its main object is a relation between representational spaces rather than a relation between parameterisations of full networks.

Second, our non-bijective theory is layerwise and support-aware. In width-mismatch or split-clone settings, the relevant object is often a rectangular transport supported on a non-bijective relation between hidden units. LFM is designed primarily for representation alignment, correspondence recovery, and transfer between latent spaces, and  partial or non-bijective mappings are explicitly noted there as a
limitation of the current framework rather than the main organising use case.

Third, we demonstrate a utility for operator compatibility without exact parameter symmetry. The learned map is evaluated by whether it produces a good transported model and a low-barrier interpolation path, not by retrieval, stitching, or latent transfer quality. LFM is naturally coupled to the latter tasks, whereas spectral re-basin is naturally coupled to the former.

\section{Proofs}
\label{app:proofs}

We include the proof of our theoretical result for the proposed spectral re-basin presented in \S\ref{sec:proposed_method}. The numbering of the statements follows the numbering used in the paper. For convenience, we restate the claim of each statement before giving its proof.

\subsection{Proof of Proposition~\ref{prop:spectral-intertwiner}}
\label{app:proof spectral-intertwiner}
\paragraph{Proposition~\ref{prop:spectral-intertwiner}.}
\textit{Let $\boldsymbol{\Delta}_l^X
    =
    \boldsymbol{\Phi}_l^X
    \boldsymbol{\Lambda}_l^X
    {\boldsymbol{\Phi}_l^X}^{\top}$ with $X\in\{A,B\}$.
    Graph functional alignments are the transformations $\boldsymbol{T}_l$ that satisfy in the spectral domain
    \begin{equation*}
        \bm{\Lambda}_l^B \boldsymbol{C}_l = \boldsymbol{C}_l \bm{\Lambda}_l^A,
    \end{equation*}
    where $\boldsymbol{C}_l = {\boldsymbol{\Phi}_l^B}^\top \boldsymbol{T}_l \boldsymbol{\Phi}_l^A$ is the spectral representation of $\boldsymbol{T}_l$ in the GSO eigenbasis.
    In addition, $\norm{
    \boldsymbol{\Delta}_l^B\boldsymbol{T}_l
    -
    \boldsymbol{T}_l\boldsymbol{\Delta}_l^A
    }_F^2
    =
    \sum_{i,j}
    (
    \lambda_{l,i}^B-\lambda_{l,j}^A
    )^2
    (\boldsymbol{C}_l)_{ij}^2$. }
\begin{proof}
Fix a layer index $l$. For readability, we suppress the subscript $l$ throughout the proof and write $
    \boldsymbol{\Delta}^A,
    \boldsymbol{\Delta}^B,
    \boldsymbol{\Phi}^A,
    \boldsymbol{\Phi}^B,
    \boldsymbol{\Lambda}^A,
    \boldsymbol{\Lambda}^B,
    \boldsymbol{T},
    \boldsymbol{C}$.
Thus
\begin{equation*}
    \boldsymbol{\Delta}^X
    =
    \boldsymbol{\Phi}^X
    \boldsymbol{\Lambda}^X
    {\boldsymbol{\Phi}^X}^{\top},
    \qquad
    X\in\{A,B\}.
\end{equation*}
Since the eigenbases are assumed to be orthonormal, we have
\begin{equation*}
    {\boldsymbol{\Phi}^X}^{\top}\boldsymbol{\Phi}^X
    =
    \boldsymbol{I},
    \qquad
    \boldsymbol{\Phi}^X{\boldsymbol{\Phi}^X}^{\top}
    =
    \boldsymbol{I}.
\end{equation*}
The spectral representation of $\boldsymbol{T}$ is
\begin{equation*}
    \boldsymbol{C}
    =
    {\boldsymbol{\Phi}^B}^{\top}
    \boldsymbol{T}
    \boldsymbol{\Phi}^A.
\end{equation*}
Multiplying this identity on the left by $\boldsymbol{\Phi}^B$ and on the
right by ${\boldsymbol{\Phi}^A}^{\top}$ gives
\begin{equation*}
    \boldsymbol{T}
    =
    \boldsymbol{\Phi}^B
    \boldsymbol{C}
    {\boldsymbol{\Phi}^A}^{\top}.
\end{equation*}

We first show that the spatial-domain intertwining condition
\begin{equation*}
    \boldsymbol{\Delta}^B\boldsymbol{T}
    =
    \boldsymbol{T}\boldsymbol{\Delta}^A
\end{equation*}
is equivalent to the spectral-domain condition
\begin{equation*}
    \boldsymbol{\Lambda}^B\boldsymbol{C}
    =
    \boldsymbol{C}\boldsymbol{\Lambda}^A.
\end{equation*}
Using the eigendecompositions and the expression for $\boldsymbol{T}$, we get
\begin{align*}
    \boldsymbol{\Delta}^B\boldsymbol{T}
    &=
    \left(
        \boldsymbol{\Phi}^B
        \boldsymbol{\Lambda}^B
        {\boldsymbol{\Phi}^B}^{\top}
    \right)
    \left(
        \boldsymbol{\Phi}^B
        \boldsymbol{C}
        {\boldsymbol{\Phi}^A}^{\top}
    \right) \\
    &=
    \boldsymbol{\Phi}^B
    \boldsymbol{\Lambda}^B
    \left(
        {\boldsymbol{\Phi}^B}^{\top}
        \boldsymbol{\Phi}^B
    \right)
    \boldsymbol{C}
    {\boldsymbol{\Phi}^A}^{\top} \\
    &=
    \boldsymbol{\Phi}^B
    \boldsymbol{\Lambda}^B
    \boldsymbol{C}
    {\boldsymbol{\Phi}^A}^{\top}.
\end{align*}
Similarly,
\begin{align*}
    \boldsymbol{T}\boldsymbol{\Delta}^A
    &=
    \left(
        \boldsymbol{\Phi}^B
        \boldsymbol{C}
        {\boldsymbol{\Phi}^A}^{\top}
    \right)
    \left(
        \boldsymbol{\Phi}^A
        \boldsymbol{\Lambda}^A
        {\boldsymbol{\Phi}^A}^{\top}
    \right) \\
    &=
    \boldsymbol{\Phi}^B
    \boldsymbol{C}
    \left(
        {\boldsymbol{\Phi}^A}^{\top}
        \boldsymbol{\Phi}^A
    \right)
    \boldsymbol{\Lambda}^A
    {\boldsymbol{\Phi}^A}^{\top} \\
    &=
    \boldsymbol{\Phi}^B
    \boldsymbol{C}
    \boldsymbol{\Lambda}^A
    {\boldsymbol{\Phi}^A}^{\top}.
\end{align*}
Therefore,
\begin{align*}
    \boldsymbol{\Delta}^B\boldsymbol{T}
    -
    \boldsymbol{T}\boldsymbol{\Delta}^A
    &=
    \boldsymbol{\Phi}^B
    \boldsymbol{\Lambda}^B
    \boldsymbol{C}
    {\boldsymbol{\Phi}^A}^{\top}
    -
    \boldsymbol{\Phi}^B
    \boldsymbol{C}
    \boldsymbol{\Lambda}^A
    {\boldsymbol{\Phi}^A}^{\top} \\
    &=
    \boldsymbol{\Phi}^B
    \left(
        \boldsymbol{\Lambda}^B\boldsymbol{C}
        -
        \boldsymbol{C}\boldsymbol{\Lambda}^A
    \right)
    {\boldsymbol{\Phi}^A}^{\top}.
\end{align*}
It follows immediately that if
$\boldsymbol{\Lambda}^B\boldsymbol{C}
=
\boldsymbol{C}\boldsymbol{\Lambda}^A$,
then
\begin{equation*}
    \boldsymbol{\Delta}^B\boldsymbol{T}
    -
    \boldsymbol{T}\boldsymbol{\Delta}^A
    =
    \boldsymbol{0}.
\end{equation*}
Conversely, if
\begin{equation*}
    \boldsymbol{\Delta}^B\boldsymbol{T}
    -
    \boldsymbol{T}\boldsymbol{\Delta}^A
    =
    \boldsymbol{0},
\end{equation*}
then multiplying on the left by ${\boldsymbol{\Phi}^B}^{\top}$ and on the
right by $\boldsymbol{\Phi}^A$ gives
\begin{align*}
    \boldsymbol{0}
    &=
    {\boldsymbol{\Phi}^B}^{\top}
    \left(
        \boldsymbol{\Delta}^B\boldsymbol{T}
        -
        \boldsymbol{T}\boldsymbol{\Delta}^A
    \right)
    \boldsymbol{\Phi}^A \\
    &=
    {\boldsymbol{\Phi}^B}^{\top}
    \boldsymbol{\Phi}^B
    \left(
        \boldsymbol{\Lambda}^B\boldsymbol{C}
        -
        \boldsymbol{C}\boldsymbol{\Lambda}^A
    \right)
    {\boldsymbol{\Phi}^A}^{\top}
    \boldsymbol{\Phi}^A \\
    &=
    \boldsymbol{\Lambda}^B\boldsymbol{C}
    -
    \boldsymbol{C}\boldsymbol{\Lambda}^A.
\end{align*}
Hence
\begin{equation*}
    \boldsymbol{\Lambda}^B\boldsymbol{C}
    =
    \boldsymbol{C}\boldsymbol{\Lambda}^A.
\end{equation*}
Thus the spatial-domain intertwining condition is equivalent to the stated
spectral-domain condition.

It remains to prove the Frobenius-norm identity. From the computation above,
\begin{equation*}
    \boldsymbol{\Delta}^B\boldsymbol{T}
    -
    \boldsymbol{T}\boldsymbol{\Delta}^A
    =
    \boldsymbol{\Phi}^B
    \left(
        \boldsymbol{\Lambda}^B\boldsymbol{C}
        -
        \boldsymbol{C}\boldsymbol{\Lambda}^A
    \right)
    {\boldsymbol{\Phi}^A}^{\top}.
\end{equation*}
Since multiplication by orthonormal matrices preserves the Frobenius norm,
we have
\begin{equation*}
    \norm{
        \boldsymbol{\Delta}^B\boldsymbol{T}
        -
        \boldsymbol{T}\boldsymbol{\Delta}^A
    }_F
    =
    \norm{
        \boldsymbol{\Lambda}^B\boldsymbol{C}
        -
        \boldsymbol{C}\boldsymbol{\Lambda}^A
    }_F.
\end{equation*}
For completeness, this invariance follows from the trace representation of
the Frobenius norm. If $\boldsymbol{M}$ is any compatible matrix, then
\begin{align*}
    \norm{
        \boldsymbol{\Phi}^B
        \boldsymbol{M}
        {\boldsymbol{\Phi}^A}^{\top}
    }_F^2
    &=
    \operatorname{tr}
    \left(
        \left(
            \boldsymbol{\Phi}^B
            \boldsymbol{M}
            {\boldsymbol{\Phi}^A}^{\top}
        \right)^\top
        \left(
            \boldsymbol{\Phi}^B
            \boldsymbol{M}
            {\boldsymbol{\Phi}^A}^{\top}
        \right)
    \right) \\
    &=
    \operatorname{tr}
    \left(
        \boldsymbol{\Phi}^A
        \boldsymbol{M}^\top
        {\boldsymbol{\Phi}^B}^{\top}
        \boldsymbol{\Phi}^B
        \boldsymbol{M}
        {\boldsymbol{\Phi}^A}^{\top}
    \right) \\
    &=
    \operatorname{tr}
    \left(
        \boldsymbol{\Phi}^A
        \boldsymbol{M}^\top
        \boldsymbol{M}
        {\boldsymbol{\Phi}^A}^{\top}
    \right) \\
    &=
    \operatorname{tr}
    \left(
        \boldsymbol{M}^\top
        \boldsymbol{M}
        {\boldsymbol{\Phi}^A}^{\top}
        \boldsymbol{\Phi}^A
    \right) \\
    &=
    \operatorname{tr}
    \left(
        \boldsymbol{M}^\top
        \boldsymbol{M}
    \right) \\
    &=
    \norm{\boldsymbol{M}}_F^2.
\end{align*}

Now let
\begin{equation*}
    \boldsymbol{M}
    :=
    \boldsymbol{\Lambda}^B\boldsymbol{C}
    -
    \boldsymbol{C}\boldsymbol{\Lambda}^A.
\end{equation*}
Because $\boldsymbol{\Lambda}^A$ and $\boldsymbol{\Lambda}^B$ are diagonal,
their diagonal entries are the eigenvalues
$\lambda_j^A$ and $\lambda_i^B$, respectively. Hence the $(i,j)$-entry of
$\boldsymbol{M}$ is
\begin{align*}
    M_{ij}
    &=
    \left(
        \boldsymbol{\Lambda}^B\boldsymbol{C}
    \right)_{ij}
    -
    \left(
        \boldsymbol{C}\boldsymbol{\Lambda}^A
    \right)_{ij} \\
    &=
    \lambda_i^B C_{ij}
    -
    C_{ij}\lambda_j^A \\
    &=
    \left(
        \lambda_i^B-\lambda_j^A
    \right)C_{ij}.
\end{align*}
Therefore,
\begin{align*}
    \norm{
        \boldsymbol{\Delta}^B\boldsymbol{T}
        -
        \boldsymbol{T}\boldsymbol{\Delta}^A
    }_F^2
    &=
    \norm{
        \boldsymbol{\Lambda}^B\boldsymbol{C}
        -
        \boldsymbol{C}\boldsymbol{\Lambda}^A
    }_F^2 \\
    &=
    \sum_{i,j}
    M_{ij}^2 \\
    &=
    \sum_{i,j}
    \left(
        \lambda_i^B-\lambda_j^A
    \right)^2
    C_{ij}^2.
\end{align*}
Restoring the layer index $l$ gives
\begin{equation*}
    \norm{
        \boldsymbol{\Delta}_l^B\boldsymbol{T}_l
        -
        \boldsymbol{T}_l\boldsymbol{\Delta}_l^A
    }_F^2
    =
    \sum_{i,j}
    \left(
        \lambda_{l,i}^B-\lambda_{l,j}^A
    \right)^2
    (\boldsymbol{C}_l)_{ij}^2.
\end{equation*}
\end{proof}

\subsection{Proof of Proposition~\ref{prop:layerwise-rebasing-error}}
\label{app:layerwise-rebasing-error}
\paragraph{Proposition~\ref{prop:layerwise-rebasing-error}.}
\textit{ Let $\boldsymbol{E}_l(\boldsymbol{T})
    =
    \boldsymbol{W}_l^B\boldsymbol{T}_{l-1}
    -
    \boldsymbol{T}_l\boldsymbol{W}_l^A$ and $ \boldsymbol{W}_l^{A\to B}
    =
    \boldsymbol{T}_l
    \boldsymbol{W}_l^A
    \boldsymbol{T}_{l-1}^{\dagger}$.
    Then, 
    \begin{equation*}
        \norm{\boldsymbol{W}_l^B
    -
    \boldsymbol{W}_l^{A\to B}}_F \leq 
    \norm{ \boldsymbol{W}_l^B
    (
    \boldsymbol{I}
    -
    \boldsymbol{T}_{l-1}\boldsymbol{T}_{l-1}^{\dagger}
    )}_F + \norm{\boldsymbol{E}_l(\boldsymbol{T})}_F \norm{\boldsymbol{T}_{l-1}^{\dagger}}_2. 
    \end{equation*}
    }
    \begin{proof}
From the definition of $\boldsymbol{E}_l(\boldsymbol{T})$, we have
\[
    \boldsymbol{T}_l\boldsymbol{W}_l^A
    =
    \boldsymbol{W}_l^B\boldsymbol{T}_{l-1}
    -
    \boldsymbol{E}_l(\boldsymbol{T}).
\]
Therefore
\[
\begin{aligned}
    \boldsymbol{W}_l^B-\boldsymbol{W}_l^{A\to B}
    &=
    \boldsymbol{W}_l^B
    -
    \boldsymbol{T}_l\boldsymbol{W}_l^A\boldsymbol{T}_{l-1}^{\dagger}
    \\
    &=
    \boldsymbol{W}_l^B
    -
    (
    \boldsymbol{W}_l^B\boldsymbol{T}_{l-1}
    -
    \boldsymbol{E}_l(\boldsymbol{T})
    )\boldsymbol{T}_{l-1}^{\dagger}
    \\
    &=
    \boldsymbol{W}_l^B
    (
    \boldsymbol{I}
    -
    \boldsymbol{T}_{l-1}\boldsymbol{T}_{l-1}^{\dagger}
    )
    +
    \boldsymbol{E}_l(\boldsymbol{T})\boldsymbol{T}_{l-1}^{\dagger}.
\end{aligned}
\]
Taking norms and using submultiplicativity completes the proofs.
    \end{proof}

\subsection{Proof of Proposition~\ref{prop:lmc-upper-bound}}
\label{app:proof for lmc-upper-bound}

\paragraph{Proposition~\ref{prop:lmc-upper-bound}.}
\textit{    If $\mathcal{L}$ is twice differentiable with $\|\nabla^2\mathcal{L}(\param(t))\|_2 \le \beta$ for $t\in [0,1]$, then the loss barrier $\mathcal{B} (\param(t))$ is bounded by
    \begin{equation*}
        \mathcal{B} (\param(t)) \leq
        \frac{\beta}{8}
        \sum_{l=1}^{L} \alpha_l^2(\boldsymbol{T}).
    \end{equation*}}
\begin{proof}
Let
\begin{equation*}
    \param_0
    :=
    \param^{A\to B}(\boldsymbol{T}),
    \qquad
    \param_1
    :=
    \param^B,
\end{equation*}
and define
\begin{equation*}
    \boldsymbol{v}
    :=
    \param_1-\param_0
    =
    \param^B-\param^{A\to B}(\boldsymbol{T}).
\end{equation*}
The linear interpolation between $\param_0$ and $\param_1$ can then be written as
\begin{equation*}
    \param(t)
    =
    (1-t)\param_0+t\param_1
    =
    \param_0+t\boldsymbol{v},
    \qquad
    t\in[0,1].
\end{equation*}
Define the one-dimensional function
\begin{equation*}
    g:[0,1]\to\mathbb{R},
    \qquad
    g(t)
    :=
    \mathcal{L}(\param(t)).
\end{equation*}
Since $\mathcal{L}$ is twice differentiable and $\param(t)$ is affine in $t$, the chain rule gives
\begin{equation*}
    g'(t)
    =
    \nabla \mathcal{L}(\param(t))^\top \boldsymbol{v},
\end{equation*}
and
\begin{equation*}
    g''(t)
    =
    \boldsymbol{v}^{\top}
    \nabla^2\mathcal{L}(\param(t))
    \boldsymbol{v}.
\end{equation*}
Using the spectral norm bound on the Hessian, we obtain, for every $t\in[0,1]$,
\begin{align*}
    |g''(t)|
    &=
    \left|
    \boldsymbol{v}^{\top}
    \nabla^2\mathcal{L}(\param(t))
    \boldsymbol{v}
    \right|  \\
    &\leq
    \|\nabla^2\mathcal{L}(\param(t))\|_2
    \|\boldsymbol{v}\|_2^2  \\
    &\leq
    \beta
    \|\boldsymbol{v}\|_2^2.
\end{align*}
Set
\begin{equation*}
    M
    :=
    \beta \|\boldsymbol{v}\|_2^2.
\end{equation*}
Thus $|g''(t)|\le M$ for all $t\in[0,1]$.

We now derive the one-dimensional interpolation bound. For any fixed
$t\in[0,1]$, the following identity holds:
\begin{align*}
    g(t)
    &=
    (1-t)g(0)+tg(1) 
    -
    \int_0^t s(1-t)g''(s)\,ds
    -
    \int_t^1 t(1-s)g''(s)\,ds .
\end{align*}
This identity follows by applying integration by parts twice to $g$ on
the intervals $[0,t]$ and $[t,1]$. Since the kernels
$s(1-t)$ and $t(1-s)$ are nonnegative on their respective intervals,
and since $|g''(s)|\le M$, we get
\begin{align*}
    g(t)
    &\leq
    (1-t)g(0)+tg(1)
    +
    M
    \left(
        \int_0^t s(1-t)\,ds
        +
        \int_t^1 t(1-s)\,ds
    \right) \\
    &=
    (1-t)g(0)+tg(1)
    +
    M
    \left(
        \frac{(1-t)t^2}{2}
        +
        \frac{t(1-t)^2}{2}
    \right) \\
    &=
    (1-t)g(0)+tg(1)
    +
    \frac{M}{2}t(1-t).
\end{align*}
Substituting $M=\beta\|\boldsymbol{v}\|_2^2$ gives
\begin{equation*}
    g(t)
    \leq
    (1-t)g(0)+tg(1)
    +
    \frac{\beta}{2}
    t(1-t)
    \|\boldsymbol{v}\|_2^2 .
\end{equation*}

Moreover,
\begin{equation*}
    (1-t)g(0)+tg(1)
    \leq
    \max\{g(0),g(1)\}.
\end{equation*}
Therefore, for every $t\in[0,1]$,
\begin{equation*}
    g(t)-\max\{g(0),g(1)\}
    \leq
    \frac{\beta}{2}
    t(1-t)
    \|\boldsymbol{v}\|_2^2.
\end{equation*}
Taking the maximum over $t\in[0,1]$ yields
\begin{align*}
    \max_{t\in[0,1]} g(t)
    -
    \max\{g(0),g(1)\}
    &\leq
    \frac{\beta}{2}
    \max_{t\in[0,1]} t(1-t)
    \|\boldsymbol{v}\|_2^2 \\
    &=
    \frac{\beta}{2}
    \cdot
    \frac{1}{4}
    \|\boldsymbol{v}\|_2^2 \\
    &=
    \frac{\beta}{8}
    \|\boldsymbol{v}\|_2^2.
\end{align*}
By the definition of the loss barrier,
\begin{equation*}
    \mathcal{B}(\param(t))
    =
    \max_{t\in[0,1]}\mathcal{L}(\param(t))
    -
    \max\{\mathcal{L}(\param(0)),\mathcal{L}(\param(1))\},
\end{equation*}
so the preceding inequality gives
\begin{equation*}
    \mathcal{B}(\param(t))
    \leq
    \frac{\beta}{8}
    \|\boldsymbol{v}\|_2^2.
\end{equation*}

It remains to bound $\|\boldsymbol{v}\|_2^2$. Since the parameter vector is
obtained by vectorising and concatenating the layer-wise weight matrices,
we have
\begin{align*}
    \|\boldsymbol{v}\|_2^2
    &=
    \left\|
    \param^B-\param^{A\to B}(\boldsymbol{T})
    \right\|_2^2 \\
    &=
    \sum_{l=1}^{L}
    \left\|
    \boldsymbol{W}_l^B
    -
    \boldsymbol{W}_l^{A\to B}
    \right\|_F^2.
\end{align*}
By the assumed layer-wise bound
\begin{equation*}
    \left\|
    \boldsymbol{W}_l^B
    -
    \boldsymbol{W}_l^{A\to B}
    \right\|_F
    \leq
    \alpha_l(\boldsymbol{T}),
\end{equation*}
we obtain
\begin{equation*}
    \|\boldsymbol{v}\|_2^2
    \leq
    \sum_{l=1}^{L}
    \alpha_l^2(\boldsymbol{T}).
\end{equation*}
Combining this with the previous loss-barrier bound gives
\begin{equation*}
    \mathcal{B}(\param(t))
    \leq
    \frac{\beta}{8}
    \sum_{l=1}^{L}
    \alpha_l^2(\boldsymbol{T}).
\end{equation*}
\end{proof}

\subsection{The effects of spectral truncation on  Prop.~\ref{prop:layerwise-rebasing-error}  and Prop.~\ref{prop:lmc-upper-bound}}
\label{app: The effects of spectral truncation}

We derive a truncation-aware decomposition of the full coordinate-space residual. Let $\mP_l^X=\bm{\Phi}_l^X(\bm{\Phi}_l^X)^\top$ be the projector onto the $q_l^X$ retained graph modes, and let $\mT_l=\bm{\Phi}_l^B \mC_l(\bm{\Phi}_l^A)^\top$. For the weight-alignment residual $\mE_l=\mW_l^B \mT_{l-1}-\mT_l\mW_l^A$, we obtain $\mE_l=\bm{\Phi}_l^B\widehat{\mE}_l(\bm{\Phi}_{l-1}^A)^\top+(\mI-\mP_l^B)\mW_l^B \mT_{l-1}-\mT_l\mW_l^A(\mI-\mP_{l-1}^A)$, where $\widehat{\mE}_l$ is the projected residual computed in the retained spectral bases. Frobenius orthogonality gives $||\mE_l||_F^2=||\widehat{\mE}_l||_F^2+||(\mI-\mP_l^B)\mW_l^B \mT_{l-1}||_F^2+||\mT_l\mW_l^A(\mI-\mP_{l-1}^A)||_F^2$. Prop.~\ref{prop:layerwise-rebasing-error} then gives $||\mW_l^B-\mW_l^{A\to B}||_F\leq||\mW_l^B(\mI-\mT_{l-1}\mT_{l-1}^\dagger)||_F+||\mT_{l-1}^\dagger||_2\sqrt{||\widehat{\mE}_l||_F^2+||(\mI-\mP_l^B)\mW_l^B \mT_{l-1}||_F^2+||\mT_l\mW_l^A(\mI-\mP_{l-1}^A)||_F^2}$.

Prop.~\ref{prop:lmc-upper-bound} is a generic smoothness result of endpoint distance.
The intended condition is the bounded curvature of the scalar loss along the specific interpolation segment. Define $\beta_{\mathrm{path}}=\max_{t\in[0,1]}||\nabla^2\mathcal{L}(\bm{\theta}(t))||_2$. If $\mathcal{L}$ is $C^2$ in a neighbourhood of the interpolation path, then $\beta_{\mathrm{path}}$ is finite. This requires no global Hessian bound. For ReLU and other nonsmooth activations, the objective is generally piecewise smooth and may not be twice differentiable at activation-boundary crossings. A fully nonsmooth extension would require an additional pathwise weak-curvature assumption and is not claimed by the current proposition. 

In addition, note that the proof only requires curvature along $\vv=\bm{\theta}^B-\bm{\theta}^{A\to B}$. For $\vv\neq \bm{0}$, we define 
\begin{equation}
    \beta_v=\sup_{t\in[0,1]}\frac{|\vv^\top\nabla^2\mathcal{L}(\bm{\theta}(t))\vv|}{||\vv||_2^2},
\end{equation}
which gives $\mathcal{B}\leq\frac{\beta_v}{8}||\vv||_2^2$. This is a weaker pathwise assumption than a uniform spectral-norm bound on the full Hessian and can be substantially tighter.

We can sharpen the assumption, which is stronger than what the proof requires, and make the meaning of $\beta$ clearer. Let $\vv=\bm{\theta}^B-\bm{\theta}^{A\to B}$ and $g(t)=\mathcal{L}(\bm{\theta}^{A\to B}+t\vv)$.
The proof needs a lower bound on the directional curvature, $g''(t)=\vv^\top\nabla^2\mathcal{L}(\bm{\theta}(t))\vv\geq-\beta_-||\vv||_2^2$. Equivalently, a sufficient pathwise condition is $\nabla^2\mathcal{L}(\bm{\theta}(t))\succeq-\beta_-\mI$. $\beta_-$ measures the largest negative curvature along the segment. Positive curvature bends the loss below the chord and does not produce an interpolation barrier, and only negative curvature can cause the interior of the segment to exceed both endpoint losses. The present condition $||\nabla^2\mathcal{L}(\bm{\theta}(t))||_2\leq\beta$ implies the one-sided condition with $\beta_-\leq\beta$, but the one-sided version is much less restrictive. Specifically, if the objective is convex along the interpolation segment, one can take $\beta_-=0$, and the bound correctly gives a zero loss barrier. 
The statement  $\mathcal{B}(\bm{\theta}(t))\leq\frac{\beta_-}{8}\sum_{l=1}^{L}\alpha_l(\mT)^2$, separates two effects: 
\textit{(i)} the term $\sum_l\alpha_l(\mT)^2$ controls the parameter distance between the transported endpoint and the target endpoint, and 
\textit{(ii)} the curvature term $\beta_-$ converts this endpoint discrepancy into a loss-barrier bound by measuring curvature along the interpolation path.

\section{Layerwise graph spectral symmetry and neural function-realisability}
\label{app:Layerwise_graph_spectral_symmetry}
Let $\boldsymbol{\Delta}_l\in\mathbb{R}^{d_l\times d_l}$ be a symmetric graph shift operator with eigendecomposition $
    \boldsymbol{\Delta}_l
    =
    \boldsymbol{\Phi}_l
    \boldsymbol{\Lambda}_l
    \boldsymbol{\Phi}_l^{\top}$,
where $\boldsymbol{\Phi}_l$ is orthonormal and $
    \boldsymbol{\Lambda}_l
    =
    \operatorname{diag}
    \left(
        \lambda_{l,1},\ldots,\lambda_{l,d_l}
    \right)$.
For a scalar function $f$ defined on the spectrum
$\sigma(\boldsymbol{\Delta}_l)$, we define the spectral graph functional $
    f(\boldsymbol{\Delta}_l)
    :=
    \boldsymbol{\Phi}_l
    f(\boldsymbol{\Lambda}_l)
    \boldsymbol{\Phi}_l^{\top}$,
where $
    f(\boldsymbol{\Lambda}_l)
    :=
    \operatorname{diag}
    \left(
        f(\lambda_{l,1}),\ldots,f(\lambda_{l,d_l})
    \right)$.

\begin{proposition}
\label{prop:graph_spectral_symmetry}
Let $\boldsymbol{U}_l\in\mathcal{U}_{\boldsymbol{\Delta}_l}$. Then, for every
function $f$ defined on $\sigma(\boldsymbol{\Delta}_l)$,
\begin{equation}
    f(\boldsymbol{\Delta}_l)\boldsymbol{U}_l
    =
    \boldsymbol{U}_l f(\boldsymbol{\Delta}_l).
\end{equation}
\end{proposition}

\begin{proof}
Let the distinct eigenvalues of $\boldsymbol{\Delta}_l$ be
$\mu_1,\ldots,\mu_r$. Since $\boldsymbol{\Delta}_l$ is symmetric, it admits
the spectral decomposition
\begin{equation*}
    \boldsymbol{\Delta}_l
    =
    \sum_{k=1}^{r}
    \mu_k \boldsymbol{P}_k,
\end{equation*}
where $\boldsymbol{P}_k$ is the orthogonal projector onto the eigenspace
associated with $\mu_k$. Consequently,
\begin{equation*}
    f(\boldsymbol{\Delta}_l)
    =
    \sum_{k=1}^{r}
    f(\mu_k)\boldsymbol{P}_k.
\end{equation*}

Since $\boldsymbol{U}_l\in\mathcal{U}_{\boldsymbol{\Delta}_l}$, we have
\begin{equation*}
    \boldsymbol{U}_l\boldsymbol{\Delta}_l
    =
    \boldsymbol{\Delta}_l\boldsymbol{U}_l.
\end{equation*}
We now show that $\boldsymbol{U}_l$ commutes with each spectral projector
$\boldsymbol{P}_k$. For each $k$, the projector $\boldsymbol{P}_k$ can be
written as a polynomial in $\boldsymbol{\Delta}_l$:
\begin{equation*}
    \boldsymbol{P}_k
    =
    \prod_{\substack{s=1\\s\neq k}}^{r}
    \frac{
        \boldsymbol{\Delta}_l-\mu_s\boldsymbol{I}
    }{
        \mu_k-\mu_s
    }.
\end{equation*}
Because $\boldsymbol{U}_l$ commutes with $\boldsymbol{\Delta}_l$, it also
commutes with every polynomial in $\boldsymbol{\Delta}_l$. Hence,
\begin{equation*}
    \boldsymbol{U}_l\boldsymbol{P}_k
    =
    \boldsymbol{P}_k\boldsymbol{U}_l
    \qquad
    \text{for every } k=1,\ldots,r.
\end{equation*}
Therefore,
\begin{align*}
    \boldsymbol{U}_l f(\boldsymbol{\Delta}_l)
    &=
    \boldsymbol{U}_l
    \sum_{k=1}^{r}
    f(\mu_k)\boldsymbol{P}_k \\
    &=
    \sum_{k=1}^{r}
    f(\mu_k)
    \boldsymbol{U}_l\boldsymbol{P}_k \\
    &=
    \sum_{k=1}^{r}
    f(\mu_k)
    \boldsymbol{P}_k\boldsymbol{U}_l \\
    &=
    f(\boldsymbol{\Delta}_l)\boldsymbol{U}_l.
\end{align*}

\end{proof}

\begin{corollary}
\label{cor:heat_diffusion_symmetry}
Assume that $\boldsymbol{\Delta}_l\succeq 0$. Let $\boldsymbol{U}_l$ be an
orthogonal matrix satisfying
\begin{equation}
    \norm{
        \boldsymbol{U}_l\boldsymbol{\Delta}_l
        -
        \boldsymbol{\Delta}_l\boldsymbol{U}_l
    }_2
    \leq
    \varepsilon.
\end{equation}
Then, for every $t\geq 0$,
\begin{equation}
    \norm{
        \boldsymbol{U}_l\exp(-t\boldsymbol{\Delta}_l)
        -
        \exp(-t\boldsymbol{\Delta}_l)\boldsymbol{U}_l
    }_2
    \leq
    t\varepsilon.
\end{equation}
\end{corollary}

\begin{proof}
Define
\begin{equation*}
    \boldsymbol{H}_t
    :=
    \exp(-t\boldsymbol{\Delta}_l).
\end{equation*}
We use the Duhamel identity for the commutator between
$\boldsymbol{U}_l$ and $\boldsymbol{H}_t$. For $s\in[0,t]$, define
\begin{equation*}
    \boldsymbol{F}(s)
    :=
    \exp(-(t-s)\boldsymbol{\Delta}_l)
    \boldsymbol{U}_l
    \exp(-s\boldsymbol{\Delta}_l).
\end{equation*}
Then
\begin{equation*}
    \boldsymbol{F}(0)
    =
    \exp(-t\boldsymbol{\Delta}_l)\boldsymbol{U}_l
\end{equation*}
and
\begin{equation*}
    \boldsymbol{F}(t)
    =
    \boldsymbol{U}_l\exp(-t\boldsymbol{\Delta}_l).
\end{equation*}
Differentiating $\boldsymbol{F}(s)$ gives
\begin{align*}
    \boldsymbol{F}'(s)
    &=
    \exp(-(t-s)\boldsymbol{\Delta}_l)
    \boldsymbol{\Delta}_l
    \boldsymbol{U}_l
    \exp(-s\boldsymbol{\Delta}_l)  
    -
    \exp(-(t-s)\boldsymbol{\Delta}_l)
    \boldsymbol{U}_l
    \boldsymbol{\Delta}_l
    \exp(-s\boldsymbol{\Delta}_l) \\
    &=
    \exp(-(t-s)\boldsymbol{\Delta}_l)
    \left(
        \boldsymbol{\Delta}_l\boldsymbol{U}_l
        -
        \boldsymbol{U}_l\boldsymbol{\Delta}_l
    \right)
    \exp(-s\boldsymbol{\Delta}_l).
\end{align*}
By the fundamental theorem of calculus,
\begin{align*}
    \boldsymbol{U}_l\exp(-t\boldsymbol{\Delta}_l)
    -
    \exp(-t\boldsymbol{\Delta}_l)\boldsymbol{U}_l  =
    \boldsymbol{F}(t)-\boldsymbol{F}(0) =
    \int_0^t
    \boldsymbol{F}'(s)
    \,ds.
\end{align*}
Taking spectral norms and using submultiplicativity,
\begin{align*}
    &\norm{
        \boldsymbol{U}_l\exp(-t\boldsymbol{\Delta}_l)
        -
        \exp(-t\boldsymbol{\Delta}_l)\boldsymbol{U}_l
    }_2 \\
    &\leq
    \int_0^t
    \norm{
        \exp(-(t-s)\boldsymbol{\Delta}_l)
    }_2
    \norm{
        \boldsymbol{\Delta}_l\boldsymbol{U}_l
        -
        \boldsymbol{U}_l\boldsymbol{\Delta}_l
    }_2
    \norm{
        \exp(-s\boldsymbol{\Delta}_l)
    }_2
    \,ds.
\end{align*}
Since $\boldsymbol{\Delta}_l\succeq 0$, all eigenvalues of
$\exp(-r\boldsymbol{\Delta}_l)$ lie in $[0,1]$ for every $r\geq 0$.
Therefore,
\begin{equation*}
    \norm{
        \exp(-r\boldsymbol{\Delta}_l)
    }_2
    \leq
    1
    \qquad
    \text{for all } r\geq 0.
\end{equation*}
Using the assumed commutator bound,
\begin{align*}
    \norm{
        \boldsymbol{U}_l\exp(-t\boldsymbol{\Delta}_l)
        -
        \exp(-t\boldsymbol{\Delta}_l)\boldsymbol{U}_l
    }_2
    &\leq
    \int_0^t
    \varepsilon
    \,ds =
    t\varepsilon.
\end{align*}

\end{proof}

Proposition~\ref{prop:graph_spectral_symmetry} shows that an exact graph functional symmetry is invisible to all spectral graph functionals. If $\boldsymbol{U}_l$ commutes with $\boldsymbol{\Delta}_l$, then applying
$\boldsymbol{U}_l$ before or after any spectral filter
$f(\boldsymbol{\Delta}_l)$ gives the same result. Thus, the graph shift operator cannot distinguish between coordinates related by $\boldsymbol{U}_l$.

Equivalently, graph functional symmetries preserve the eigenspace structure of $\boldsymbol{\Delta}_l$. When an eigenvalue has multiplicity greater than
one, $\boldsymbol{U}_l$ may rotate coordinates inside the corresponding eigenspace without changing any spectral functional of the graph. Therefore, the symmetry reveals which hidden directions are indistinguishable from the perspective of graph spectral measurements.

Corollary~\ref{cor:heat_diffusion_symmetry} gives the corresponding approximate statement for heat diffusion. If $\boldsymbol{U}_l\boldsymbol{\Delta}_l$ is close to $\boldsymbol{\Delta}_l\boldsymbol{U}_l$, then $\boldsymbol{U}_l$ also nearly commutes with the diffusion operator $\exp(-t\boldsymbol{\Delta}_l)$. The error grows at most linearly in the diffusion time $t$. Hence a low-defect graph symmetry identifies neurons or hidden directions that behave similarly under graph diffusion, especially at short and moderate diffusion scales.

However, graph functional symmetry is a property of the layer graph. It does not automatically imply that the same transformation is a true symmetry of
the neural network function. To obtain a neural-parameter symmetry, the coordinate transformation must also be realisable through the network
architecture and nonlinearities.

\begin{definition}
Let $f_{\param}$ be a neural network, and let
\begin{equation}
    \boldsymbol{h}_{\param}^l(\boldsymbol{x})
    \in
    \mathbb{R}^{d_l}
\end{equation}
denote the hidden state at layer $l$. An invertible matrix
$\boldsymbol{U}_l\in\mathbb{R}^{d_l\times d_l}$ is
\emph{function-realizable} at layer $l$ if there exists a parameter vector
$\param^{(\boldsymbol{U}_l)}$ of the same architecture such that, for every
input $\boldsymbol{x}$,
\begin{equation}
    f_{\param^{(\boldsymbol{U}_l)}}(\boldsymbol{x})
    =
    f_{\param}(\boldsymbol{x}),
\end{equation}
and
\begin{equation}
    \boldsymbol{h}_{\param^{(\boldsymbol{U}_l)}}^l(\boldsymbol{x})
    =
    \boldsymbol{U}_l
    \boldsymbol{h}_{\param}^l(\boldsymbol{x}).
\end{equation}
Thus, $\boldsymbol{U}_l$ is function-realisable if it can be implemented as a change of hidden coordinates while leaving the input-output function of the network unchanged.
\end{definition}

\begin{proposition}
\label{prop:realizable}
Consider one hidden layer with preactivation and a hidden state
\begin{equation}
    \boldsymbol{z}
    =
    \boldsymbol{W}\boldsymbol{u}
    +
    \boldsymbol{b},
    \qquad
    \boldsymbol{h}
    =
    \sigma(\boldsymbol{z}),
\end{equation}
followed by the affine map
\begin{equation}
    \boldsymbol{o}
    =
    \boldsymbol{V}\boldsymbol{h}
    +
    \boldsymbol{c}.
\end{equation}
Let $\boldsymbol{Q}\in\mathrm{GL}(d)$ and define transformed parameters
\begin{equation}
    \boldsymbol{W}^{\boldsymbol{Q}}
    =
    \boldsymbol{Q}\boldsymbol{W},
    \qquad
    \boldsymbol{b}^{\boldsymbol{Q}}
    =
    \boldsymbol{Q}\boldsymbol{b},
    \qquad
    \boldsymbol{V}^{\boldsymbol{Q}}
    =
    \boldsymbol{V}\boldsymbol{Q}^{-1}.
\end{equation}
Then the transformed network satisfies
\begin{equation}
    \boldsymbol{h}^{\boldsymbol{Q}}(\boldsymbol{x})
    =
    \boldsymbol{Q}\boldsymbol{h}(\boldsymbol{x}),
    \qquad
    \boldsymbol{o}^{\boldsymbol{Q}}(\boldsymbol{x})
    =
    \boldsymbol{o}(\boldsymbol{x})
    \qquad
    \text{for all } \boldsymbol{x},
\end{equation}
if and only if
\begin{equation}
    \sigma(\boldsymbol{Q}\boldsymbol{z})
    =
    \boldsymbol{Q}\sigma(\boldsymbol{z})
\end{equation}
for every preactivation $\boldsymbol{z}=\boldsymbol{W}\boldsymbol{u}+\boldsymbol{b}$ reached by the original network.
\end{proposition}

\begin{proof}
For an input $\boldsymbol{x}$, let
\begin{equation*}
    \boldsymbol{z}(\boldsymbol{x})
    =
    \boldsymbol{W}\boldsymbol{u}(\boldsymbol{x})
    +
    \boldsymbol{b}
\end{equation*}
be the original preactivation, and let
\begin{equation*}
    \boldsymbol{h}(\boldsymbol{x})
    =
    \sigma(\boldsymbol{z}(\boldsymbol{x}))
\end{equation*}
be the corresponding hidden state. Under the transformed parameters, the preactivation becomes
\begin{align*}
    \boldsymbol{z}^{\boldsymbol{Q}}(\boldsymbol{x})
    &=
    \boldsymbol{W}^{\boldsymbol{Q}}
    \boldsymbol{u}(\boldsymbol{x})
    +
    \boldsymbol{b}^{\boldsymbol{Q}} \\
    &=
    \boldsymbol{Q}\boldsymbol{W}
    \boldsymbol{u}(\boldsymbol{x})
    +
    \boldsymbol{Q}\boldsymbol{b} \\
    &=
    \boldsymbol{Q}
    \left(
        \boldsymbol{W}\boldsymbol{u}(\boldsymbol{x})
        +
        \boldsymbol{b}
    \right) \\
    &=
    \boldsymbol{Q}
    \boldsymbol{z}(\boldsymbol{x}).
\end{align*}
Therefore, the transformed hidden state is
\begin{equation*}
    \boldsymbol{h}^{\boldsymbol{Q}}(\boldsymbol{x})
    =
    \sigma
    \left(
        \boldsymbol{z}^{\boldsymbol{Q}}(\boldsymbol{x})
    \right)
    =
    \sigma
    \left(
        \boldsymbol{Q}\boldsymbol{z}(\boldsymbol{x})
    \right).
\end{equation*}

Suppose first that
\begin{equation*}
    \sigma(\boldsymbol{Q}\boldsymbol{z})
    =
    \boldsymbol{Q}\sigma(\boldsymbol{z})
\end{equation*}
for every reachable preactivation $\boldsymbol{z}$. Then, for every input
$\boldsymbol{x}$,
\begin{align*}
    \boldsymbol{h}^{\boldsymbol{Q}}(\boldsymbol{x})
    &=
    \sigma
    \left(
        \boldsymbol{Q}\boldsymbol{z}(\boldsymbol{x})
    \right) \\
    &=
    \boldsymbol{Q}
    \sigma
    \left(
        \boldsymbol{z}(\boldsymbol{x})
    \right) \\
    &=
    \boldsymbol{Q}
    \boldsymbol{h}(\boldsymbol{x}).
\end{align*}
The transformed output is then
\begin{align*}
    \boldsymbol{o}^{\boldsymbol{Q}}(\boldsymbol{x})
    &=
    \boldsymbol{V}^{\boldsymbol{Q}}
    \boldsymbol{h}^{\boldsymbol{Q}}(\boldsymbol{x})
    +
    \boldsymbol{c} \\
    &=
    \boldsymbol{V}\boldsymbol{Q}^{-1}
    \boldsymbol{Q}
    \boldsymbol{h}(\boldsymbol{x})
    +
    \boldsymbol{c} \\
    &=
    \boldsymbol{V}
    \boldsymbol{h}(\boldsymbol{x})
    +
    \boldsymbol{c} \\
    &=
    \boldsymbol{o}(\boldsymbol{x}).
\end{align*}
Thus the transformed network realises the hidden-coordinate change $\boldsymbol{h}^{\boldsymbol{Q}}=\boldsymbol{Q}\boldsymbol{h}$ while preserving the output.

Conversely, suppose the transformed network satisfies
\begin{equation*}
    \boldsymbol{h}^{\boldsymbol{Q}}(\boldsymbol{x})
    =
    \boldsymbol{Q}
    \boldsymbol{h}(\boldsymbol{x})
\end{equation*}
for every input $\boldsymbol{x}$. Since
\begin{equation*}
    \boldsymbol{h}^{\boldsymbol{Q}}(\boldsymbol{x})
    =
    \sigma
    \left(
        \boldsymbol{Q}
        \boldsymbol{z}(\boldsymbol{x})
    \right)
\end{equation*}
and
\begin{equation*}
    \boldsymbol{h}(\boldsymbol{x})
    =
    \sigma
    \left(
        \boldsymbol{z}(\boldsymbol{x})
    \right),
\end{equation*}
we obtain
\begin{equation*}
    \sigma
    \left(
        \boldsymbol{Q}
        \boldsymbol{z}(\boldsymbol{x})
    \right)
    =
    \boldsymbol{Q}
    \sigma
    \left(
        \boldsymbol{z}(\boldsymbol{x})
    \right)
\end{equation*}
for every input $\boldsymbol{x}$. Equivalently,
\begin{equation*}
    \sigma(\boldsymbol{Q}\boldsymbol{z})
    =
    \boldsymbol{Q}\sigma(\boldsymbol{z})
\end{equation*}
for every preactivation $\boldsymbol{z}$ reached by the original network.

\end{proof}

Proposition~\ref{prop:realizable} separates graph-level symmetry from network-level symmetry. A graph functional symmetry $\boldsymbol{U}_l\in\mathcal{U}_{\boldsymbol{\Delta}_l}$ may preserve all spectral functionals of the layer graph, but it becomes an exact neural-parameter symmetry only if the network can realise the corresponding hidden-coordinate transformation.

The obstruction is the nonlinearity. The affine maps can absorb an invertible coordinate change by replacing $\boldsymbol{W}$ with $\boldsymbol{Q}\boldsymbol{W}$ and $\boldsymbol{V}$ with $\boldsymbol{V}\boldsymbol{Q}^{-1}$. However, the
activation must also satisfy
\begin{equation}
    \sigma(\boldsymbol{Q}\boldsymbol{z})
    =
    \boldsymbol{Q}\sigma(\boldsymbol{z})
\end{equation}
on the set of reachable preactivations. If this equivariance condition fails, then the transformed hidden representation is not
$\boldsymbol{Q}\boldsymbol{h}$, and the coordinate change is not an exact
network symmetry.

\section{Additional remarks on spectral re-basin }

\subsection{Commutation with the graph shift operator}
\label{sec: commutation gso}

We here discuss what the commutativity condition present in graph functional shifts means.
We have the following result.

\begin{proposition}
    \label{prop: commutativity laplacian}
    If a transformation $\boldsymbol{T}_l$ commutes with the graph shift operator $\boldsymbol{\Delta}_l$, i.e.,  $\boldsymbol{\Delta}_l\boldsymbol{T}_l = \boldsymbol{T}_l \boldsymbol{\Delta}_l$, then $\boldsymbol{T}_l$ consists in independent linear transformations within the eigenspaces $\boldsymbol{\Delta}_l$. Additionally, if $\boldsymbol{T}_l$ is orthogonal, then $\boldsymbol{T}_l$ performs independent rotations within the eigenspaces.
\end{proposition}

\begin{proof}
    Let $\boldsymbol{T}_l$ be any square matrix commuting with the graph shift operator $\boldsymbol{\Delta}_l$, i.e., 
    \begin{equation*}
        \boldsymbol{\Delta}_l \boldsymbol{T}_l = \boldsymbol{T}_l \boldsymbol{\Delta}_l.
    \end{equation*}
    Denote $\boldsymbol{\Phi}_l, \boldsymbol{\Lambda}_l$ the orthogonal eigenvectors and eigenvalues of  $\boldsymbol{\Delta}_l$, thus $\boldsymbol{\Delta}_l = \boldsymbol{\Phi}_l \boldsymbol{\Lambda}_l \boldsymbol{\Phi}_l^\top$, and $\boldsymbol{M}_l = \boldsymbol{\Phi}_l^\top \boldsymbol{T}_l \boldsymbol{\Phi}_l$ the spectral representation of $\boldsymbol{T}_l$ in $\boldsymbol{\Phi}_l$. Then commutativity becomes equivalent in the spectral domain to 
    \begin{equation*}
        \boldsymbol{\Lambda}_l\boldsymbol{M}_l = \boldsymbol{M}_l \boldsymbol{\Lambda}_l.
    \end{equation*}
    Looking at the equation entrywise, this means that
    \begin{equation*}
        \left((\lambda_l)_i - (\lambda_l)_j\right) (\boldsymbol{M}_l)_{ij} = 0 \qquad\forall i,j,
    \end{equation*}
    where $(\lambda_l)_i$ is the $i$-th diagonal entry of $\boldsymbol{\Lambda}_l$ (eigenvalue of $\boldsymbol{T}_l$).
    As this is equivalent to $(\boldsymbol{M}_l)_{ij} = 0$ for different eigenvalues $(\lambda_l)_i\neq(\lambda_l)_j$, the commutativity condition is equivalent to the transformation only linearly recombining eigenvectors within eigenspaces, banning cross-eigenspace combinations.
    
    If $\boldsymbol{T}_l$ is additionally constrained to be an orthogonal transformation $\boldsymbol{U}_l$, then its spectral representation $\boldsymbol{M}_l$ is also orthogonal. Since it is block diagonal (if eigenvalues are ordered monotonically), with blocks according to eigenspaces, due to the commutativity constraint, this means that each block is an orthogonal transformation (rotation) on an eigenspace.    
\end{proof}

In other words, Proposition \ref{prop: commutativity laplacian} means that commutants $\boldsymbol{T}_l$ with the Laplacian are expressed in the spectral basis, ordered monotonically by eigenvalues, as a block-diagonal matrix with square blocks for each eigenspace (eigenvectors corresponding to the same eigenvalue). Note that this doesn not mean that $\boldsymbol{T}_l$ is block diagonal, but its spectral representation $\boldsymbol{M}_l = \boldsymbol{\Phi}_l^\top \boldsymbol{T}_l \boldsymbol{\Phi}_l$ is.

\subsection{Explicit solution to spectral re-basin}
\label{sec: Explicit solution to spectral re-basin}

We here derive the optimal solution to the spectral re-basin objective. Denote $\boldsymbol{F}_l$ the features, in practice either weights $\boldsymbol{W}_l$ or activations $\boldsymbol{Z}_l$ when aligning weights or activations respectively, with spectral representations denoted as $\widehat{\boldsymbol{F}}_l^X$.

Let $\widetilde{\boldsymbol{F}}_l^B$ be the following shorthand
\begin{equation}
    \widetilde{\boldsymbol{F}}_l^B = 
    \begin{cases}
        \widehat{\boldsymbol{F}}_l^B \boldsymbol{C}_{l-1} &\text{when aligning weights $\boldsymbol{W}_l^X$} \\
        \widehat{\boldsymbol{F}}_l^B &\text{when aligning activations $\boldsymbol{Z}_l^X$}.
    \end{cases}
\end{equation}
Then the spectral re-basin objective can be rewritten whether aligning weights or activations as
\begin{equation}
    \mathcal L(\boldsymbol{C}_l)
    =
    \lVert\widetilde{\boldsymbol{F}}_l^B -\boldsymbol{C}_l \widehat{\boldsymbol{F}}_l^A\rVert_F^2
    +
    \mu \lVert\boldsymbol{\Lambda}_l^B \boldsymbol{C}_l-\boldsymbol{C}_l \boldsymbol{\Lambda}_l^A\rVert_F^2.
\end{equation}

Let $\boldsymbol{G}_l$, $\boldsymbol{K}_l$, and $\boldsymbol{H}_l$ be the following matrices
\begin{align}
    \boldsymbol{G}_l &= \widehat{\boldsymbol{F}}_l^A {\widehat{\boldsymbol{F}}_l^A}{}^\top, \\
    \boldsymbol{H}_l &= \widetilde{\boldsymbol{F}}_l^B {\widehat{\boldsymbol{F}}_l^A}{}^\top, \\
    \boldsymbol{K}_l &= \boldsymbol{G}_l \otimes \boldsymbol{I}_{k_l^B} + 
    \mu\left( \boldsymbol{I}_{k_l^A}\otimes {(\boldsymbol{\Lambda}_l^B)^2} 
    -2\,\boldsymbol{\Lambda}_l^A \otimes \boldsymbol{\Lambda}_l^B
    +{(\boldsymbol{\Lambda}_l^A)^2}\otimes \boldsymbol{I}_{k_l^B} \right),
\end{align}
where $\otimes$ is the Kronecker product.
We then have the following result.

\begin{proposition}
    The optimal spectral transformation minimising the spectral alignment objective $\boldsymbol{C}_l^* = \argmin_{\boldsymbol{C}_l} \mathcal{L}(\boldsymbol{C}_l)$ is given by
    $$\boldsymbol{C}_l^* = \operatorname{unvec}_{k_l^B,k_l^A} \left( \boldsymbol{K}_l^\dagger\operatorname{vec}(\boldsymbol{H}_l) \right).$$
\end{proposition}

\begin{proof}
    The gradient of the loss with respect to $\boldsymbol{C}_l$ is
    \begin{equation*}
        \nabla_{\boldsymbol{C}_l}\mathcal{L}(\boldsymbol{C}_l)
        =
        2(\boldsymbol{C}_l \boldsymbol{G}_l-\boldsymbol{H}_l)
        +
        2\mu(
        {(\boldsymbol{\Lambda}_l^B)^2}\boldsymbol{C}_l
        -2\boldsymbol{\Lambda}_l^B \boldsymbol{C}_l \boldsymbol{\Lambda}_l^A
        +\boldsymbol{C}_l {(\boldsymbol{\Lambda}_l^A)^2}
        ).
    \end{equation*}
    Setting the gradient to zero yields the optimality condition
    \begin{equation*}
        \boldsymbol{C}_l^* \boldsymbol{G}_l
        +
        \mu(
        {(\boldsymbol{\Lambda}_l^B)^2}\boldsymbol{C}_l^*
        -2\boldsymbol{\Lambda}_l^B \boldsymbol{C}_l^* \boldsymbol{\Lambda}_l^A
        +\boldsymbol{C}_l^* {(\boldsymbol{\Lambda}_l^A)^2}
        )
        =
        \boldsymbol{H}_l,
    \end{equation*}
    or equivalently
    \begin{equation*}
        \mu{(\boldsymbol{\Lambda}_l^B)^2}\boldsymbol{C}_l^*
        -2\mu\,\boldsymbol{\Lambda}_l^B \boldsymbol{C}_l^* \boldsymbol{\Lambda}_l^A
        +
        \boldsymbol{C}_l^* (\boldsymbol{G}_l+\mu\,{(\boldsymbol{\Lambda}_l^A)^2})
        =
        \boldsymbol{H}_l
        .
    \end{equation*}
    This is a generalised Sylvester matrix equation.
    We can solve the equation explicitly row-wise or resort to a compact vectorised expression. 
    Applying the vectorisation identity
    \begin{equation*}
        \operatorname{vec}(\boldsymbol{A} \boldsymbol{X} \boldsymbol{B})
        =
        (\boldsymbol{B}^\top \otimes \boldsymbol{A})\operatorname{vec}(\boldsymbol{X}),
    \end{equation*}
    and using that $\boldsymbol{G}_l$ is symmetric while $\boldsymbol{\Lambda}_l^A$ and $\boldsymbol{\Lambda}_l^B$ are diagonal, we obtain the explicit compact solution
    \begin{equation*}
        \operatorname{vec}(\boldsymbol{C}_l^*)
        =
        \boldsymbol{K}_l^\dagger\operatorname{vec}(\boldsymbol{H}_l)
        .
    \end{equation*}
    When $\boldsymbol{K}_l$ is invertible, for instance if $\boldsymbol{G}_l$ is positive definite, then the Moore-Penrose pseudoinverse reduces to the inverse $\boldsymbol{K}_l^\dagger = \boldsymbol{K}_l^{-1}$.
    Finally, unvectorising we have
    \begin{equation*}
        \boldsymbol{C}_l^*
        =
        \operatorname{unvec}_{k_l^B,k_l^A}
        \left(
        \boldsymbol{K}_l^\dagger\operatorname{vec}(\boldsymbol{H}_l)
        \right).
    \end{equation*}
\end{proof}

\subsection{Mixed weight space spectral re-basin}
\label{sec: Mixed weight space spectral re-basin}

When performing weight-based re-basin, we transform the weights $\boldsymbol{W}_l^A$ of network $A$ to align with those of network $B$ and thus of $B$'s architecture. For weights, unlike activations, we need to account for realignments at the previous layers. Thus the transfered weights $\boldsymbol{W}_l^{A\to B}$ must satisfy
\begin{equation}
    \boldsymbol{W}_l^{A\to B} \boldsymbol{T}_{l-1}^* = \boldsymbol{T}_l^*\boldsymbol{W}_l^A.
\end{equation}
The issue in our spectral formulation is that we do not constrain spectral solutions $\boldsymbol{C}_l$ to correspond to invertible (for same width architectures) or full rank (different widths) transforms $\boldsymbol{T}_l$. Thus, we must resort to the Moore-Penrose pseudoinverse instead to compute $\boldsymbol{W}_l^{A\to B}$ (Eq.~(\ref{eq: transfer W_A to W_B})), which might bring errors compared to an invertible transformation by dropping information from $A$ but not from $B$.

While $\boldsymbol{W}_l^{A\to B}$ aims to bring the weights of network $A$ to the same loss basin as that of network $B$, albeit with the use of pseudo-inverts, we could instead avoid them by mapping both weights $\boldsymbol{W}_l^A$ and $\boldsymbol{W}_l^B$ to a shared space of weights of a new network that mixes between the architectures of $A$ and $B$. This would treat $A$ and $B$ equally, unlike the asymmetric treatment in our main setting.

To achieve this, note that the optimal alignment $\boldsymbol{T}_l^*$ aims to satisfy the symmetry $\boldsymbol{W}_l^B \boldsymbol{T}_{l-1}^* \approx \boldsymbol{T}_l^* \boldsymbol{W}_l^A$, rather than $\boldsymbol{W}_l^B \approx \boldsymbol{T}_l^* \boldsymbol{W}_l^A {\boldsymbol{T}_{l-1}^*}^\dagger$. 
Thus, 
we suggest to transform both $\boldsymbol{W}_l^A$ and $\boldsymbol{W}_l^B$ to $\boldsymbol{W}_l^{{(A\to B)} / {2}}\in\mathbb{R}^{d_l^B\times D_{l-1}^A}$ and $\boldsymbol{W}_l^{{(B\to A)} / {2}}\in\mathbb{R}^{d_l^B\times D_{l-1}^A}$ belonging to a shared weight space and basin without approximation induced from using pseudo inverts
\begin{equation}
    \boldsymbol{W}_l^{{(A\to B)} / {2}} = \boldsymbol{T}_l^* \boldsymbol{W}_l^A
    \quad \text{and} \quad
    \boldsymbol{W}_l^{{(B\to A)} / {2}} = \boldsymbol{W}_l^B \boldsymbol{T}_{l-1}^*.
\end{equation}
Note that if the transformations are not invertible, this formulation treats equally both networks $A$ and $B$, as transforms are applied to the weights of both networks.
Interpolation can then be done between the warped weights $\boldsymbol{W}_l^{{(A\to B)} / {2}}$ and $\boldsymbol{W}_l^{{(A\to B)} / {2}}$. However, these weights cannot be directly fed to $A$ or $B$'s neural architectures. Instead, they need to be fed to an architecture oscillating between the widths of $A$ and $B$. Rather than running in a new architecture, should we want to return in say $B$'s (resp.\ $A$'s) architecture, we would need to use the pseudoinverse ${\boldsymbol{T}_{l-1}^*}^\dagger$ (resp.\ ${\boldsymbol{T}_l^*}^\dagger$) to the right (resp.\ left) of $\boldsymbol{W}_l^{(A\to B)/2}$ (resp. $\boldsymbol{W}_l^{(B\to A)/2}$).

\subsection{Effect of matching direction}

\label{app:matching_direction}

Spectral re-basin is directional in general. 
Given two models $A$ and $B$, our main formulation learns maps
$
    \mT_l^{A\to B}:\mathbb{R}^{d_l^A}\to\mathbb{R}^{d_l^B}$
and transports model $A$ into the parameter space of model $B$. 
The resulting endpoint $\param^{A\to B}$ can then be interpolated with $\param^B$. 
One could instead learn maps $
    \mT_l^{B\to A}:\mathbb{R}^{d_l^B}\to\mathbb{R}^{d_l^A}$
and interpolate $\param^{B\to A}$ with $\param^A$. 
These two procedures are not equivalent in general.

For the weight-based variant, the forward direction $A\to B$ solves
\begin{equation}
    \min_{\mC_l^{A\to B}}
    \left\|
    \widehat{\mW}_l^B \mC_{l-1}^{A\to B}
    -
    \mC_l^{A\to B}\widehat{\mW}_l^A
    \right\|_F^2
    +
    \mu
    \left\|
    \bm{\Lambda}_l^B \mC_l^{A\to B}
    -
    \mC_l^{A\to B}\bm{\Lambda}_l^A
    \right\|_F^2.
    \label{eq:app_direction_forward}
\end{equation}
The reverse direction $B\to A$ instead solves
\begin{equation}
    \min_{\mC_l^{B\to A}}
    \left\|
    \widehat{\mW}_l^A \mC_{l-1}^{B\to A}
    -
    \mC_l^{B\to A}\widehat{\mW}_l^B
    \right\|_F^2
    +
    \mu
    \left\|
    \bm{\Lambda}_l^A \mC_l^{B\to A}
    -
    \mC_l^{B\to A}\bm{\Lambda}_l^B
    \right\|_F^2.
    \label{eq:app_direction_reverse}
\end{equation}
The minimisers of Eq.~(\ref{eq:app_direction_forward}) and Eq.~(\ref{eq:app_direction_reverse}) are not necessarily inverses of each other. 
They would coincide up to inversion only in an idealised case where the maps are square and invertible, the spectral bases are not truncated, and the two models admit an exact zero-residual correspondence. 
In the regimes studied in this paper, these assumptions generally do not hold: the maps can be rectangular, the spectral representation is truncated to the low-frequency subspace, and the correspondence is approximate.

The directionality is important when the widths differ. 
If $A$ is narrower than $B$, then $\mT_l^{A\to B}$ is a tall map that embeds the lower-dimensional neuron space of $A$ into the wider neuron space of $B$. 
The transported weights
\begin{equation}
    \mW_l^{A\to B}
    =
    \mT_l^{A\to B}
    \mW_l^A
    \left(\mT_{l-1}^{A\to B}\right)^\dagger
\end{equation}
therefore have the same shape as $\mW_l^B$, so the interpolation is performed in the wider architecture. 
In contrast, the reverse direction $B\to A$ compresses the wider model into the narrower architecture:
\begin{equation}
    \mW_l^{B\to A}
    =
    \mT_l^{B\to A}
    \mW_l^B
    \left(\mT_{l-1}^{B\to A}\right)^\dagger.
\end{equation}
This reverse interpolation is well-defined, but it evaluates a different path in a different parameter space. 
The two midpoint models are not the same object.

This directionality is also reflected in the layerwise error bound. 
For $A\to B$, the bound contains the projection term
\begin{equation}
    \Pi_l^{A\to B}
    =
    \left\|
    \mW_l^B
    \left(
    \mI
    -
    \mT_{l-1}^{A\to B}
    \left(\mT_{l-1}^{A\to B}\right)^\dagger
    \right)
    \right\|_F.
\end{equation}
When $\mT_{l-1}^{A\to B}$ is rectangular, this term measures how much of the target layer $\mW_l^B$ lies outside the subspace reachable from the transported source model. 
The corresponding reverse-direction term is different as it is computed with $\mT_{l-1}^{B\to A}$ and the target layer $\mW_l^A$. 
Thus, the theoretical barrier bound is also directional.

In the main experiments, we fix the matching direction rather than treating direction as an additional hyperparameter. 
For identical-width experiments, we choose one endpoint as the reference model $B$ and transport the other endpoint $A$ into its coordinate system. 
For mismatched-width experiments, we always transport the narrower model into the wider model, i.e., $\times 1\to\times 4$ and $\times 4\to\times 8$. 
This convention matches the zero-padding protocol used by the baselines: all midpoint models are evaluated in the wider architecture. 
It also avoids conflating alignment quality with compression error from forcing a wider endpoint into a narrower architecture.

For activation-based spectral re-basin, the same directional issue applies. 
The forward activation objective learns $\mT_l^{A\to B}$ by solving
\begin{equation}
    \min_{\mC_l^{A\to B}}
    \left\|
    \widehat{\mZ}_l^B
    -
    \mC_l^{A\to B}
    \widehat{\mZ}_l^A
    \right\|_F^2
    +
    \mu
    \left\|
    \bm{\Lambda}_l^B \mC_l^{A\to B}
    -
    \mC_l^{A\to B}\bm{\Lambda}_l^A
    \right\|_F^2,
\end{equation}
whereas the reverse direction exchanges the roles of $A$ and $B$. 
Since the learned maps are then converted into transported weights, the final interpolation path remains direction-dependent for the same reasons as in the weight-based variant.

We do not impose a cycle-consistency constraint such as
\begin{equation}
    \mT_l^{B\to A}\mT_l^{A\to B}\approx \mI
    \quad\text{or}\quad
    \mT_l^{A\to B}\mT_l^{B\to A}\approx \mI.
\end{equation}
Such a constraint would bias the method toward bijective correspondences and would work against the main purpose of our framework: allowing non-bijective relations such as splitting, merging, and cross-width neuron correspondences. 
Thus, directionality is an expected feature of spectral re-basin in the mismatched-width setting, not an artefact of the implementation.

\section{Complexity comparison to weight matching and activation matching}

A practical distinction from permutation-based re-basin is that the core alignment step in spectral re-basin is continuous rather than combinatorial. In Git Re-Basin, activation matching solves a layerwise linear assignment problem after collecting activations, while weight matching approximates a harder joint permutation problem by repeated coordinate-descent updates of layerwise assignments; the exact joint formulation is NP-hard for deep networks, and the straight-through estimator is more expensive still because it repeatedly projects through the permutation solver during optimisation \cite{ainsworth2023git}. By contrast, our spectral method solves for a coefficient matrix $C$ in reduced spectral coordinates. This turns the alignment subproblem into a ridge-regularised least-squares system on $k \times k$ variables, where $k$ is the number of retained graph modes. Thus, spectral re-basin replaces repeated combinatorial search over hidden-unit permutations with a small continuous solve, while still encoding layerwise functional structure through the graph operators.

For a layer of width $d$, activation matching requires a forward pass to collect activations and then solves a linear assignment problem (LAP) on a $d\times d$ cost matrix, so after the activation pass its per-layer matching cost scales roughly cubically with width.  Weight matching is structurally more expensive: the exact joint objective is NP-hard, and practical solvers instead perform repeated LAP updates across layers until convergence. STE is costlier still, because it repeatedly invokes that projection inside a training loop. By contrast, in spectral re-basin, the unknown is a continuous $k \times k$ spectral coefficient matrix C, where $k$ denotes the number of retained modes and is typically much smaller than the layer width. The descriptor projections cost approximately $O((d_A+d_B )km)$ for $m$ descriptor channels, while the main optimisation reduces to a ridge-regularised linear system in $k^2$ variables. In the diagonalised or whitened setting, this system even decouples entrywise. Thus, the computational simplification is genuine: the difficult step is no longer a search over permutations in $S_d$, but the solution of a reduced continuous problem in spectral coordinates.

\section{Matching multiple networks}
\label{app:Matching multiple networks}

So far, we have considered spectral re-basin as a pairwise procedure: given two networks $A$ and $B$, we estimate layerwise maps that transport one model
into the coordinate system of the other. This is sufficient for studying linear path loss barriers  between two independently trained models, but it becomes
unsatisfactory once more than two networks are involved.

The difficulty is that pairwise matches are generally not globally consistent. If we align network $A$ to $B$, and then $B$ to $C$, there is no reason
for the induced alignment from $A$ to $C$ to agree with the one obtained by matching $A$ and $C$ directly. In other words, pairwise matching is typically reference-dependent and may violate cycle consistency. This is nontrivial when the goal is to analyse families of solutions, construct shared low-loss regions, or merge many models at once \cite{horoi2024harmony, ito2025linear}.

To overcome this, we extend spectral re-basin from pairwise alignment to multiway alignment. Instead of matching each network to a chosen reference, we introduce a shared latent coordinate system at every layer (similar to in spirit to \S\ref{sec: Mixed weight space spectral re-basin}) and match all
networks to this common space simultaneously. 
This yields three advantages.
First, it removes the arbitrary choice of a reference model. 
Second, it makes the correspondences synchronised across the whole collection. 
Third, it produces a common barycentric representation that can be used to control pairwise distances and interpolation barriers among all matched networks.

\subsection{Set up}
Let $ \mathcal{H}^{(1)},\ldots,\mathcal{H}^{(M)}$ be $M$ feed-forward networks. For network $m\in\{1,\ldots,M\}$, and let  $\boldsymbol{W}_l^{(m)}\in
    \mathbb{R}^{d_l^{(m)}\times d_{l-1}^{(m)}} $ be the corresponding weights for $  l=1,\ldots,L$. 
As before, we assume a common input dimension $d_0$ and common output dimension $d_L$, while hidden widths may vary with $m$. At each hidden layer $l$, network $m$ induces a graph shift operator $
    \boldsymbol{\Delta}_l^{(m)}
    \approx
    \boldsymbol{\Phi}_l^{(m)}
    \boldsymbol{\Lambda}_l^{(m)}
    {\boldsymbol{\Phi}_l^{(m)}}^{\top}$, with truncated spectral rank $k_l^{(m)}$. 
    We also define the spectral weights $
    \widehat{\boldsymbol{W}}_l^{(m)}
    =
    {\boldsymbol{\Phi}_l^{(m)}}^{\top}
    \boldsymbol{W}_l^{(m)}
    \boldsymbol{\Phi}_{l-1}^{(m)}$.
For the shared latent space, we choose dimensions
 as  $q_0=d_0$, $q_L=d_L$, and $q_l \le \min_m k_l^{(m)}$ for $1\le l\le L-1$.
The integer $q_l$ is the dimension of the common layer-$l$ latent space to
which all networks are aligned. 
We denote by $
    \overline{\boldsymbol{W}}_l
    \in
    \mathbb{R}^{q_l\times q_{l-1}}$
the shared latent weight matrix at layer $l$, and by
$
    \overline{\boldsymbol{\Lambda}}_l
    \in
    \mathbb{R}^{q_l\times q_l}
$
a diagonal latent graph-spectrum. For each network $m$, the layerwise map into the latent space is represented spectrally by $
    \boldsymbol{C}_l^{(m)}
    \in
    \mathbb{R}^{q_l\times k_l^{(m)}}$, 
    $\boldsymbol{C}_0^{(m)}=\boldsymbol{I}_{d_0}$, and $
    \boldsymbol{C}_L^{(m)}=\boldsymbol{I}_{d_L}$.
Thus $\boldsymbol{C}_l^{(m)}$ plays the same role as the pairwise spectral map,
but now it transports network $m$ into the shared latent coordinates rather
than into another single network.

\subsection{A shared latent objective}

The guiding principle is the same as in the pairwise case: after transport, each network should look like the same latent model, both in terms of its layerwise weights and in terms of the graph geometry of its hidden representations. This leads to the multiway objective
\begin{equation}
\label{eq:multiway-spectral-objective}
    \sum_{m=1}^{M}\sum_{l=1}^{L}
    \left\|
    \overline{\boldsymbol{W}}_l \boldsymbol{C}_{l-1}^{(m)}
    -
    \boldsymbol{C}_l^{(m)} \widehat{\boldsymbol{W}}_l^{(m)}
    \right\|_F^2
    +
    \sum_{m=1}^{M}\sum_{l=1}^{L-1}
    \mu_l
    \left\|
    \overline{\boldsymbol{\Lambda}}_l \boldsymbol{C}_l^{(m)}
    -
    \boldsymbol{C}_l^{(m)} \boldsymbol{\Lambda}_l^{(m)}
    \right\|_F^2. 
\end{equation}
The first term is the multiway feature-alignment. It requires the transported layer of each network to agree with the same latent weight matrix $\overline{\boldsymbol{W}}_l$. The second term is the multiway graph-functional term. It requires every network's layer graph to be compatible with the same latent spectral template $\overline{\boldsymbol{\Lambda}}_l$. 

This formulation contains pairwise matching as a special case. If one fixes $\overline{\boldsymbol{W}}_l$ and $\overline{\boldsymbol{\Lambda}}_l$ to
those of a chosen reference network, Eq.~(\ref{eq:multiway-spectral-objective})
reduces to matching every model independently to that reference. 
Specifically,  Eq.~(\ref{eq:multiway-spectral-objective}) is the barycentric extension of pairwise spectral re-basin. In the pairwise setting, the target network provides the coordinate system and the feature template. In the multiway setting, both are replaced by learned latent objects $\overline{\boldsymbol{W}}_l$ and $\overline{\boldsymbol{\Lambda}}_l$. The resulting maps are therefore synchronised by construction: every network is matched to the same hidden geometry and the same latent layerwise model.
Note that for fixed correspondence maps, the latent templates have simple least-squares updates, which can be obtained by the least-squares Fréchet mean of the transported spectral weights.

\subsection{Consistency of induced pairwise maps}

Once all networks are aligned to the same latent space, we can recover induced pairwise correspondences between any two networks $i$ and $j$ by composing
through the shared coordinates:
\begin{equation}
    \boldsymbol{P}_l^{(j\leftarrow i)}
    :=
    {\boldsymbol{C}_l^{(j)}}^{\dagger}
    \boldsymbol{C}_l^{(i)} .
    \label{eq:induced-pairwise-map}
\end{equation}
This is the multiway analogue of a pairwise spectral map. The advantage is that these induced maps inherit consistency from the shared latent representation.

\begin{proposition}
\label{prop:cycle-consistency}
Assume that, at layer $l$, every map $\boldsymbol{C}_l^{(m)}$ has full row
rank, so that
\begin{equation}
    \boldsymbol{C}_l^{(m)}{\boldsymbol{C}_l^{(m)}}^{\dagger}
    =
    \boldsymbol{I}_{q_l}.
\end{equation}
Then the induced pairwise maps in Eq.~(\ref{eq:induced-pairwise-map}) satisfy the cycle-consistency relation
\begin{equation}
    \boldsymbol{P}_l^{(k\leftarrow j)}
    \boldsymbol{P}_l^{(j\leftarrow i)}
    =
    \boldsymbol{P}_l^{(k\leftarrow i)}
    \qquad
    \text{for all } i,j,k .
    \label{eq:cycle-consistency}
\end{equation}
\end{proposition}

\begin{proof}
By definition,  $
    \boldsymbol{P}_l^{(k\leftarrow j)}
    \boldsymbol{P}_l^{(j\leftarrow i)}
    =
    {\boldsymbol{C}_l^{(k)}}^{\dagger}
    \boldsymbol{C}_l^{(j)}
    {\boldsymbol{C}_l^{(j)}}^{\dagger}
    \boldsymbol{C}_l^{(i)}$.
Since $\boldsymbol{C}_l^{(j)}{\boldsymbol{C}_l^{(j)}}^{\dagger}
=
\boldsymbol{I}_{q_l}$, this simplifies to $
    {\boldsymbol{C}_l^{(k)}}^{\dagger}
    \boldsymbol{C}_l^{(i)}
    =
    \boldsymbol{P}_l^{(k\leftarrow i)}$.
\end{proof}

Prop.~\ref{prop:cycle-consistency} shows that pairwise alignments estimated independently do not usually compose correctly, and  the relation between three networks may depend on which intermediate anchor is
used. In contrast, once all networks are matched to a single latent space, the induced pairwise maps are automatically synchronised.

\subsection{Multi-network re-basin and pairwise barrier }

To connect the multiway construction back to linear path loss barriers, we define the rebased spectral weights of network $m$ in the shared latent coordinates:
\begin{equation}
    \overline{\boldsymbol{W}}_l^{(m\to\star)}
    :=
    \boldsymbol{C}_l^{(m)}
    \widehat{\boldsymbol{W}}_l^{(m)}
    {\boldsymbol{C}_{l-1}^{(m)}}^{\dagger}.
    \label{eq:shared-rebased-weight}
\end{equation}
This is the multi-network analogue of the pairwise rebased weight
$\boldsymbol{W}_l^{A\to B}$: it expresses network $m$ in the shared latent coordinates.
We next define the layerwise residual of network $m$ relative to the latent barycenter:
\begin{equation}
    R_l^{(m)}
    :=
    \left\|
    \overline{\boldsymbol{W}}_l \boldsymbol{C}_{l-1}^{(m)}
    -
    \boldsymbol{C}_l^{(m)} \widehat{\boldsymbol{W}}_l^{(m)}
    \right\|_F .
    \label{eq:multiway-residual}
\end{equation}
This is the multi-network version of the pairwise alignment residual. It measures how well the transported layer of network $m$ agrees with the shared latent weight matrix.

Because the maps may be rectangular, we also define the projection error
\begin{equation}
    \Pi_l^{(m)}
    :=
    \left\|
    \overline{\boldsymbol{W}}_l
    \left(
    \boldsymbol{I}
    -
    \boldsymbol{C}_{l-1}^{(m)}
    {\boldsymbol{C}_{l-1}^{(m)}}^{\dagger}
    \right)
    \right\|_F .
    \label{eq:multiway-projection}
\end{equation}
This measures how much of the latent layer-$(l-1)$ space is not reachable by network $m$ under the transport map. It vanishes when $\boldsymbol{C}_{l-1}^{(m)}$ is full row rank.

Combining these two effects, we define
\begin{equation}
    \alpha_l^{(m)}
    :=
    \Pi_l^{(m)}
    +
    R_l^{(m)}
    \left\|
    {\boldsymbol{C}_{l-1}^{(m)}}^{\dagger}
    \right\|_2 .
    \label{eq:multiway-alpha}
\end{equation}
The quantity $\alpha_l^{(m)}$ is the total layerwise deviation of the rebased
network $m$ from the latent barycenter at layer $l$.
By the same argument as in the pairwise case, we obtain the bound
\begin{equation}
    \left\|
    \overline{\boldsymbol{W}}_l^{(m\to\star)}
    -
    \overline{\boldsymbol{W}}_l
    \right\|_F
    \le
    \alpha_l^{(m)} .
    \label{eq:multiway-barycenter-distance}
\end{equation}
Thus each network is controlled layer by layer by its distance to the common
latent model. Note that controlling distance to the same barycenter also controls distances between every pair of rebased networks. Indeed, by the triangle inequality,
\begin{equation}
    \left\|
    \overline{\boldsymbol{W}}_l^{(i\to\star)}
    -
    \overline{\boldsymbol{W}}_l^{(j\to\star)}
    \right\|_F
    \le
    \alpha_l^{(i)}+\alpha_l^{(j)} .
    \label{eq:pairwise-via-barycenter}
\end{equation}
This leads to the following multi-network barrier bound.
\begin{proposition}
\label{prop:multiway-pairwise-barrier}
    Fix two indices $i,j\in\{1,\ldots,M\}$, and let $
    \overline{\param}^{(i\to\star)}
    =
    \left\{
    \overline{\boldsymbol{W}}_l^{(i\to\star)}
    \right\}_{l=1}^{L}$ and $
    \overline{\param}^{(j\to\star)}
    =
    \left\{
    \overline{\boldsymbol{W}}_l^{(j\to\star)}
    \right\}_{l=1}^{L}$.
Consider the linear interpolation in the shared latent space, $
    \overline{\param}^{(ij)}(t)
    =
    (1-t)\,\overline{\param}^{(i\to\star)}
    +
    t\,\overline{\param}^{(j\to\star)}$ for  $t\in[0,1]$.
Assume that the loss function $\mathcal{L}$ is twice differentiable along this segment and that $
    \left\|
    \nabla^2 \mathcal{L}\left(\overline{\param}^{(ij)}(t)\right)
    \right\|_2
    \le
    \beta$ for all $t\in[0,1]$.
Then
\begin{equation}
    \max_{t\in[0,1]}
    \mathcal{L}\left(\overline{\param}^{(ij)}(t)\right)
    -
    \max
    \left\{
    \mathcal{L}\left(\overline{\param}^{(i\to\star)}\right),
    \mathcal{L}\left(\overline{\param}^{(j\to\star)}\right)
    \right\}
    \le
    \frac{\beta}{8}
    \sum_{l=1}^{L}
    \left(
    \alpha_l^{(i)}+\alpha_l^{(j)}
    \right)^2 .
\label{eq:multiway-pairwise-barrier}
\end{equation}
\end{proposition}

\begin{proof}
By Eq.~(\ref{eq:pairwise-via-barycenter}), we have  $
    \left\|
    \overline{\boldsymbol{W}}_l^{(i\to\star)}
    -
    \overline{\boldsymbol{W}}_l^{(j\to\star)}
    \right\|_F
    \le
    \alpha_l^{(i)}+\alpha_l^{(j)}$.
Hence the squared parameter distance between the two rebased models satisfies $
    \left\|
    \overline{\param}^{(i\to\star)}
    -
    \overline{\param}^{(j\to\star)}
    \right\|_2^2
    \le
    \sum_{l=1}^{L}
    \left(
    \alpha_l^{(i)}+\alpha_l^{(j)}
    \right)^2$.
The claim then follows from the same one-dimensional smoothness argument.
\end{proof}

Prop.~\ref{prop:multiway-pairwise-barrier} is the multi-network analogue of the pairwise bound. It shows
that once every model is close to a shared latent barycenter, then every pair of rebased models is close to one another, and consequently every pairwise linear interpolation barrier is controlled.

\section{Experimental details}\label{app:exp_detail}

Here we provide the experimental setups and details used in \S\ref{sec:exp}, including matching on identical architectures (\S\ref{sec:Matching on identical architectures}), matching across mismatched widths (\S\ref{sec:Matching across mismatched widths}), and  matching asymmetric networks of different widths (\S\ref{sec: Matching asymmetric networks of different widths}). 
Throughout the experiments, we compare two independently trained endpoint networks, denoted by $A$ and $B$. Unless otherwise stated, model $B$ is treated as the reference coordinate system, and all alignment methods first map model $A$ into the coordinate system or the width of model $B$ before evaluating the midpoint of the linear interpolation.
The experiments are conducted on NVIDIA HGX H100. 

\subsection{Evaluation protocol}

Let $\param^A$ and $\param^B$ denote the trained parameters of two endpoint networks. For an alignment method that produces transformed parameters $\param^{A\to B}$, we evaluate the line segment
\begin{equation}
    \param(t) = (1-t)\param^{A\to B} + t\param^B,
    \qquad t\in[0,1].
\end{equation}
For the main merging on identical architectures and mismatched widths, we report the test accuracy at the midpoint $t=1/2$:
\begin{equation}
    \param_{\mathrm{mid}}
    =
    \frac{1}{2}\param^{A\to B}
    +
    \frac{1}{2}\param^B.
\end{equation}
For the asymmetric-network experiments, we report the midpoint test loss barrier
\begin{equation}
    \mathcal{B}_{1/2}
    =
    \mathcal{L}\!\left(
    \frac{1}{2}\param^{A\to B}
    +
    \frac{1}{2}\param^B
    \right)
    -
    \frac{1}{2}
    \left(
    \mathcal{L}(\param^{A\to B})
    +
    \mathcal{L}(\param^B)
    \right).
\end{equation}
When no alignment is applied, $\param^{A\to B}$ is simply $\param^A$ in the identical-width case and the zero-padded embedding of $\param^A$ in the cross-width case. 
We report the mean and standard deviation over eight independently trained model pairs.

For methods using activations, we use only training-set data to compute alignments. Test data are used only for final evaluation. All methods are evaluated under the same trained endpoints, the same alignment batches, and the same test set. For architectures with batch-normalisation layers, we reset the running batch-normalisation statistics of the merged/interpolated model using the training data before test evaluation, following prior work's practice. The endpoint accuracies and ensemble accuracies reported are computed using the same evaluation pipeline.

\subsection{Datasets and base architectures}

\subsubsection{CIFAR experiments}

For identical-width and mismatched-width experiments, we use VGG11 on CIFAR-10 and ResNet20 on CIFAR-100.
The VGG11 experiments use width multipliers $\times 1$, $\times 4$, and $\times 8$. The ResNet20 experiments also use width multipliers $\times 1$, $\times 4$, and $\times 8$. The identical-architecture experiments compare pairs with the same architecture and the same width. The mismatched-width experiments compare models from the same architecture family but with different widths:
\textit{(i)} VGG11 $\times 1 \rightarrow \times 4$, 
\textit{(ii)} VGG11 $\times 4 \rightarrow \times 8$, 
\textit{(iii)} ResNet20 $\times 1 \rightarrow \times 4$, and 
\textit{(iv)} ResNet20 $\times 4 \rightarrow \times 8$.
In all cross-width experiments, the smaller model is aligned to the wider model.

Following the setup used by Stoica et al. (2024) \cite{stoica2024zipit}, CIFAR models are trained with a CLIP-style classification objective. Specifically, the class names are embedded using a fixed CLIP text encoder, producing class vectors 
$\{\vc_y\}_{y=1}^{C}\subset\mathbb{R}^{512}$. 
The neural network outputs an embedding $g_{\param}(\vx)\in\mathbb{R}^{512}$. During training and evaluation, the output embedding is normalised and classified by cosine similarity against the CLIP class vectors $ s_y(\vx)
    =
    100\cdot
    \frac{g_{\param}(\vx)^{\top}}{\|g_{\param}(\vx)\|_2}
    \vc_y$, and the model is trained with cross-entropy over the scores
$\{s_y(\vx)\}_{y=1}^{C}$.
We train the CIFAR models for 200 epochs using stochastic gradient descent with momentum $0.9$ and weight decay $5\times 10^{-4}$. 
When training with the CLIP-style objective, we use a base learning rate of $0.4$ and a linear learning-rate schedule: the learning-rate multiplier is warmed up from $0$ to $1$ during the first 5 epochs and then linearly decayed to $0$ by the end of training. 
The effective learning rate at epoch $e$ is therefore $0.4$ times the corresponding schedule multiplier. 
We use mixed-precision training. 
For CIFAR-10, images are normalised with mean $(0.4914,0.4822,0.4465)$ and standard deviation $(0.2470,0.2435,0.2616)$. 
For CIFAR-100, images are normalised with mean $(0.5071,0.4867,0.4408)$ and standard deviation $(0.2675,0.2565,0.2761)$. 
The training transform consists of random horizontal flipping, random cropping with padding of 4, conversion to a tensor, and normalisation. 
The test transform consists of conversion to a tensor followed by normalisation.

\subsubsection{Asymmetric network experiments}

For the asymmetric network experiments, we use the $\mW$-Asym construction of \cite{lim2024empirical}.
A $\mW$-Asym layer fixes a subset of entries in each linear map to random constants and keeps these entries untrained throughout optimisation. This breaks hidden-unit or channel permutation symmetries by assigning each neuron or channel a distinct fixed weight. The remaining entries are trainable.
We refer to \cite{lim2024empirical} for more details. 

We evaluate three width-mismatched asymmetric settings: 
\textit{(i)} MLP $128 \rightarrow 256$ on MNIST dataset, 
\textit{(ii)} ResNet20 $\times 4 \rightarrow \times 8$ on CIFAR-10 dataset, and 
\textit{(iii)} GIN $128 \rightarrow 256 $ on ogbn-arXiv. 
The MLP is a 4-layer network with LayerNorm. The ResNet20 uses the LayerNorm version from the asymmetric network setup. The GIN uses three message-passing layers with mean aggregation. For MNIST, we use no data augmentation. For CIFAR-10, we use random cropping and horizontal flipping during training. For ogbn-arXiv, training is transductive node classification on the full graph, and we follow the full-batch training setup from \cite{lim2024empirical}.

For each random seed, the $\mW$-Asym construction is sampled independently. 
That is, both the binary mask determining which entries are fixed and the corresponding fixed random constants are resampled for every trained endpoint. 
Consequently, two models in an alignment pair differ not only in random initialisation and width, but also in the specific symmetry-breaking mechanism used during training. 
During training of a given endpoint, the entries selected by its own mask are kept fixed, while the remaining entries are optimised. 
After training, we form the effective weight tensors of each endpoint, containing both trained entries and fixed entries, and use these effective tensors for alignment, interpolation, and evaluation. 
Thus, the intermediate models along the interpolation path are not constrained to preserve either endpoint's original $\mW$-Asym mask. 
This makes the setting more challenging than matching asymmetric networks that share the same symmetry breaking mechanism as the two endpoints may have incompatible fixed masks, incompatible fixed constants, and different widths.

\subsection{Construction of width-mismatched padded baselines}
Some baselines, such as direct averaging, weight matching, activation matching, and the standard same-width version of CCA Merge, require the two models to have matching parameter shapes. For cross-width experiments, we therefore construct a function-preserving zero-padded embedding of the smaller model into the larger architecture. These methods are marked with $^*$.

For a fully-connected layer with weight matrix $\mW_l^A\in\mathbb{R}^{d_l^A\times d_{l-1}^A}$ and target width $d_l^B\ge d_l^A$, we embed the smaller model by adding zero rows for new output units and zero columns for new input units. The next layer is padded consistently so that the added units do not affect the network output. For a convolutional layer with weights
$
    \mW_l^A\in
    \mathbb{R}^{C_{\mathrm{out}}^A\times C_{\mathrm{in}}^A\times k_h\times k_w}$, we add zero output filters and zero input-channel slices to match $
    \mathbb{R}^{C_{\mathrm{out}}^B\times C_{\mathrm{in}}^B\times k_h\times k_w}$.
For affine normalisation parameters, added channels are initialised to the identity/zero defaults: scale equal to 1, bias equal to 0, running mean equal to 0, and running variance equal to 1. The padded channels are therefore inactive, and the padded network computes exactly the same function as the original smaller network before interpolation.

For residual architectures, padding is applied consistently across all branches that meet at a residual addition. Projection shortcuts are padded in the same way as convolutional layers. For output layers, the output dimension is not padded because the class or CLIP-embedding output space is already shared and only the input dimension to the output layer is padded.

\subsection{Spectral re-basin implementation}

We evaluate two variants of our method: weight-based spectral re-basin and activation-based spectral re-basin. Both variants construct a layerwise neuron graph and solve a spectral least-squares problem to obtain a transformation from the neuron space of model $A$ to the neuron space of model $B$.

\subsubsection{Layer descriptors}

For the weight-based variant, each neuron or channel is represented by its incoming weight vector. For a linear layer, the descriptor matrix is simply the row-flattened weight matrix $\mF_l^X = \mW_l^X \in \mathbb{R}^{d_l^X\times d_{l-1}^X}$. 
For a convolutional layer, each output channel is treated as one node, and its filter tensor is flattened across input channels and spatial dimensions $    \mF_l^X
    =
    \mathrm{reshape}
    \left(
    \mW_l^X
    \right)
    \in
    \mathbb{R}^{C_{\mathrm{out}}^X\times (C_{\mathrm{in}}^X k_h k_w)}$.
For the activation-based variant, each neuron or channel is represented by its activation pattern on the alignment data. For a linear layer with activations $\mZ_l^X\in\mathbb{R}^{d_l^X\times n}$, rows are neurons and columns are examples. For a convolutional layer with an activation tensor $\mZ_l^X\in\mathbb{R}^{n\times C_l^X\times H_l\times W_l}$, we flatten the batch and spatial axes and use $\mF_l^X
    \in
    \mathbb{R}^{C_l^X\times (nH_lW_l)}$ as the descriptor matrix. 

\subsubsection{Neuron graph}

Given a descriptor matrix $\mF_l^X\in\mathbb{R}^{d_l^X\times p_l}$, we construct a weighted undirected $k$-nearest-neighbour graph over the $d_l^X$ rows. Distances are Euclidean distances between descriptor rows  $
    d_{ij}^2
    =
    \left\|
    (\mF_l^X)_{i,:}
    -
    (\mF_l^X)_{j,:}
    \right\|_2^2$.
We connect each node to its $k$ nearest neighbours, symmetrise the graph by taking the union of directed nearest-neighbour edges, and set the adjacency weight to
\begin{equation}
    (\mA_l^X)_{ij}
    =
    \exp\left(
    -\frac{d_{ij}^2}{(\sigma_l^X)^2}
    \right)
    \quad
    \text{if } i\sim j,
    \qquad
    (\mA_l^X)_{ij}=0
    \quad
    \text{otherwise}.
\end{equation}
The kernel bandwidth is $
    \sigma_l^X
    =
    \tau_\sigma
    \cdot
    \mathrm{median}\{d_{ij}: i<j\}$,
where $\tau_\sigma$ is swept over the grid specified in the \S\ref{app: Optimisation and hyperparameters}. 
The number of nearest neighbours $k$ is swept over the same grid-search protocol. 
We use the symmetric normalised graph Laplacian
\begin{equation}
    \bm{\Delta}_l^X
    =
    \mI
    -
    (\mD_l^X)^{-1/2}
    \mA_l^X
    (\mD_l^X)^{-1/2},
\end{equation}
where $\mD_l^X$ is the diagonal degree matrix. The eigendecomposition  $
    \bm{\Delta}_l^X
    =
    \bm{\Phi}_l^X
    \bm{\Lambda}_l^X
    {\bm{\Phi}_l^X}^{\top}$
is computed with eigenvalues ordered increasingly. We retain the lowest-frequency $
    q_l^X
    =
    \min\{d_l^X,50\}$
eigenvectors. If the full basis is used, this is equivalent to setting $q_l^X=d_l^X$.

\subsubsection{Weight-based spectral re-basin}

For weight-based alignment, we solve layer by layer. The previous-layer transformation is needed because a weight matrix maps from layer $l-1$ to layer $l$. In the spectral domain, the optimisation problem is
\begin{equation}
    \min_{\mC_l}
    \left\|
    \widehat{\mW}_l^B \mC_{l-1}
    -
    \mC_l \widehat{\mW}_l^A
    \right\|_F^2
    +
    \mu
    \left\|
    \bm{\Lambda}_l^B \mC_l
    -
    \mC_l \bm{\Lambda}_l^A
    \right\|_F^2,
    \label{eq:app_weight_spectral_objective}
\end{equation}
where $
    \widehat{\mW}_l^X
    =
    {\bm{\Phi}_l^X}^{\top}
    \mW_l^X
    \bm{\Phi}_{l-1}^X$.
\
The boundary maps are identities at the input and output $
    \mT_0=\mI, 
    \mT_L=\mI$.
For convolutional layers, the input transformation is applied over the input-channel dimension only. Equivalently, after flattening the convolutional kernel into a matrix, the aligned convolution is computed as
\begin{equation}
    \overline{\mW}_l^{A\to B}
    =
    \mT_l
    \overline{\mW}_l^A
    \left(
    \mT_{l-1}^{\dagger}
    \otimes
    \mI_{k_hk_w}
    \right),
\end{equation}
where $\overline{\mW}_l$ denotes the channel-flattened convolutional weight and $\otimes$ is the Kronecker product. The result is reshaped back to a convolutional-kernel format.

After solving Eq.~(\ref{eq:app_weight_spectral_objective}), the coordinate-space transformation is $
    \mT_l
    =
    \bm{\Phi}_l^B
    \mC_l
    {\bm{\Phi}_l^A}^{\top}$.
The transformed weight is
\begin{equation}
    \mW_l^{A\to B}
    =
    \mT_l
    \mW_l^A
    \mT_{l-1}^{\dagger}.
\end{equation}
The Moore-Penrose pseudoinverse is computed by SVD. 
For numerical stability, the least-squares solve is performed in double precision, and the final transformed parameters are cast back to the model dtype.

\subsubsection{Activation-based spectral re-basin}

For activation-based alignment, each layer is solved independently because activation descriptors already live in the layer representation space. The spectral objective is
\begin{equation}
    \min_{\mC_l}
    \left\|
    \widehat{\mZ}_l^B
    -
    \mC_l
    \widehat{\mZ}_l^A
    \right\|_F^2
    +
    \mu
    \left\|
    \bm{\Lambda}_l^B \mC_l
    -
    \mC_l \bm{\Lambda}_l^A
    \right\|_F^2,
    \label{eq:app_activation_spectral_objective}
\end{equation}
where $
    \widehat{\mZ}_l^X
    =
    {\bm{\Phi}_l^X}^{\top}
    \mZ_l^X$.
The resulting map is again $
    \mT_l
    =
    \bm{\Phi}_l^B
    \mC_l
    {\bm{\Phi}_l^A}^{\top}$.
We convert the learned activation maps into transported weights using the same formula as in the weight-based case $
    \mW_l^{A\to B}
    =
    \mT_l
    \mW_l^A
    \mT_{l-1}^{\dagger}$.
This gives a single parameter-space endpoint $\param^{A\to B}$.

\subsubsection{Optimisation and hyperparameters}
\label{app: Optimisation and hyperparameters}

For each dataset-architecture-width setting and each spectral re-basin variant, we train one additional endpoint pair using independent random seeds and reserve it solely for hyperparameter selection. This validation pair is excluded from the eight independently trained endpoint pairs used to compute the reported means and standard deviations. Before endpoint training, we also reserve 10\% of the original training data as a validation split: 5,000 examples for CIFAR-10 and CIFAR-100, 6,000 examples for MNIST, and the official validation split for ogbn-ArXiv. The remaining training data are used to train endpoint models, construct activation descriptors, fit the spectral transformations, and recalibrate batch-normalisation statistics. Validation examples are used only to rank candidate hyperparameter configurations; they are not used to construct neuron graphs or fit the layerwise maps. Test data are used only for final evaluation.

For each benchmark setting and spectral variant, we run one 30-trial Optuna \cite{akiba2019optuna} study with the TPE sampler, consisting of 10 startup trials followed by 20 guided trials. Each trial selects one global tuple $(k,\tau_{\sigma},\mu)$ shared across all hidden layers. The maps $C_l$ are solved separately at each layer, but their hyperparameters are not tuned independently by layer. The search space is $
    k\in\{3,5,\ldots,41\}$, $\tau_{\sigma}\in\{0.1,1,2,5,10\}$, $\mu\in\{0,10^{-4},10^{-3},10^{-2},10^{-1},1\}$.
The spectral rank is fixed to $q_l^X=\min\{d_l^X,50\}$.

Candidate configurations are ranked by midpoint accuracy on the held-out
validation pair for the classification experiments and by midpoint validation
loss barrier for the asymmetric-network experiments. After selection, the best
tuple is frozen and applied unchanged to all eight reported model pairs. We use the same held-out pair, validation split, and freezing principle for every tuned baseline, including CCA. Note that spectral re-basin evaluates more candidate configurations than the four CCA ridge values.

Activation descriptors, pairwise descriptor distances, and nearest-neighbour
rankings are computed once and cached across trials. For a fixed candidate, the layerwise spectral maps are obtained by direct convex least-squares solves. A 30-trial study requires approximately 0.5--1.5 hours for most settings and at most approximately 2 hours for the widest VGG setting. Applying a frozen configuration to a new CNN pair takes approximately 1--3 minutes. A separate 30-trial sweep is not performed for each of the eight reported pairs. The sensitivity analysis shows that ten trials recover most of the 30-trial performance and that gains beyond twenty trials are marginal.

\subsection{Baselines}

\paragraph{Na\"ive averaging.} For identical architectures, na\"ive averaging directly averages the two endpoint parameter vectors  $
    \param_{\mathrm{mid}}
    =
    \frac{1}{2}\param^A
    +
    \frac{1}{2}\param^B$.
For mismatched-width experiments, the smaller model is first embedded into the larger architecture using the function-preserving zero-padding. We then average the padded smaller model with the larger model. This baseline is marked with $^*$.

\paragraph{Weight matching.}
Weight matching refers to the weight-based permutation matching in Ainsworth et al. (2023) \cite{ainsworth2023git}. For each hidden layer or channel group, it solves a linear assignment problem to find a permutation that maximises weight similarity between the two endpoint networks. The permutation is then propagated through adjacent layers so that the transformed model remains functionally equivalent in the same-width case. For cross-width experiments, weight matching is applied after zero-padding the smaller model to the larger width, and is marked with $^*$. We do not include weight matching for asymmetric networks because the $\mW$-Asym construction explicitly removes the hidden-unit or channel permutation symmetries exploited by this baseline.

\paragraph{Activation matching.}
Activation matching also solves a linear assignment problem, but the matching score is computed from activation correlations instead of raw weights. Activations are collected on the same alignment data used by all activation-based methods. In cross-width experiments, activation matching is applied after function-preserving zero-padding and is marked with $^*$.

\paragraph{OT fusion.}
OT fusion computes a soft transport plan between neurons or channels using activation-based costs and uses the transport plan to fuse the networks. Unlike the zero-padded baselines, OT fusion can be applied directly to different widths. However, the transported network produced by OT fusion is generally not a function-preserving reparameterisation of the source model, because a soft transport can mix units rather than merely relabeling or padding them. We still include OT fusion because it is a natural non-bijective alignment baseline.

\paragraph{CCA merge.}
CCA merge aligns networks by finding linear combinations of activations that maximise canonical correlations. In the identical-width setting, we use regularised CCA as in Horoi et al. (2024) \cite{horoi2024harmony}. The regularisation parameter is selected on a validation pair and then fixed for all reported pairs. In the mismatched-width setting, we evaluate two variants. The first, CCA merge$^*$, applies zero-padding to match widths before applying the same CCA merge pipeline. The second, CCA merge$^\dagger$, applies CCA directly across different widths by adding a ridge term to the covariance matrices.
This regularisation stabilises the CCA solve when the covariance matrices have different ranks or are ill-conditioned. We test
$\varepsilon\in \{10^{-3}, 10^{-2}, 10^{-1}, 1\}$ and report the best performance.

\section{Additional experiments}\label{app:additional_exp}

\subsection{Ablation studies}

\begin{figure*}[t]
    \centering
     \includegraphics[width=0.65\textwidth]{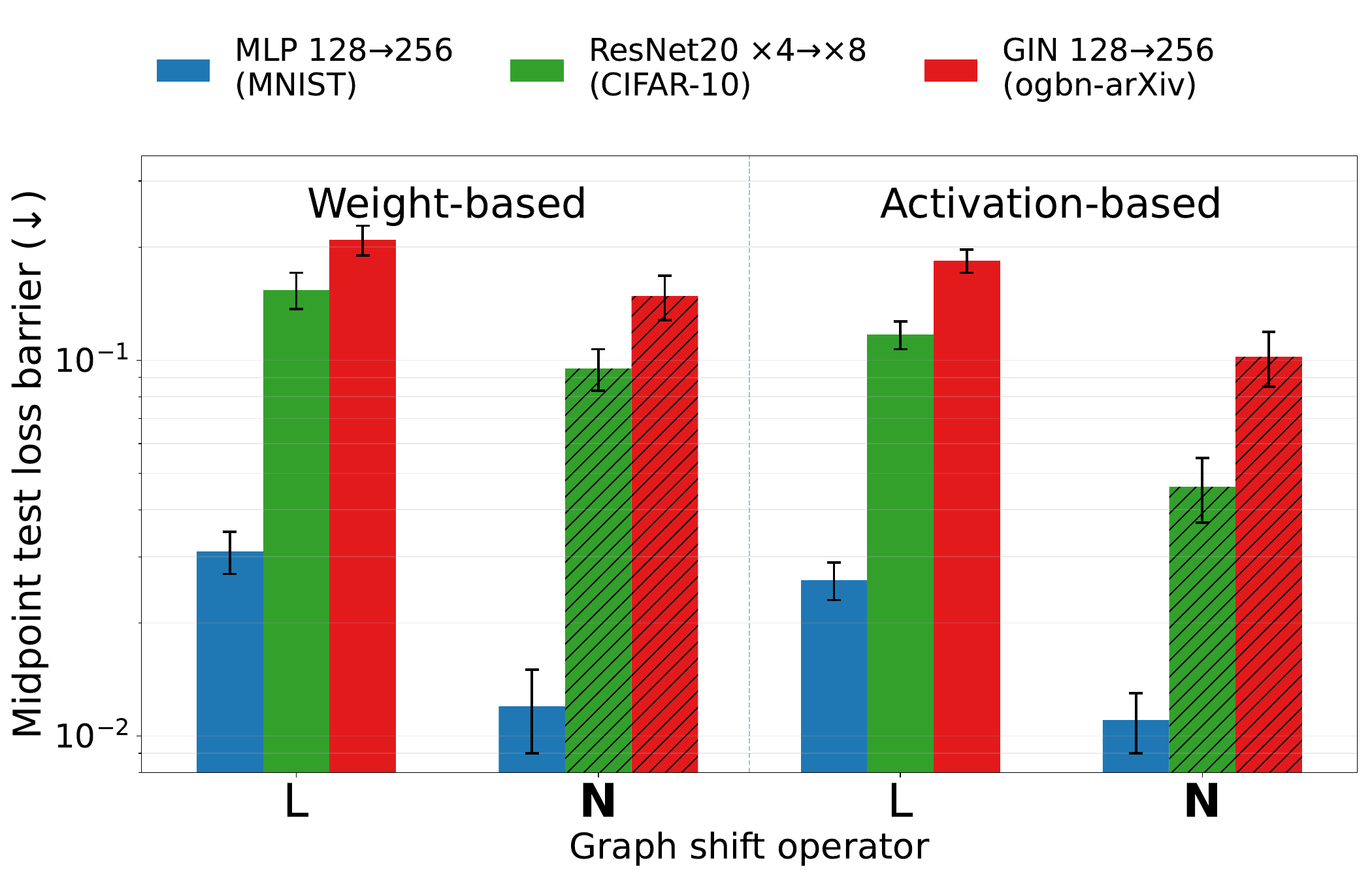}
    \caption{
    Ablation on the choice of the graph shift operator for matching asymmetric networks of different widths. 
We compare the combinatorial graph Laplacian $\mL=\mD-\mA$ with the normalised graph Laplacian $\mN=\mD^{-1/2}\mL\mD^{-1/2}$. 
The midpoint test loss barrier $(\downarrow)$ is reported. 
The normalised Laplacian consistently yields lower barriers, indicating that degree normalisation improves spectral alignment across neuron graphs with different widths and heterogeneous local densities.
    }
\label{fig:gso_choice}
\end{figure*}

\subsubsection{Graph shift operators}

In the main experiments, we use the normalised graph Laplacian
$\mN=\mD^{-1/2}\mL\mD^{-1/2}$ as the graph shift operator, where
$\mL=\mD-\mA$ is the combinatorial graph Laplacian. 
We ablate this choice by replacing $\mN$ with $\mL$ in the asymmetric cross-width setting. 
Fig.~\ref{fig:gso_choice} reports the midpoint test loss barrier for both weight-based and activation-based spectral re-basin.

The normalised Laplacian consistently outperforms the combinatorial Laplacian across all datasets, architectures, and descriptor choices. 
The same trend is observed for the weight-based variant.
This behaviour is expected in our setting as the neuron graphs can have highly non-uniform degree distributions. 
Neurons may form dense clusters when several units implement similar or redundant features, while specialised neurons may be more isolated. 
The combinatorial Laplacian $\mL$ reflects both the geometry of the graph and the absolute node degrees. 
As a result, its spectrum can be strongly affected by differences in local density, width, activation scale, or the sampled symmetry-breaking masks. 
Since our functional alignment penalty compares graph frequencies through
$\|\bm{\Lambda}^B\mC-\mC\bm{\Lambda}^A\|_F^2$, such degree-induced spectral shifts can make otherwise compatible modes appear mismatched.

The normalised Laplacian mitigates this issue by measuring variation relative to the local connectivity of each node. 
Thus, it reduces the influence of degree heterogeneity and makes the low-frequency eigenspaces more comparable across graphs of different widths. 
Moreover, for undirected graphs with nonnegative weights, the spectrum of $\mN$ is bounded in $[0,2]$ \cite{chung1997spectral,von2007tutorial}, which improves the conditioning of the spectral alignment objective.

\subsubsection{Alternative descriptors}

Spectral re-basin depends on the choice of layerwise descriptors used to construct the neuron graph and the feature-alignment term. 
In the main experiments, we use either weight descriptors or activation descriptors. 
We additionally investigated two alternative choices: Fisher-based descriptors and heat-kernel signatures (HKS). 
Fisher descriptors compare neurons by their local sensitivity to the training objective, estimated through the empirical Fisher information. 
HKS descriptors compare nodes by their multi-scale diffusion geometry on the neuron graph. 
Given a graph shift operator $\boldsymbol{\Delta}_l=\boldsymbol{\Phi}_l\boldsymbol{\Lambda}_l\boldsymbol{\Phi}_l^\top$, the HKS of node $i$ at diffusion time $t$ is given by
\begin{equation}
    \operatorname{HKS}_l(i;t)
    =
    \sum_{k}
    \exp(-t\lambda_{l,k})\boldsymbol{\Phi}_{l,ik}^2,
\end{equation}
and we use the values over multiple diffusion times as a node descriptor.

\begin{table}[h]
\centering
 \caption{
Ablation on alternative descriptors for spectral re-basin. 
We evaluate VGG11 $\times 8$ on CIFAR-10 in the identical-architecture, different-seed setting and report midpoint test accuracy (\%) as mean $\pm$ standard deviation. 
Each row specifies the descriptor used to construct the neuron graph and the descriptor used in the feature-alignment term. 
Fisher- and HKS-based variants perform substantially worse than the default weight- and activation-based descriptors, suggesting that descriptors tied directly to the network computation provide more reliable correspondences for re-basing.
 }
 \begin{center}
 \resizebox{0.5\textwidth}{!}{
 \begin{tabular}{lr}
 \toprule
  & VGG11$\times$8\\
  \midrule
    Fisher graph + Fisher feature &  69.31\scriptsize{$\pm$2.49\%} \\
     Fisher graph + HKS feature & 59.24\scriptsize{$\pm$1.64\%} \\
     Weight graph + Fisher feature & 54.28\scriptsize{$\pm$2.44\%}\\
     Weight graph + HKS feature & 61.45\scriptsize{$\pm$2.04\%} \\
    Activation graph + Fisher feature & 62.33\scriptsize{$\pm$1.40\%} \\
     Activation graph + HKS feature & 61.54\scriptsize{$\pm$2.21\%} \\
\midrule
  Weight graph + Weight feature & 86.20\scriptsize{$\pm$1.86\%} \\
  Activation graph + Activation feature &87.25\scriptsize{$\pm$1.39\%} \\
\bottomrule
 \end{tabular}
 }
 \end{center}
 \label{tab:fisher_hks}
\end{table}
We tested variants in which the neuron graph is built either from weights or from Fisher descriptors, and the functional map feature term is driven by weights, Fisher descriptors, or HKS descriptors. 
Table~\ref{tab:fisher_hks} reports the midpoint test accuracy for VGG11 $\times 8$ on CIFAR-10 under identical-architecture matching with different random seeds, comparing Fisher- and HKS-based graph/feature descriptors against the default weight- and activation-based spectral re-basin variants.
These alternatives did not improve over the weight- and activation-based choices used in the main experiments. 
Fisher-based variants retained a noticeable interpolation barrier, both when Fisher descriptors were used to construct the graph and when they were used only as the node descriptors for feature alignment. 
HKS-based variants were also less reliable and were sensitive when computed on graphs induced by Fisher descriptors. 
By contrast, weight and activation descriptors produced substantially flatter connectivity profiles in the same setting.

This negative result is informative. 
In spectral re-basin, the functional-alignment term constrains the map $\boldsymbol{C}_l$ to couple spectrally compatible graph modes, but it does not by itself determine which modes should correspond semantically across networks. 
That information is supplied by the feature-alignment descriptor. 
A useful descriptor should therefore satisfy two properties: it should be discriminative for the computational role of a neuron, and it should be stable across independently trained models. 
Weight descriptors satisfy this approximately because they directly describe the layerwise linear maps, while activation descriptors are even more directly tied to the realised function because they compare neuron responses on data.

Fisher descriptors are less suited to this role. 
The empirical Fisher measures local loss sensitivity around a particular endpoint, rather than the representation implemented by the neuron. 
It can vary with the data subset, the scale of the loss, the confidence of the trained model, and the coordinate parametrisation of the network. 
For example, in ReLU networks, function-preserving rescalings of incoming and outgoing weights can change parameter-wise Fisher magnitudes without changing the realised function. 
Thus, two neurons implementing similar features may have different Fisher profiles, while neurons implementing different features may have similar loss sensitivities. 
This makes Fisher information a weak descriptor for cross-network neuron correspondence.

HKS has a different limitation. 
It is an intrinsic descriptor of the graph geometry: it describes how heat diffuses around a node, rather than what feature or activation that node represents. 
This is useful in shape analysis, where intrinsic geometry is often the object being matched, but neuron graphs contain repeated local structures, duplicated or redundant units, and heterogeneous local densities. 
As a result, many neurons can have similar HKS values even when their computational roles differ. 
HKS can therefore encourage matching nodes with similar graph positions rather than matching neurons with compatible functions. 
Moreover, because HKS is computed from the graph shift operator, it inherits any noise or instability in the graph construction; this issue is amplified when the underlying graph is built from noisy Fisher descriptors.

For these reasons, we use weights and activations as the default descriptors in the main experiments. 
The Fisher and HKS ablations suggest that spectral re-basin benefits most from descriptors that remain close to the actual network computation.

\subsection{Matching on identical architectures with different width expansions}
\label{sec:identical_arch_diff_width_expansion}

We further study how matching performance changes as the width of the architecture increases. 
In this experiment, the two endpoint models in each pair have the same architecture and the same width multiplier, but are trained from different random seeds. 
Thus, unlike the cross-width setting in \S\ref{sec:Matching across mismatched widths}, no width mismatch is present within a pair. 
This setting isolates the effect of overparameterisation on re-basing performance.

We evaluate VGG11 on CIFAR-10 and ResNet20 on CIFAR-100 with width multipliers $\times 1$, $\times 2$, $\times 4$, and $\times 8$. 
For each width, we report the test accuracy at the midpoint of the interpolated parameters,
$\frac{1}{2}\param^{A\to B}+\frac{1}{2}\param^B$, averaged over independently trained model pairs. 
The average accuracy of the endpoint models and their ensemble are shown as references.

\begin{figure*}[t]
    \centering
     \includegraphics[width=0.87\textwidth]{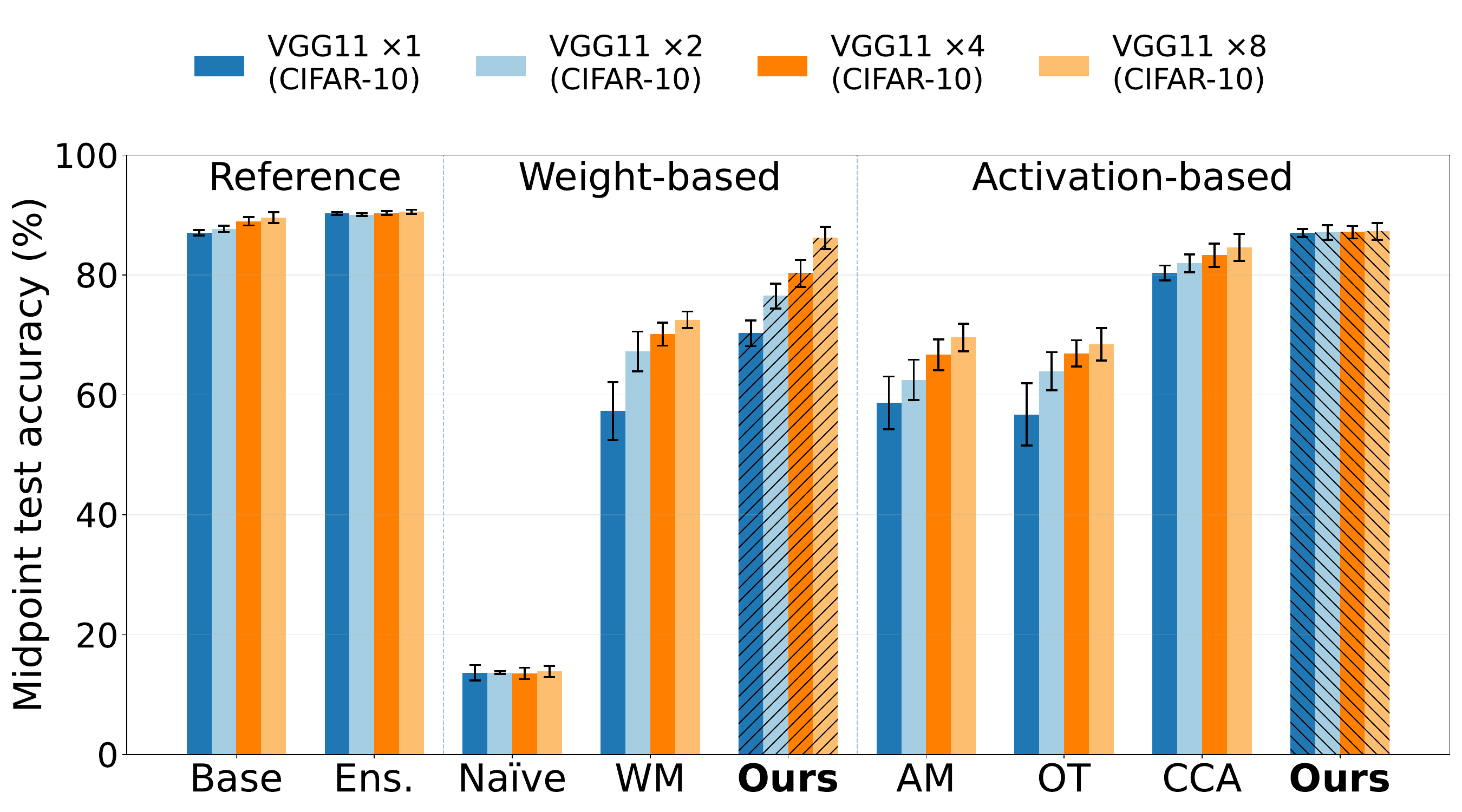}
    \caption{
Identical-architecture matching across width expansions for VGG11 on CIFAR-10. 
For each width multiplier, we merge pairs of VGG11 models with the same architecture and same width, but trained from different random seeds. 
    }
\label{fig:identical_arch_merging_vgg_diff_width}
\end{figure*}

Fig.~\ref{fig:identical_arch_merging_vgg_diff_width} reports the results for VGG11 on CIFAR-10. 
Na\"{i}ve weight interpolation fails across all widths, showing that independently trained models remain in different parameter basins even when they share the same architecture. 
Permutation-based weight matching improves the midpoint performance, and its accuracy increases with width.
Our weight-based spectral re-basin consistently outperforms weight matching at every width and benefits strongly from width expansion.
Among activation-based methods, CCA merge is a strong baseline, but the activation-based spectral re-basin achieves the best performance across all widths. 
It remains close to the average base-model accuracy even at standard width and is stable across width multipliers.

\begin{figure*}[h]
    \centering
     \includegraphics[width=0.87\textwidth]{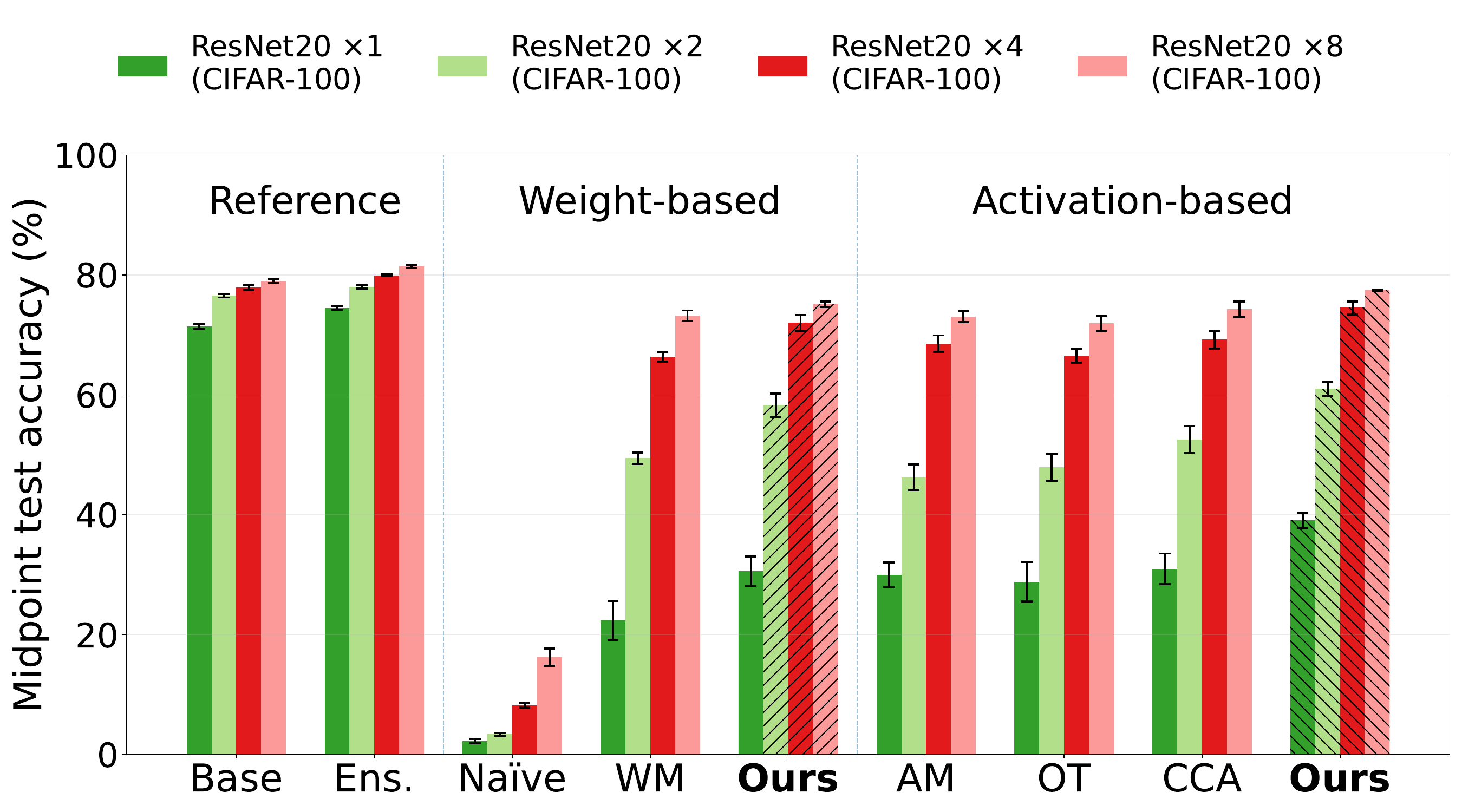}
    \caption{
Identical-architecture matching across width expansions for ResNet20 on CIFAR-100. 
For each width multiplier, we merge pairs of ResNet20 models with the same architecture and same width, but trained from different random seeds. 
}
\label{fig:identical_arch_merging_resnet_diff_width}
\end{figure*}

Fig.~\ref{fig:identical_arch_merging_resnet_diff_width} shows the corresponding results for ResNet20 on CIFAR-100. 
This setting is more challenging: at width $\times 1$, all matching methods exhibit a substantial gap from the base models. 
However, performance improves markedly as the width increases. 
The activation-based spectral re-basin is again the strongest method at every width.
These results indicate that width expansion makes independently trained models easier to connect, but also that spectral re-basin provides consistent gains beyond standard permutation, OT, and CCA-based alignment methods.

These results show that spectral re-basin is effective across a range of width expansions. 
The activation-based variant is the most robust, while the weight-based variant consistently improves over permutation-based weight matching. 
This supports the view that graph-spectral correspondences capture a broader class of neuron-level equivalences than one-to-one relabelings, especially in overparameterised networks.

\subsection{End-point preserving after spectral re-basin}
\label{app:Function-preserving investigation}

A desirable matching method should not only improve the midpoint model, but also preserve the performance of the transported endpoint. 
This is important for non-permutation-based methods, since a low interpolation barrier or strong midpoint performance can be misleading if the transformation substantially damages the original model. 
Hence, we evaluate the accuracy of the transported endpoint $\param^{A\to B}$ before interpolation.

\begin{figure*}[h]
    \centering
     \includegraphics[width=0.87\textwidth]{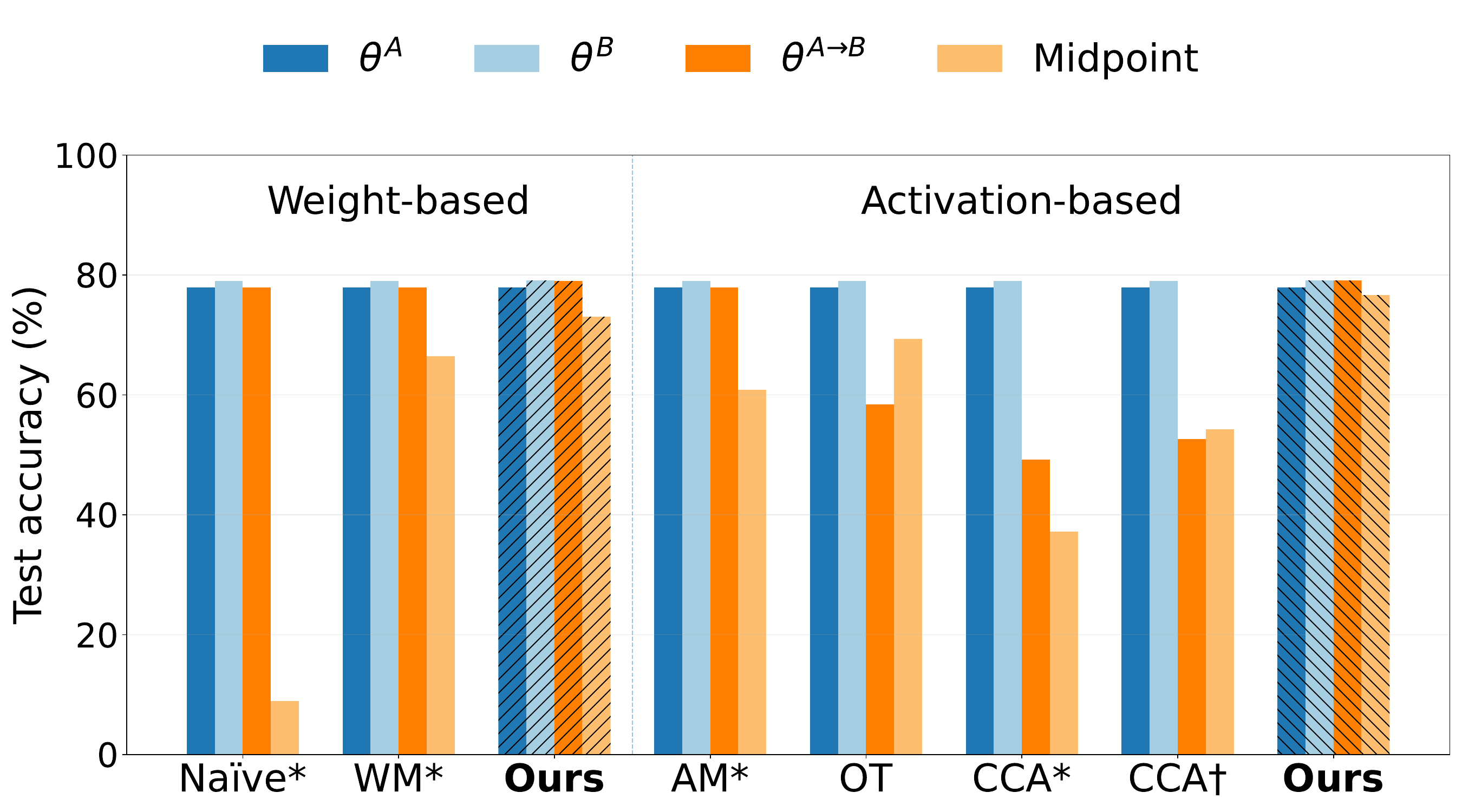}
\caption{
Endpoint preservation after re-basing for cross-width matching of ResNet20 $\times 4 \rightarrow \times 8$ on CIFAR-100. 
We report test accuracy (\%) of the original endpoints $\param^A$ and $\param^B$, the transported endpoint $\param^{A\to B}$, and the midpoint model $\frac{1}{2}\param^{A\to B}+\frac{1}{2}\param^B$. 
Methods marked with $^*$ use zero-padding to match parameter dimensions, while methods marked with $^\dagger$ use regularised covariance matrices for CCA-based alignment. 
}
\label{fig:endpoint_preservation}
\end{figure*}

Fig.~\ref{fig:endpoint_preservation} reports this diagnostic for cross-width matching of ResNet20 $\times 4 \rightarrow \times 8$ on CIFAR-100. 
As expected, the zero-padding and permutation-based methods preserve the endpoint accuracy of $\param^A$, since they correspond to function-preserving transformations. 
However, their midpoint performance remains substantially below the base-model accuracies, especially for na\"{i}ve merging and activation matching.
By contrast, spectral re-basin approximately preserves the endpoint while also improving the midpoint. 
This suggests that the learned graph-spectral maps do not merely improve interpolation by sacrificing endpoint quality, rather, they produce a high-performing model expressed in the coordinate system of the target network.
In contrast, OT fusion and CCA-based methods are far from endpoint-preserving in this setting. 
Although OT fusion obtains a reasonable midpoint accuracy, the transformed endpoint drops.
CCA merge degrades the endpoint even more substantially. 
These results indicate that matching dimensionality or aligning subspaces is not sufficient to preserve the realised function under width mismatch. 
Therefore, spectral re-basin provides a more reliable trade-off: it keeps the transported endpoint accurate while substantially reducing the interpolation barrier.

\subsection{Effect of alignment direction}

Our cross-width experiments mainly consider the direction from a smaller model to a larger model. 
This direction is natural because the smaller network can be embedded into the larger parameter space, for example by zero-padding hidden channels. 
However, spectral re-basin learns rectangular correspondences and is therefore directional: mapping from a narrow model to a wide model is an expansion, whereas mapping from a wide model to a narrow model is a compression. 
Hence, we evaluate the reverse direction, where the larger model is rebased into the width of the smaller model.

This setting is more challenging as there is no trivial function-preserving analogue of padding when compressing a larger model into a smaller one. 
For this reason, we do not include na\"{i}ve padding, weight matching, or activation matching in the wide-to-narrow direction, since these methods rely on matched dimensionality or permutation-based correspondences. 
We compare against OT fusion and CCA merge, which can potentially  produce non-square alignments. 
For CCA merge in the wide-to-narrow direction, we truncate the canonical directions to match the target width.

\begin{figure*}[h]
    \centering
     \includegraphics[width=0.65\textwidth]{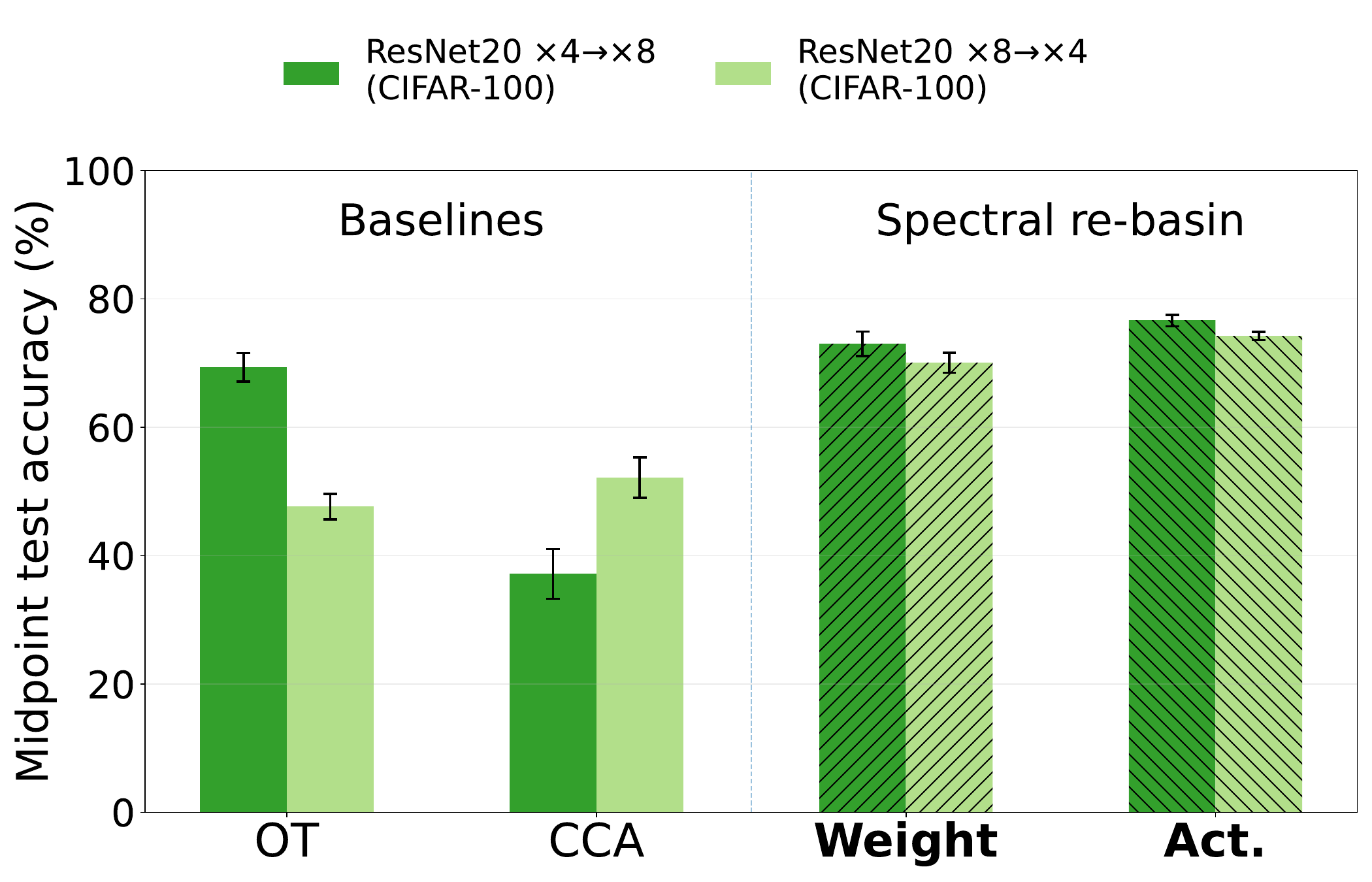}
\caption{ 
Effect of alignment direction for cross-width matching of ResNet20 on CIFAR-100. 
We report midpoint test accuracy (\%) as mean $\pm$ standard deviation for matching from a narrower model to a wider model, $\times 4 \rightarrow \times 8$, and from a wider model to a narrower model, $\times 8 \rightarrow \times 4$. 
Permutation-based and padding-based baselines are omitted in the wide-to-narrow direction because there is no direct function-preserving compression analogue. 
For CCA merge in the wide-to-narrow direction, canonical directions are truncated to match the target width. 
}
\label{fig:matching_direction}
\end{figure*}

Fig.~\ref{fig:matching_direction} reports midpoint test accuracy for ResNet20 on CIFAR-100 under both directions, $\times 4 \rightarrow \times 8$ and $\times 8 \rightarrow \times 4$. 
The reverse direction is harder for most methods. 
OT fusion drops substantially,
indicating that its transport map is less effective when the source representation must be compressed. 
CCA merge improves in the reverse direction compared with the narrow-to-wide case, but still remains well below the spectral re-basin variants.

Spectral re-basin is considerably more stable across directions. 
Thus, although compression into a narrower representation is more restrictive, the learned graph-spectral maps still recover strong midpoint performance. 
This supports the directional interpretation of our method: rectangular spectral maps can handle both expansion and compression, but the latter may incur additional information loss through the projection and pseudoinverse terms discussed in Prop.~\ref{prop:layerwise-rebasing-error}. 

\subsection{Matched-rank ablation of the graph-spectral contribution}
\label{sec:basis-ablation}

We isolate the graph-spectral contribution of the activation-based method in
three regimes: same-width VGG11 $\times8$ on CIFAR-10, cross-width ResNet20
$\times4\rightarrow\times8$ on CIFAR-100, and asymmetric cross-width ResNet20
$\times4\rightarrow\times8$ on CIFAR-10. We compare the full method with \textit{(i)} the same graph bases and $\mu=0$, \textit{(ii)} PCA/SVD bases, \textit{(iii)} random orthonormal bases, \textit{(iv)} coordinate-space reduced-rank regression, and \textit{(v)} unrestricted coordinate-space ridge regression. All low-rank alternatives use rank 50 whereas the unrestricted ridge baseline has greater capacity.

Three comparisons separate the effects. First, comparing the full method with the same graph basis at $\mu=0$ isolates the graph-intertwining regulariser. We see that the larger gains in cross-width and symmetry-broken settings indicate that operator compatibility is useful for non-bijective correspondences. Second, the graph-basis $\mu=0$ variant consistently outperforms the graph-free matched-rank controls, supporting the graph-spectral basis as a useful structural low-rank parameterisation. Third,the unrestricted coordinate ridge performs worse despite having more degrees of freedom than the rank-50 methods, so the gains can not be explained by fitting a dense linear map.

Across all configurations, $\mu\in\{0.1,1\}$ is selected in 93\% of cases, $\mu\in\{10^{-2},10^{-3}\}$ in 6\%, and $\mu=0$ in 1\%. Because the feature
and functional losses have layer-dependent scales, the raw magnitude of $\mu$
should not be interpreted as an effect size.

\begin{figure*}[h]
    \centering
     \includegraphics[width=0.87\textwidth]{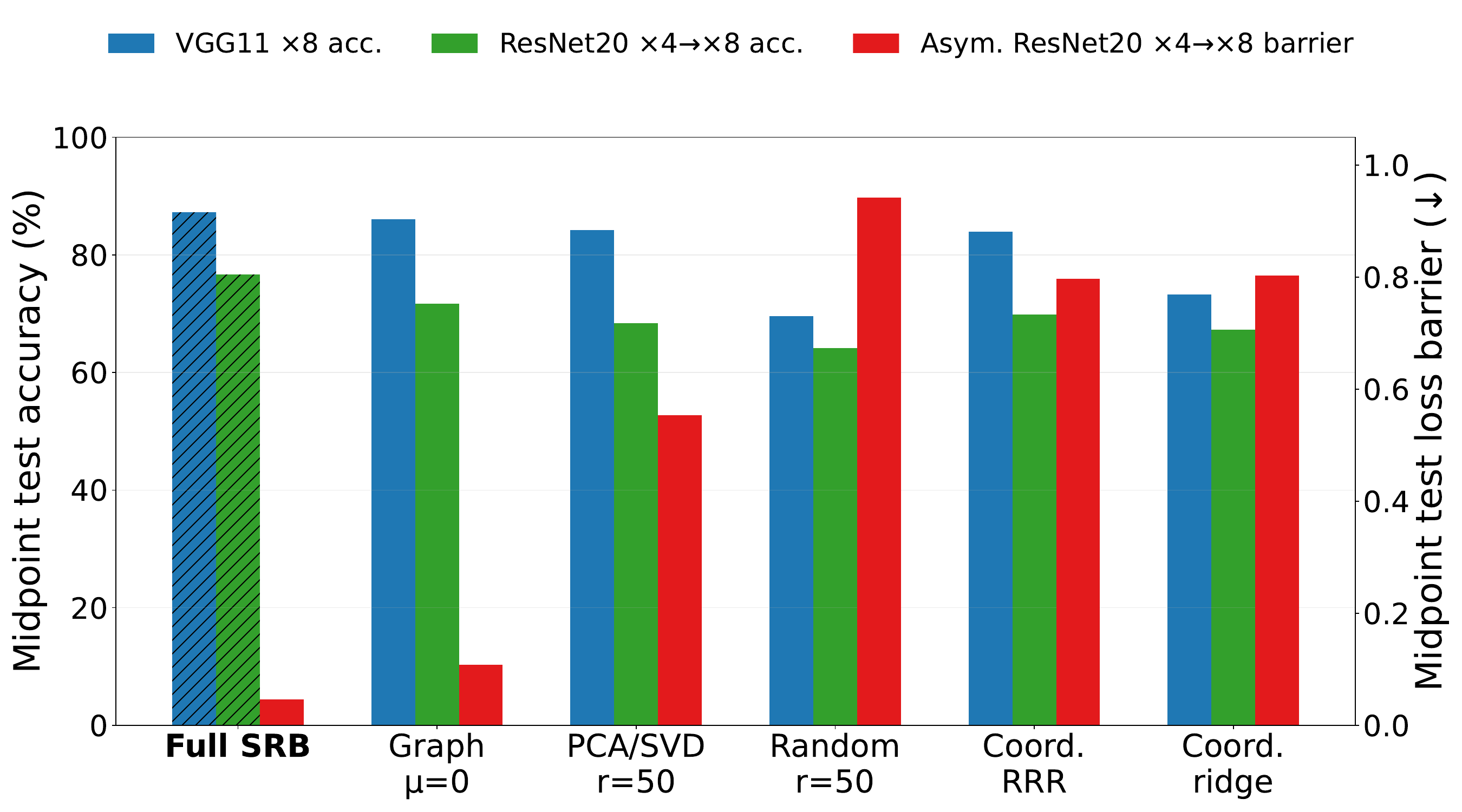}
\caption{ 
Matched-rank ablation of the graph-spectral parameterisation and intertwining regulariser.
}
\label{fig:graph_spectral_ablation}
\end{figure*}

\end{document}